\pdfoutput=1
\documentclass{roban-template}
\hypersetup{
  pdftitle={Levels of Embodied Intelligence: A Vision and Roadmap toward Self-Evolving Robots},
  pdfauthor={Shiyu Huang et al.}
}
\setcitestyle{sort}
\usepackage[shortlabels,inline]{enumitem}
\usepackage{amsmath}
\usepackage{amssymb}
\usepackage{longtable}
\usepackage{array}
\usepackage{colortbl}
\usepackage{xspace}
\usepackage{needspace}
\usepackage{tikz}
\usetikzlibrary{positioning,arrows.meta,calc,fit,backgrounds}

\newcommand{\takeaway}[1]{\noindent\textbf{Takeaway.}~\emph{#1}\par}

\title{Levels of Embodied Intelligence: A Vision and Roadmap toward Self-Evolving Robots}
\newsavebox{\loeiLogoBox}
\newdimen\loeiRowLogoWidth
\newif\ifloeiMeasureLogos
\newcommand{\loeiLogoScale}{1}
\DeclareRobustCommand{\institutionlogo}[2][]{%
  \raisebox{\dimexpr 3.5pt-0.5\height\relax}{%
    \sbox{\loeiLogoBox}{\includegraphics[height=11pt,keepaspectratio,#1]{#2}}%
    \ifloeiMeasureLogos
      \global\advance\loeiRowLogoWidth by \wd\loeiLogoBox
    \fi
    \scalebox{\loeiLogoScale}[1]{\usebox{\loeiLogoBox}}}%
  \hspace{3pt}}
\DeclareRobustCommand{\nuscrest}{%
  \institutionlogo[height=11.5pt]{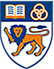}}

\DeclareRobustCommand{\loeiTitleGap}{\ }
\newsavebox{\loeiTitleRowBox}
\makeatletter
\DeclareRobustCommand{\loeiTitleRow}[1]{%
  \begingroup
    \def\loeiLogoScale{1}%
    \global\loeiRowLogoWidth=0pt
    \loeiMeasureLogostrue
    \sbox{\loeiTitleRowBox}{#1}%
    \loeiMeasureLogosfalse
    \typeout{LOEI-ROW natural=\the\wd\loeiTitleRowBox; available=\the\linewidth; logos=\the\loeiRowLogoWidth}%
    \noindent
    \ifdim\wd\loeiTitleRowBox>\linewidth
      \ifdim\loeiRowLogoWidth=0pt
        \resizebox{\linewidth}{\height}{\usebox{\loeiTitleRowBox}}%
      \else
      \dimen@=\wd\loeiTitleRowBox
      \advance\dimen@ by -\loeiRowLogoWidth
      \@tempdima=\linewidth
      \advance\@tempdima by -\loeiRowLogoWidth
      \edef\loeiNaturalTextWidth{\the\dimen@}%
      \edef\loeiAvailableTextWidth{\the\@tempdima}%
      \Gscale@div\loeiTextScale{\loeiAvailableTextWidth}{\loeiNaturalTextWidth}%
      \Gscale@div\loeiLogoScale{\loeiNaturalTextWidth}{\loeiAvailableTextWidth}%
      \typeout{LOEI-FIT text=\loeiTextScale; logo-compensation=\loeiLogoScale}%
      \scalebox{\loeiTextScale}[1]{#1}%
      \fi
    \else
      \ifdim\loeiRowLogoWidth=0pt
        \makebox[\linewidth][l]{\usebox{\loeiTitleRowBox}}%
      \else
        \makebox[\linewidth][l]{\usebox{\loeiTitleRowBox}}%
      \fi
    \fi\par
  \endgroup}
\makeatother
\renewcommand{\affiliationformat}[2][]{\mbox{\fontsize{8.6}{12.0}\selectfont $^{#1}$#2}}
\newcommand{\loeiAuthorRows}{}
\newcommand{\loeiAffiliationRows}{}
\makeatletter
\newcommand{\loeiCollectRow}[3]{%
  \begingroup
    \let\protect\@unexpandable@protect
    \xdef#2{\expandafter{#2}\protect\loeiTitleRow{\expandafter{#1}#3}}%
  \endgroup
  \global\let#1\@empty}
\makeatother
\renewcommand{\author}[2][]{\addtolist[#1]{#2}{\authorlist}{\authorformat}{, }}
\renewcommand{\authorbreak}{\loeiCollectRow{\authorlist}{\loeiAuthorRows}{,}}
\renewcommand{\affiliation}[2][]{\addtolist[#1]{#2}{\affiliationlist}{\affiliationformat}{,\protect\loeiTitleGap}}
\renewcommand{\affiliationbreak}{\loeiCollectRow{\affiliationlist}{\loeiAffiliationRows}{,}}

\author[1,\ddagger]{Shiyu Huang}
\author[8]{Junjie He}
\author[1]{Lianrui Fan}
\author[3]{Qize Yu}
\author[1,3]{Zetian Song}
\author[8]{Wenxuan Song}
\author[1,3]{Ieng Hou U}
\author[13]{Peiyan Li}
\authorbreak
\author[2]{Yifan Xie}
\author[2]{Jinkun Liu}
\author[4]{Wen-Tse Chen}
\author[4]{Ji Xie}
\author[3]{Yue Chen}
\author[21]{Yuran Wang}
\author[6]{Kaixuan Wang}
\author[6]{Hongming Chen}
\authorbreak
\author[6]{Jiadi You}
\author[11]{Yiming Qin}
\author[3]{Bowen Ping}
\author[17]{Qiao Sun}
\author[15]{Weijie Wang}
\author[22]{Wenbo Zhang}
\author[22]{Feng Chen}
\author[14]{Akide Liu}
\author[23]{Biao Wu}
\authorbreak
\author[15]{Haoxiao Wang}
\author[24]{Chenyangguang Zhang}
\author[7]{Feng Tian}
\author[20]{Huichi Zhou}
\author[18]{Yuxuan Huang}
\author[1]{Lihui Niu}
\author[1]{Jiangyou Zhu}
\author[1]{Junjia Xu}
\authorbreak
\author[1]{Shuai Chen}
\author[1]{Hanwu Liu}
\author[3]{Jiaqi Zhang}
\author[5]{Zeyu Zhang}
\author[3]{Chang Liu}
\author[7]{Zexi Li}
\author[15]{Yifei Sun}
\author[9]{Zizhe Xu}
\author[9]{Jie Hu}
\authorbreak
\author[14]{Donny Y. Chen}
\author[19]{Jiawang Bian}
\author[12]{Chenjia Bai}
\author[2]{Mengdi Xu}
\author[13]{Yan Huang}
\author[10]{Bin Fang}
\author[16]{Yao Mu}
\author[7]{Zhongyu Li}
\author[8]{Xinhu Zheng}
\authorbreak
\author[8]{Haoang Li}
\author[7]{Hongsheng Li}
\author[4]{Jeff Schneider}
\author[2]{Wenbo Ding}
\author[6]{Ping Luo}
\author[1,\dagger]{Baoqiu Cui}
\loeiCollectRow{\authorlist}{\loeiAuthorRows}{}
\renewcommand{\authorlist}{{\fontsize{9.0}{11.0}\selectfont\loeiAuthorRows}}

\affiliation[1]{\institutionlogo[height=11pt]{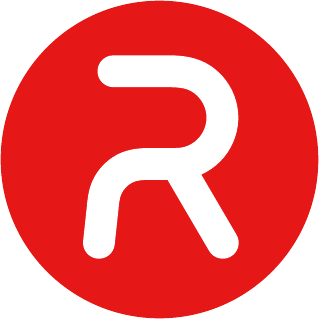}Roban AI}
\affiliation[2]{\institutionlogo[height=11pt]{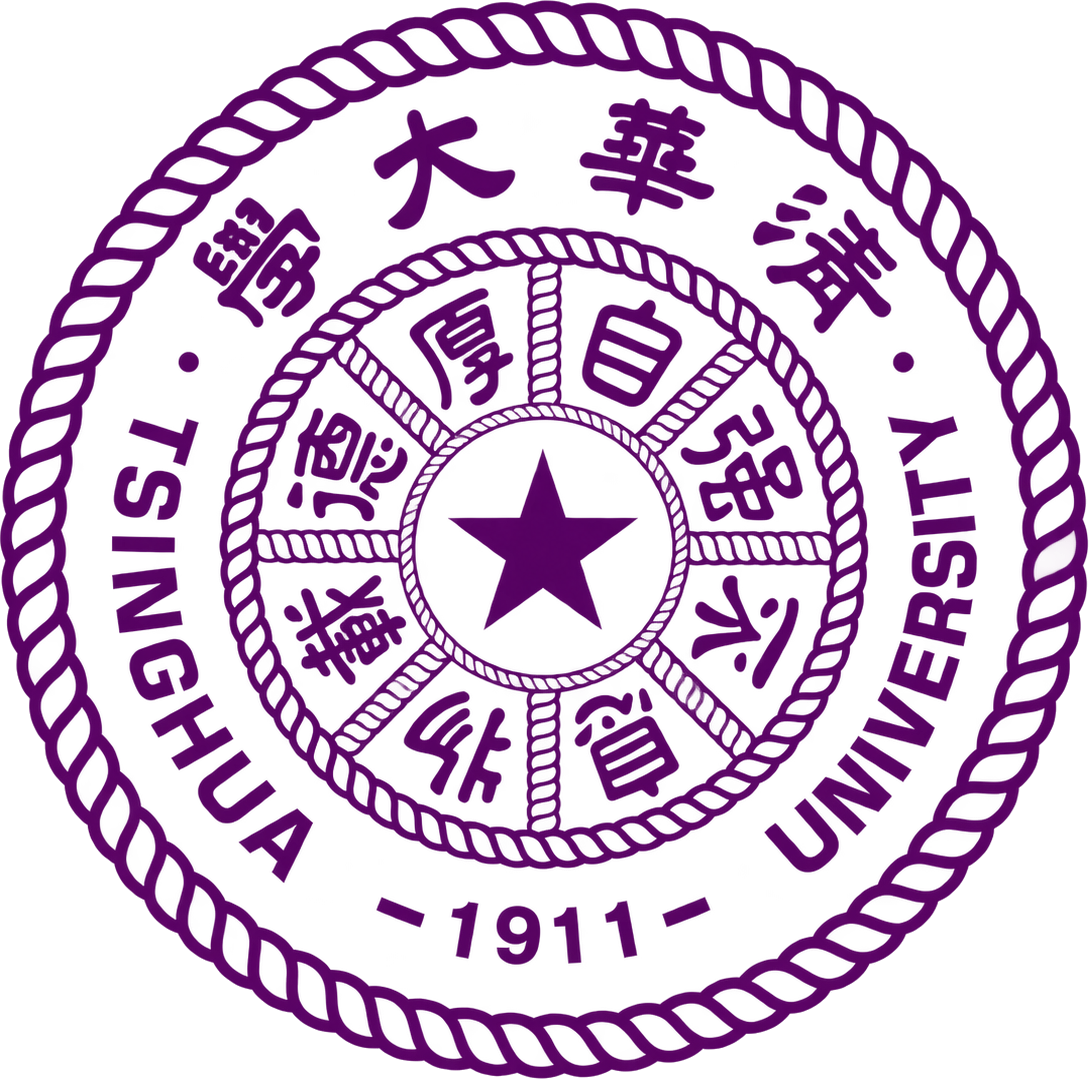}Tsinghua University}
\affiliation[3]{\institutionlogo[height=11pt]{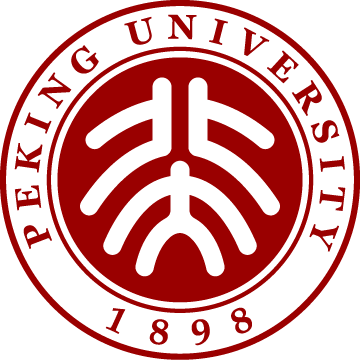}Peking University}
\affiliation[4]{\institutionlogo[height=11pt]{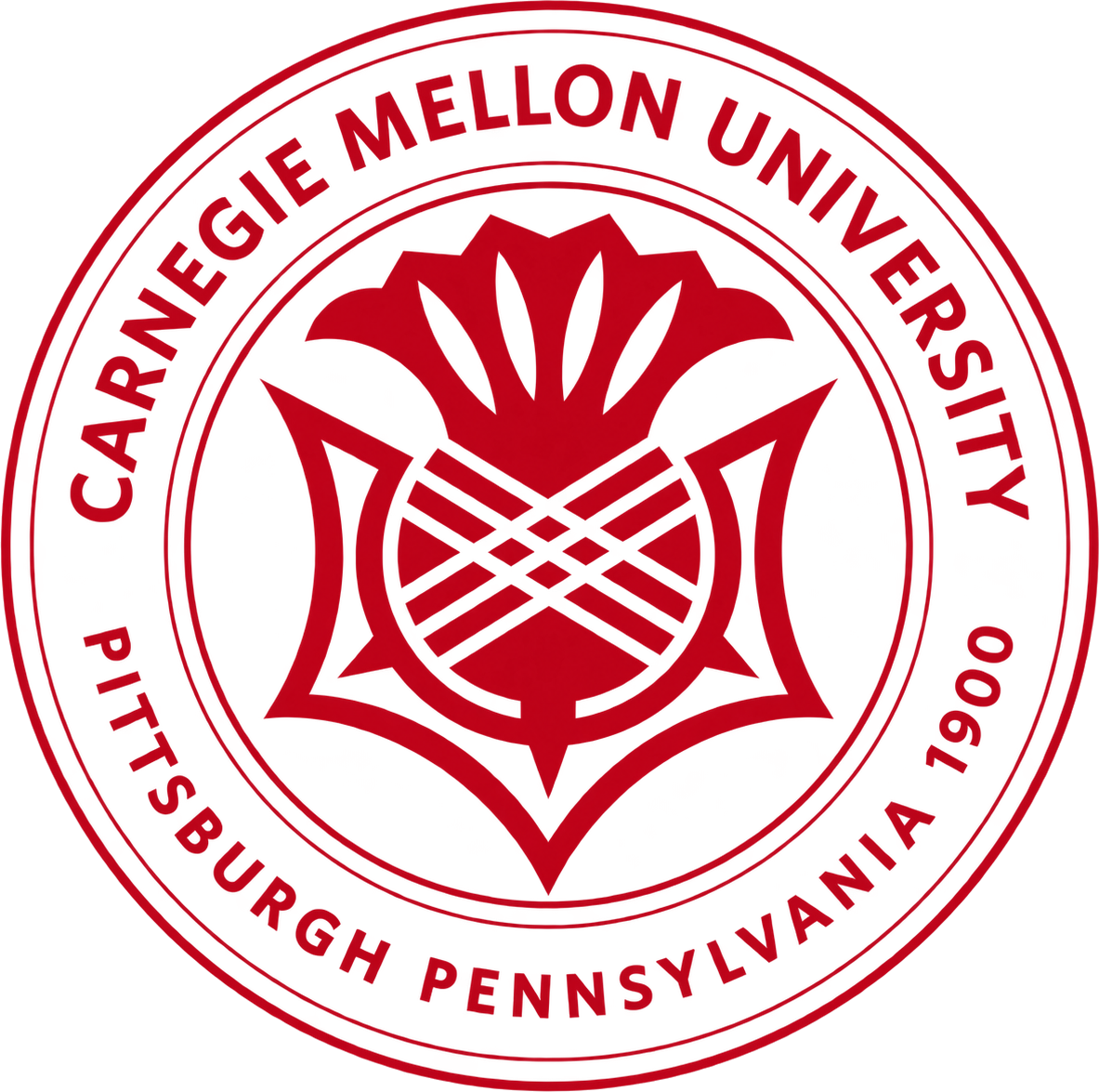}Carnegie Mellon University}
\affiliationbreak

\affiliation[5]{\institutionlogo[height=11pt]{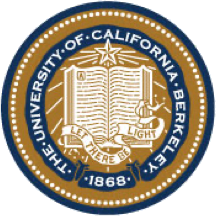}University of California, Berkeley}
\affiliation[6]{\institutionlogo[height=11pt]{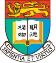}The University of Hong Kong}
\affiliation[7]{\institutionlogo[height=11pt]{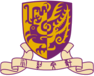}CUHK}
\affiliation[8]{\institutionlogo[height=12pt]{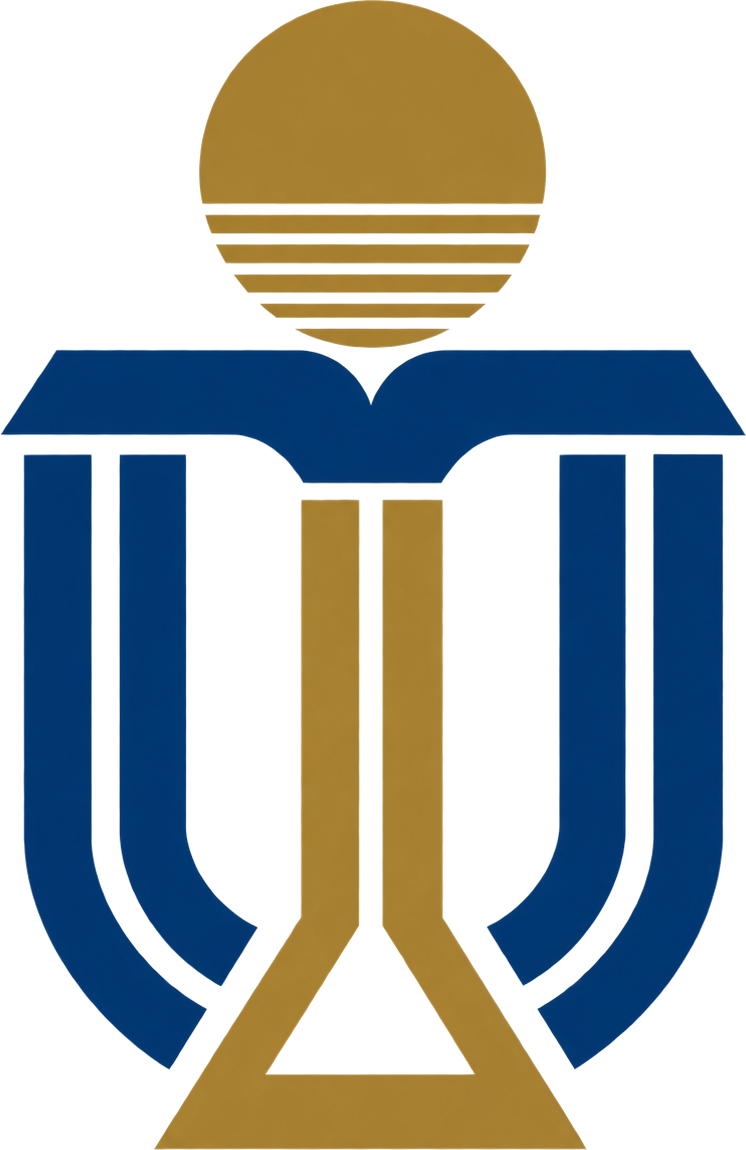}HKUST (Guangzhou)}
\affiliationbreak

\affiliation[9]{\institutionlogo[trim=0bp 0bp 579.89026bp 0bp,clip,height=11pt]{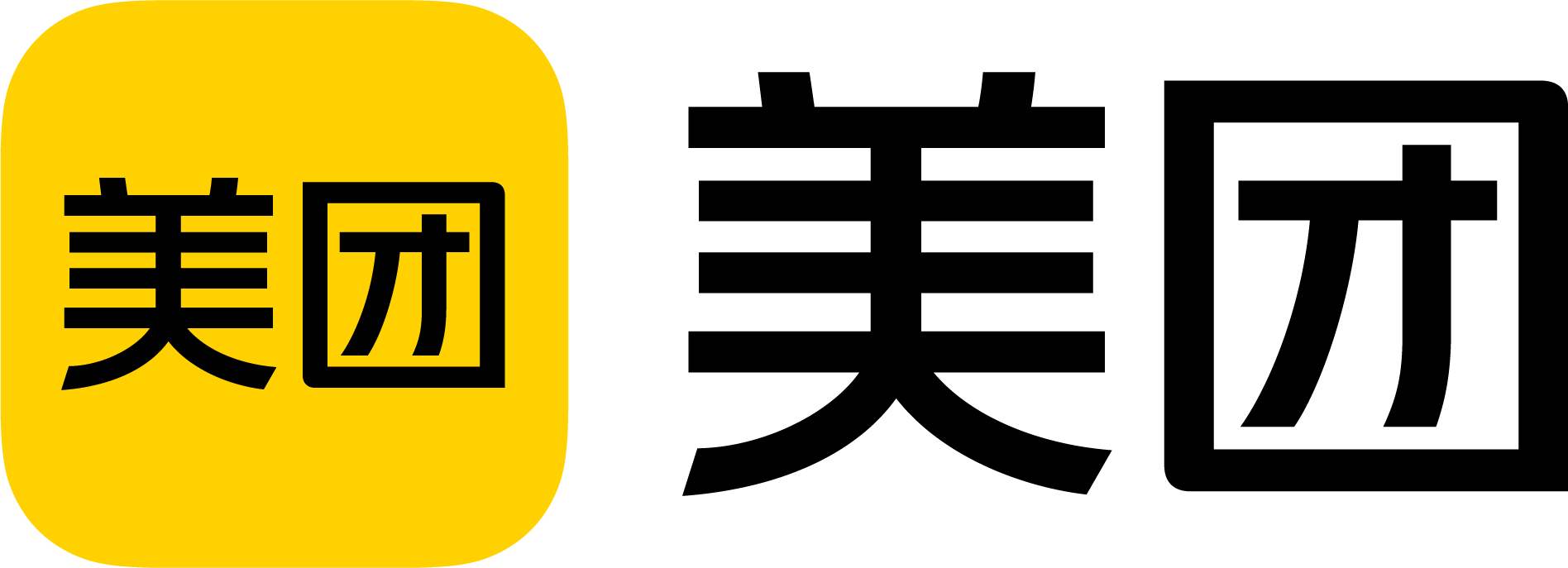}Meituan}
\affiliation[10]{\institutionlogo[height=8pt]{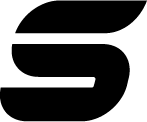}SynDexy Ltd.}
\affiliation[11]{\institutionlogo[height=11pt]{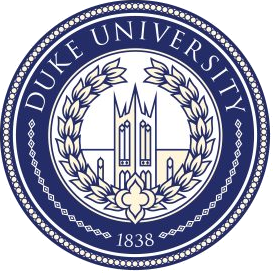}Duke University}
\affiliation[12]{\institutionlogo[height=12pt]{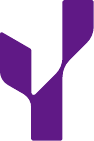}Gamma Robotics}
\affiliation[13]{\institutionlogo[height=11pt]{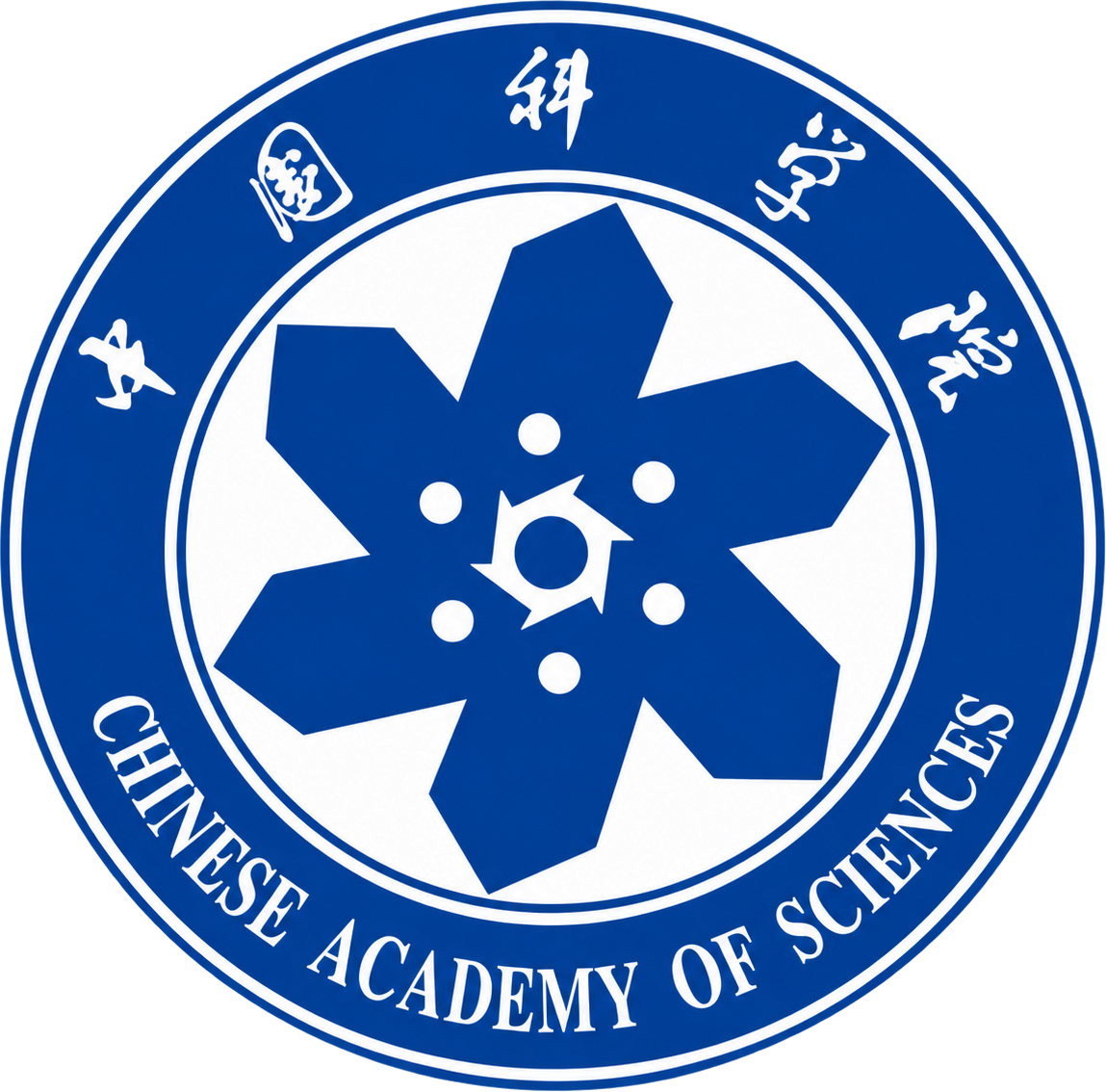}Chinese Academy of Sciences}
\affiliationbreak

\affiliation[14]{\institutionlogo[height=11.5pt]{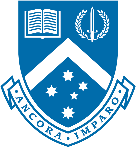}Monash University}
\affiliation[15]{\institutionlogo[height=11pt]{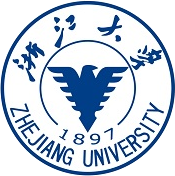}Zhejiang University}
\affiliation[16]{\institutionlogo[height=8.4pt]{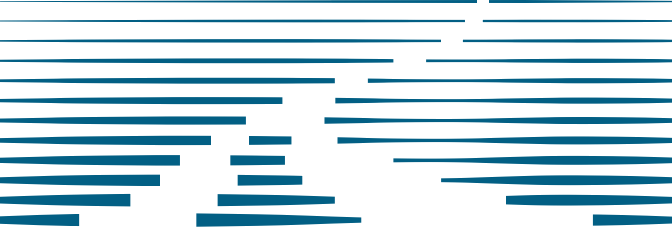}Shanghai AI Lab}
\affiliation[17]{\institutionlogo[height=11pt]{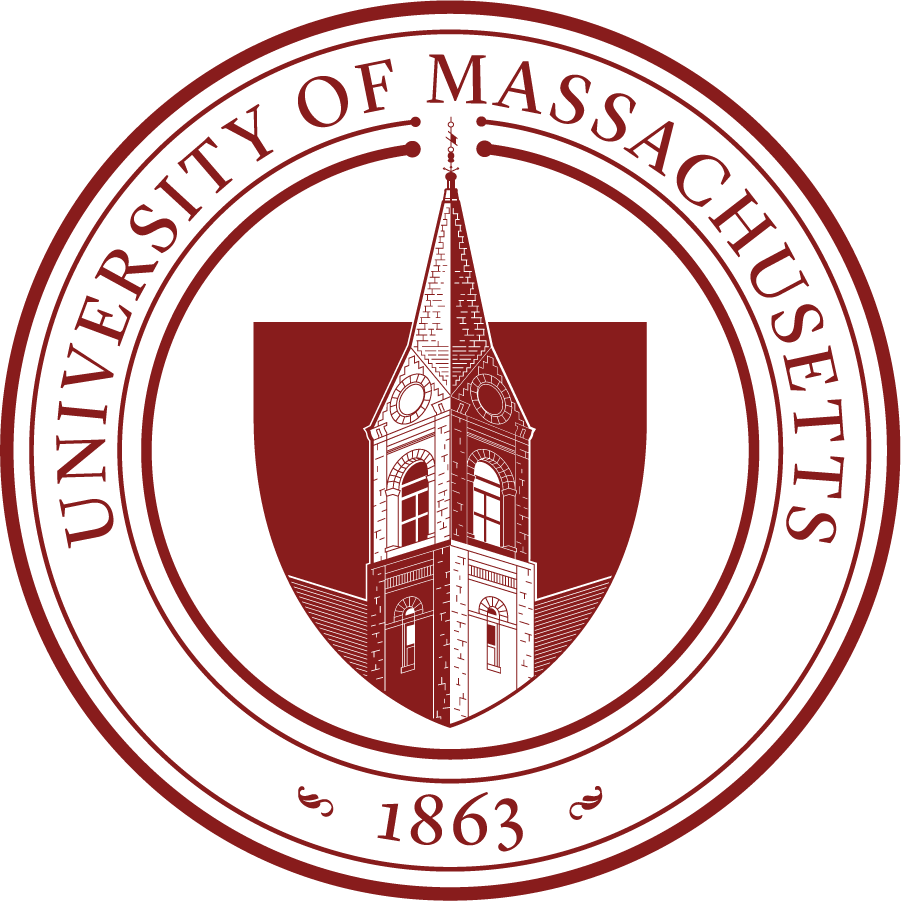}UMass Amherst}
\affiliationbreak

\affiliation[18]{\institutionlogo[height=12pt]{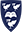}University of Liverpool}
\affiliation[19]{\institutionlogo[height=11.5pt]{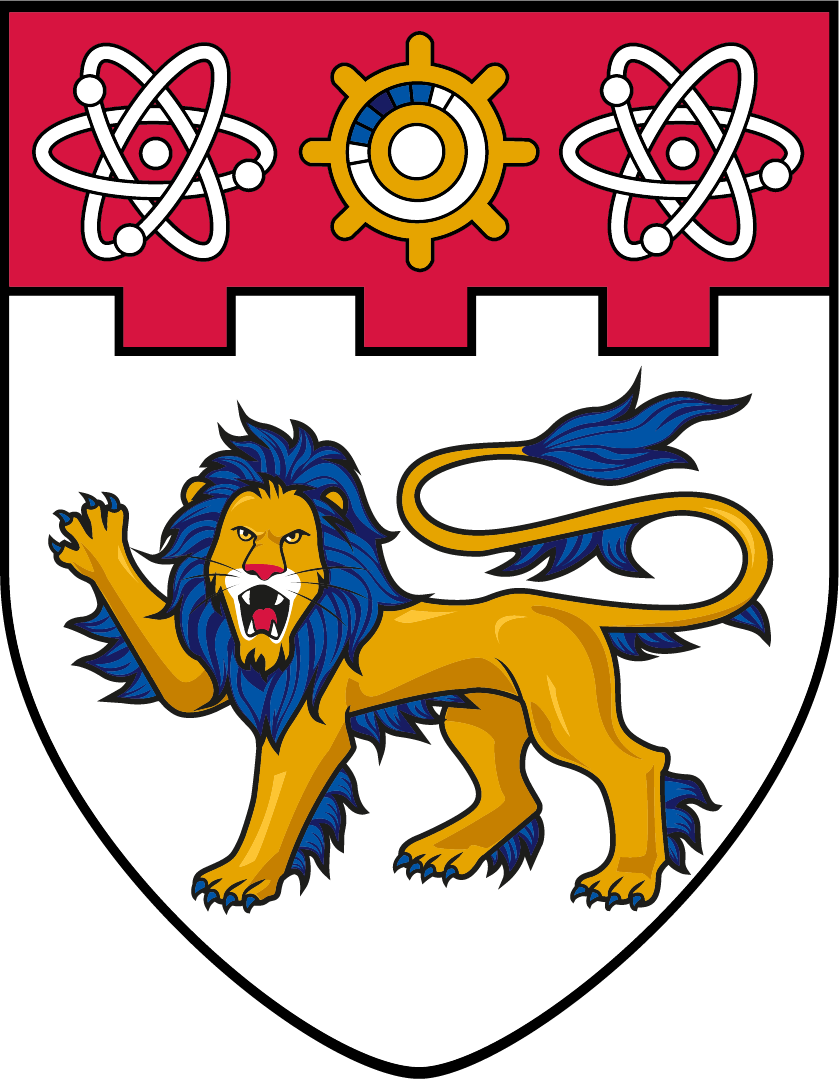}Nanyang Technological University}
\affiliation[20]{\institutionlogo[height=5.2pt]{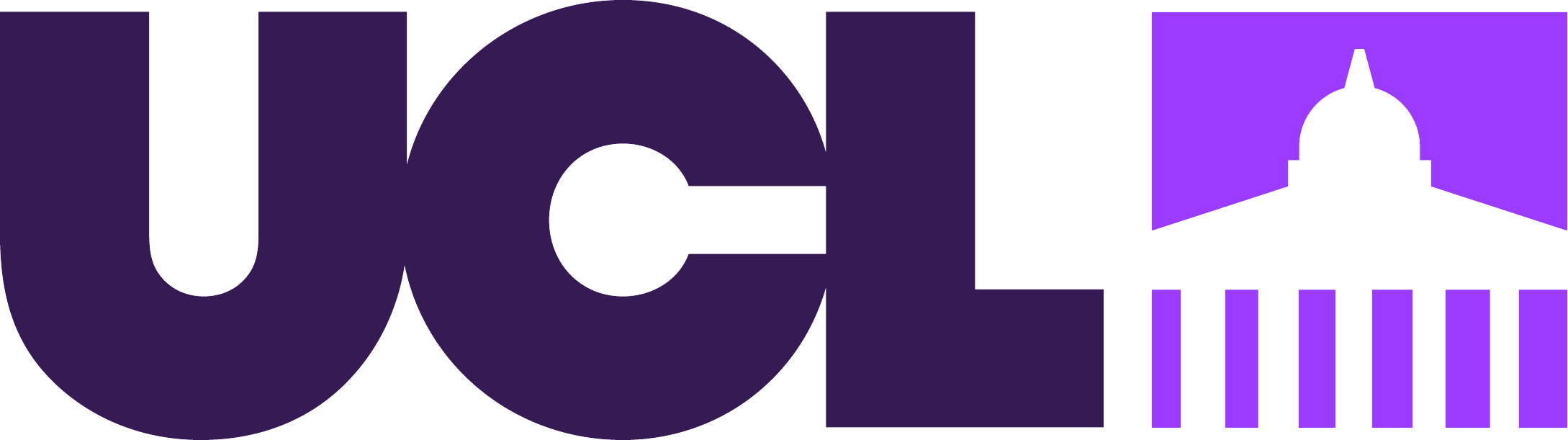}University College London}
\affiliationbreak

\affiliation[21]{\nuscrest National University of Singapore}
\affiliation[22]{\institutionlogo[height=9.1pt]{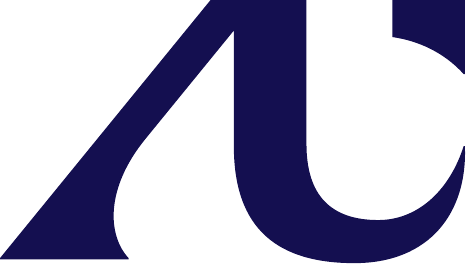}Adelaide University}
\affiliation[23]{\institutionlogo[height=11pt]{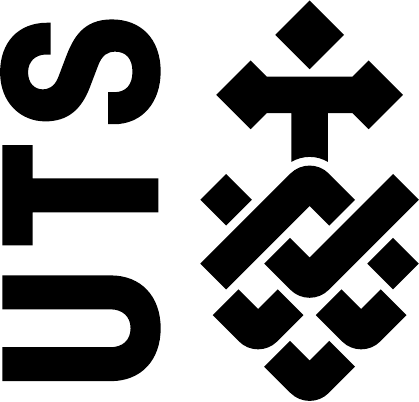}University of Technology Sydney}
\affiliation[24]{\institutionlogo[height=5.4pt]{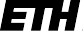}ETH Zurich}
\loeiCollectRow{\affiliationlist}{\loeiAffiliationRows}{}
\renewcommand{\affiliationlist}{{\fontsize{8.6}{12.0}\selectfont\loeiAffiliationRows}}

\let\contributionformat\affiliationformat
\contribution[\ddagger]{Project lead}
\contribution[\dagger]{Corresponding author}

\project{\href{https://roban-ai.github.io/blog/levels-of-embodied-intelligence}{https://roban-ai.github.io/blog/levels-of-embodied-intelligence}}
\code{\href{https://github.com/Roban-AI/levels-of-embodied-intelligence}{https://github.com/Roban-AI/levels-of-embodied-intelligence}}

\titleteaser{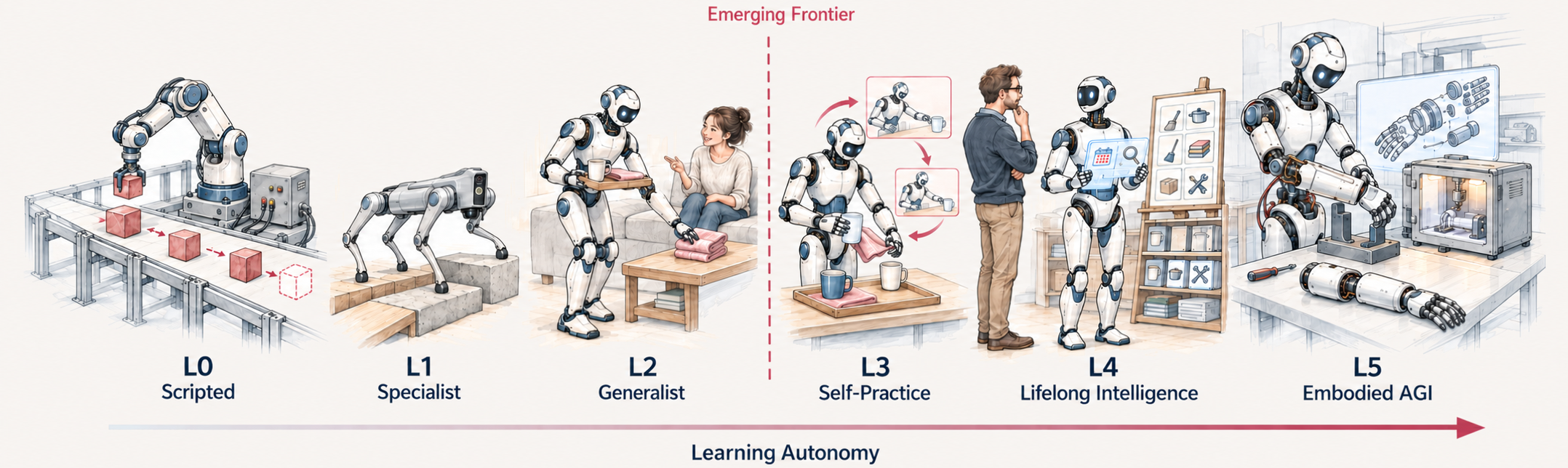}
\teasercaption{\textbf{Six levels of embodied intelligence.}
  \textbf{L0}~follows programmed rules.
  \textbf{L1}~uses a learned specialist policy.
  \textbf{L2}~generalizes with a fixed repertoire.
  \textbf{L3}~retains gains from use.
  \textbf{L4}~initiates learning and retains earlier skills.
  \textbf{L5}~improves how it learns.
  From L3 onward, levels track improvement during operation.}

\abstract{We introduce \textbf{Levels of Embodied Intelligence (LoEI)}, a six-level framework that describes how deployed embodied systems acquire and retain capabilities.
The levels range from programmed control to improvement of the learning process itself, with task breadth reported alongside learning autonomy.
Operating experience can change policies, executable skills, or persistent memory.
A retained skill can improve later behavior even when the underlying model weights stay fixed.
Our evaluation protocol measures gains on tasks held out from practice across operating periods, using a matched control with the updated weights, skills, or memory held fixed to estimate the effect of the update.
A reporting template traces each retained update to its source and records the human effort involved in practice, resets, and approval.
We audited public evidence for \NAudit{} selected systems.
The reports document different parts of the learning cycle, from months of experience collection to skill gains within individual sessions.
No system in the sample had public evidence that met the full criteria for sustained autonomous improvement, mainly because physical runs were short or lacked matched controls.
The roadmap proposes experiments to compare learning in service with further offline training, test retention of earlier skills through self-initiated learning cycles, and assess revised learning procedures on fresh learners facing unfamiliar tasks.
The comparisons account for computation, robot time, and human assistance.
}

\newcommand{\piz}{\texorpdfstring{$\pi$0}{pi0}\xspace}
\newcommand{\pizf}{\texorpdfstring{$\pi$0.5}{pi0.5}\xspace}
\newcommand{\pizs}{\texorpdfstring{$\pi$0.7}{pi0.7}\xspace}
\newcommand{\pist}{\texorpdfstring{$\pi^{*}$0.6}{pi*0.6}\xspace}

\newcommand{\NA}{85}

\newcommand{\NC}{17}
\newcommand{\NB}{44}
\newcommand{\NAudit}{24}
\newcommand{\NFull}{0}

\newcommand{\NCand}{23}
\newcommand{\NFail}{1}

\begin{document}
\maketitle
\makeabstract
\clearpage

{\linespread{0.94}\selectfont\tableofcontents}
\clearpage

\section{Introduction}
\label{sec:intro}

Robots now differ both in what they can do and in how they came to do it. Early industrial robots such as Unimate followed programmed motions in workcells built around one operation \citep{unimation1961unimate}. Learning later moved part of that design work into training. QT-Opt learned from camera images to grasp objects it had never seen \citep{kalashnikov2018qtopt}, Open X-Embodiment pooled data from many robot platforms and showed transfer across several of them \citep{octo2024openx}, and vision--language--action (VLA) models learned to choose actions from images and instructions across many tasks \citep{brohan2023rt2,kim2024openvla,black2024pi0}. These advances widened what a robot can do when it arrives at a job. A second line of work asks what the robot learns after it arrives. HIL-SERL updates a policy during physical trials with human corrections \citep{luo2024hilserl}, the VLA system \pist{} feeds rollouts and expert corrections from task execution into later offline updates \citep{pi06star2025}, and AutoRT collected data with a robot fleet over seven months \citep{google2024autort}. The two lines answer different questions, so they call for different evidence.

The usual evidence, a success rate measured at one point in time, answers only the first question, and it misses three things that matter for the second. First, it hides where failures happen. In a physical test of placing an item on a tray, two policies with similar success rates failed at different stages, one mainly while grasping and the other after picking the item up \citep{kressgazit2024evaluation}. Second, it cannot show whether a robot that fails today will handle the same failure on its own during the next shift, because that requires tests repeated over later periods of work. Third, it leaves out the human work behind the result. Resets remain part of physical robot learning experiments \citep{ha2021minimalhuman,sharma2023selfimproving}, and Fleet-DAgger therefore measured task return per unit of human effort \citep{hoque2023fleetdagger}. Without these three records, a reader cannot tell a robot that improved from a robot that simply received more help.

Separating genuine capability gains from ongoing human help comes down to how work is divided, and other fields have handled comparable divisions by defining levels. SAE J3016 states who performs the driving task and who handles fallback under defined conditions \citep{sae2021j3016}, and Levels of AGI rates capability and autonomy on separate scales \citep{morris2024levelsofagi}. Embodied systems that learn need a comparable description. The division of work they must describe is different, however: who finds a problem, who collects the experience, who starts an update, and who decides which changes to keep.

\begin{figure}[t]
  \centering
  \includegraphics[width=0.98\linewidth]{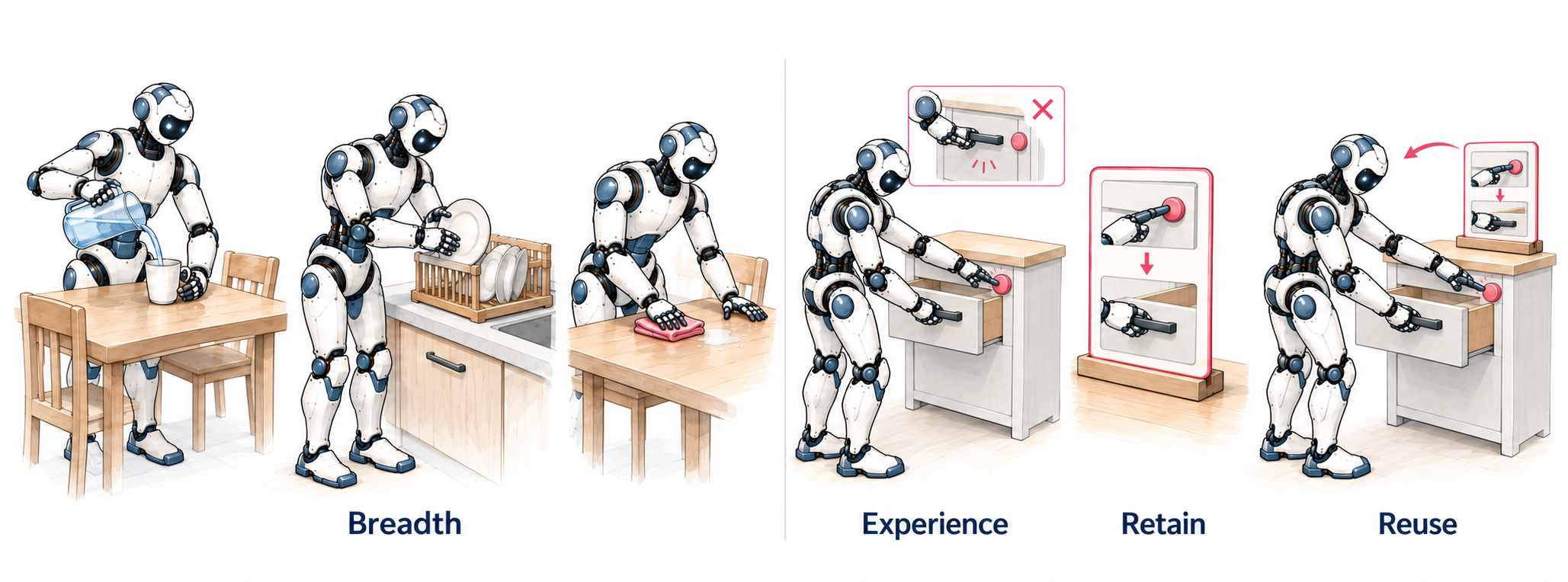}
  \caption{\textbf{Capability breadth and learning autonomy.} The left panel shows the robot's existing repertoire of pouring water, arranging dishes, and wiping a table. On the right, failure at an unfamiliar drawer leads to a press-then-pull routine. Reusing the stored routine on a later encounter illustrates how operating experience can expand the repertoire. Matched tests on later jobs would establish how much the retained skill improved performance (\Cref{sec:terms}).}
  \label{fig:breadth-vs-learning}
\end{figure}

We introduce \textbf{Levels of Embodied Intelligence (LoEI)}, six levels that describe how a deployed embodied system acquires and keeps its capabilities, from programmed behavior (L0) to improving its own learning procedure (L5). L0--L2 describe the fixed repertoire a robot brings to a job---a program, a learned specialty, or a pretrained generalist---while L3--L5 cross into post-deployment learning: improvements retained from use, new skills chosen without losing old ones, and a better way of learning (\Cref{sec:levels,tab:levels}). Because offline pretraining alone cannot anticipate every site-specific failure, pushing generalist competence further in practice requires crossing from L2 to L3. Even so, L3 does not require a broad generalist base: we report capability breadth beside the level so that a narrow robot that learns in service and a broad robot deployed frozen can be compared without ambiguity. \Cref{fig:breadth-vs-learning} illustrates the difference. On the left, the robot already pours water, arranges dishes, and wipes a table. On the right, it fails at an unfamiliar drawer, finds a press-then-pull routine, and reuses that routine on a later encounter.

The new routine in that example need not change the model weights. Voyager, for instance, stored and reused executable skills in a library while its language model stayed fixed \citep{wang2023voyager}. LoEI therefore rates the whole deployed system, including the parts that store and run new behaviors. Because a later improvement can also come from easier jobs or extra help, the higher levels rest on one core test. The gain must persist on later held-out jobs, it must be measured against a matched copy of the system without the update, and the human help behind it must be recorded (\Cref{sec:terms}).

We applied this test to the public evidence for \NAudit{} systems selected from an inventory of \NA{} systems and \NC{} components (world models, datasets, and benchmarks). The reports cover real parts of learning from use, from months of fleet data collection to skill gains within training sessions lasting hours. However, no system in the sample had public evidence for the full L3 claim (\Cref{sec:frontier,app:audit}). Two gaps recur. Short physical runs leave open whether a gain lasts, and gains that follow several changes are hard to attribute without a matched control. The gap is therefore less about any single method and more about the evidence that ties methods together over time. This finding shapes the rest of the paper. We map methods to what they contribute to the test (\Cref{sec:landscape}), and we propose experiments that would close the gap one level at a time (\Cref{sec:roadmap}).

\noindent\textbf{Contributions:}
\begin{itemize}[leftmargin=1.5em]
\item LoEI defines six levels for comparing how deployed systems acquire capabilities, together with a test that a level claim must pass. We apply them to the public evidence for \NAudit{} systems (\Cref{sec:levels,app:audit}).
\item We map the embodied stack and learning mechanisms to the evaluation protocol, separating the acting and sensing substrate from the methods that produce, verify, and keep an update (\Cref{sec:landscape}). An evidence card lists what a report needs so that other researchers can check the claim (\Cref{tab:evidence-card}).
\item The roadmap proposes experiments that test whether gains persist across shifts, whether earlier skills survive later updates, and whether a revised learning procedure helps new learners on unfamiliar problems (\Cref{sec:roadmap}).
\item The \href{https://github.com/Roban-AI/levels-of-embodied-intelligence}{open-source companion repository} groups papers by technical area and links to their official code, project pages, datasets, and models where available. The \href{https://roban-ai.github.io/blog/levels-of-embodied-intelligence/\#leaderboard}{benchmark leaderboard} pairs reported scores with source links and evaluation settings so readers can check which results are comparable (\Cref{app:aggregation}).
\end{itemize}

\section{Related Work}
\label{sec:related}

Existing level schemes differ mainly in what they separate. Some separate how much a system can do, some separate how much a person still has to do, and a few separate what changes when a system improves. \Cref{tab:level-schemes} compares them on that question.

\begin{table}[t]
\centering\small\setlength{\tabcolsep}{4pt}
\caption{\textbf{What existing level schemes distinguish.} Most schemes grade capability or the division of work at one point in time. LoEI grades whether a deployed system keeps gains from its own operating experience and reports breadth separately.}
\label{tab:level-schemes}
\begin{tabular}{@{}>{\raggedright\arraybackslash}p{4.3cm}>{\raggedright\arraybackslash}p{6.6cm}>{\raggedright\arraybackslash}p{4.8cm}@{}}
\toprule
\textbf{Scheme} & \textbf{What the levels distinguish} & \textbf{What is kept separate} \\
\midrule
SAE J3016 \citep{sae2021j3016} & Who performs the driving task and who handles fallback & Conditions of operation \\
\addlinespace[3pt]
Levels of AGI \citep{morris2024levelsofagi} & Performance and generality & Human--AI interaction \\
\addlinespace[3pt]
Embodied AGI levels \citep{wang2025embodiedagi} & Task generality, sensing, cognition, and real-time response & --- \\
\addlinespace[3pt]
Medical robot autonomy \citep{yang2017medicalrobotics,schmidgall2024surgery} & The changing role of clinicians & --- \\
\addlinespace[3pt]
Envisioning Agentic Robotics \citep{grid2026envisioning} & The work a robot can reliably take on, from primitives to standing roles & Continual improvement, as a research direction \\
\addlinespace[3pt]
Agentic Embodied Intelligence \citep{aei2026agentic} & Online execution autonomy and human--robot responsibility, bundling self-evolution into L5 & --- \\
\addlinespace[3pt]
Physical RSI \citep{zhou2026physicalrsi} & What an update changes and whether its gains extend across tasks & --- \\
\addlinespace[3pt]
\textbf{LoEI (ours)} & Whether gains from operation persist on later jobs against a matched control, and who helped & Capability breadth \\
\bottomrule
\end{tabular}
\end{table}

Most schemes grade capability or the division of work at one point in time. \citet{morris2024levelsofagi} classify AGI by performance and generality and put human--AI interaction on a separate scale. \citet{wang2025embodiedagi} grade embodied AGI by task generality, sensing, cognition, and real-time response. Medical robotics uses autonomy levels to describe the changing role of clinicians \citep{yang2017medicalrobotics,schmidgall2024surgery}. Envisioning Agentic Robotics grades the work a robot can reliably take on, from primitives to standing roles, and names continual improvement as a research direction \citep{grid2026envisioning}. Towards Agentic Embodied Intelligence defines an L0--L5 ladder of online execution autonomy and human--robot responsibility across the system stack, placing language-guided VLA policies at L3 and bundling lifelong self-evolution into L5 \citep{aei2026agentic}; LoEI instead separates capability breadth from learning autonomy, places frozen generalists at L2, and devotes L3--L5 to testing retained gains during deployment. Together, these schemes primarily grade what a robot can execute at deployment and how much supervision it needs, rather than how it acquires and verifies retained gains from operating experience afterward.

Recent work on physical self-improvement does ask that question, though from complementary angles. The L0--L5 framework of \citet{zhou2026physicalrsi} grades updates by what component changes and whether gains extend across tasks, rather than grading a deployed system over time. \citet{luo2026physical2rsi} compare matched learners to test whether past repair experience genuinely improves the component that revises a learning procedure, and PhysRSI-Eval checks whether code or memory kept in a simulated workspace helps on later attempts by freezing or transferring that workspace \citep{physrsie2026}. From an architectural and scaling perspective, \citet{dong2026eva} propose Embodied Virtual-to-Real Agents (EVA), mapping how general-purpose foundation-model agents can scale self-improvement from simulated worlds into real-world co-evolution across environments, models, harnesses, and embodiments. LoEI complements these lines from a model-agnostic deployment angle: it grades any embodied system by whether gains from operating experience persist on later jobs against a matched control held fixed, accounts for human help, and audits public evidence across existing systems (\Cref{sec:terms,app:protocols,app:audit}).

\begin{table}[t]
\centering\small\setlength{\tabcolsep}{4pt}
\caption{\textbf{Research and evaluation resources for embodied AI.} This December 2026 snapshot shows where to find prior work, tools for running evaluations, and collections of reported scores. The LoEI benchmark collection links scores to their original sources and test settings so readers can check which results are comparable.}
\label{tab:related-artifacts}
\begin{tabular}{@{}>{\raggedright\arraybackslash}p{4.1cm}>{\raggedright\arraybackslash}p{4.1cm}>{\raggedright\arraybackslash}p{7.5cm}@{}}
\toprule
\textbf{Resource} & \textbf{Focus} & \textbf{What readers can use} \\
\midrule
LoEI companion collection & Embodied benchmarks & Reported results linked to their sources and settings \\
\addlinespace[3pt]
Physical RSI \citep{zhou2026physicalrsi} & Self-improvement & Literature map organized by claim and evidence \\
\addlinespace[3pt]
PhysRSI-Eval \citep{physrsie2026} & Improvement through interaction & Simulation tasks with scores across successive rounds \\
\addlinespace[3pt]
Towards Agentic Robots \citep{qin2026agenticrobots} & Agentic robots & Literature organized by models, data, environments, and harnesses \\
\addlinespace[3pt]
vla-eval \citep{vlaeval2026} & VLA evaluation & Unified simulation interface and selected reproduced results \\
\addlinespace[3pt]
Physical AI \citep{zhang2026physicalai} & Physical AI landscape & Literature organized by technical area \\
\addlinespace[3pt]
Evo-SOTA.io \citep{evosota2026} & Manipulation & Results grouped by evaluation suite \\
\addlinespace[3pt]
Papers with Code \citep{pwc} & Machine learning & Historical collections of task results \\
\bottomrule
\end{tabular}
\end{table}

Surveys of related fields supply the mechanisms that such a test has to hold fixed or vary. Developmental robotics, intrinsic motivation, open-ended curricula, and continual learning study how agents choose what to learn and how they keep it \citep{schmidhuber1991curiosity,oudeyer2007intrinsic,poet2019,mccloskey1989catastrophic,kirkpatrick2017ewc}. \citet{gao2025selfevolving} organize self-evolution in digital agents by what changes, when, how, and where. Towards Agentic Robots maps the roles of models, data, environments, and harnesses \citep{qin2026agenticrobots}, and Physical AI: Concepts, Techniques, and Challenges covers physical perception, action, and feedback \citep{zhang2026physicalai}. Reviews of world models, edge deployment, safety, and memory cover individual parts of this picture \citep{long2025simulators,edgesurvey2026,safelonghorizon2026,guo2026memoryevolution}. \Cref{tab:related-artifacts} lists the resources that readers can use directly, including the LoEI benchmark collection, which keeps the test settings needed to compare reported scores (\Cref{app:aggregation}).
\FloatBarrier

\section{Levels of Embodied Intelligence}
\label{sec:levels}

This section answers two questions about a deployed robot: what it can be expected to do when it starts a job, and what it can learn by doing that job. The first question concerns \emph{capability breadth}, the range of tasks, bodies, and settings in which a system has been shown to work. Breadth matters when choosing a robot for a new site. The second question concerns learning during operation, which matters once the robot has arrived and meets recurring failures or new demands. \Cref{sec:leveldefs} defines the six levels, \Cref{sec:terms} explains the test that a level claim must pass, and \Cref{sec:frontier} places current systems on the levels.

\subsection{The Six Levels}
\label{sec:leveldefs}

Each level calls for a different kind of evidence, so we separate them by the demonstration they require. The first three levels ask where a fixed repertoire comes from: engineers can specify the behavior, train it for one kind of work, or train it to cover several kinds of work. The last three levels ask what happens after deployment, and grasping experiments show why this needs its own test. \citet{julian2021neverstop} tested an existing policy under changed lighting and gripper geometry and then measured how much further training on new grasps improved it. LoEI carries that distinction into deployment through three questions. Can the system carry a gain from one job into later jobs? Can it keep adding skills on its own while keeping the ones people already rely on? Can it improve how it learns the next skill? \Cref{tab:levels} summarizes the evidence needed for each level.

\begin{table}[!t]
  \centering
  \caption{\textbf{Levels of Embodied Intelligence.} The six levels distinguish programmed behavior (L0), a learned specialty (L1), a fixed generalist repertoire (L2), retained gains from practice (L3), self-initiated learning that preserves earlier skills (L4), and improvement of the learning procedure (L5).}
  \label{tab:levels}
  \begingroup
  \normalsize
\setlength{\tabcolsep}{6pt}
\renewcommand{\arraystretch}{1.16}
\setlength{\extrarowheight}{1pt}
\hyphenpenalty=10000
\exhyphenpenalty=10000
\newcommand{\LoEILevel}[2]{{\color{templateaccent}\sffamily\bfseries\large #1}\par\vspace{2pt}\textbf{#2}}
\newcommand{\LoEILead}[1]{{\bfseries #1}\par\vspace{2pt}}
\newcommand{\LoEIHead}[1]{\textcolor{white}{\textbf{#1}}}
\newcommand{\LoEIBand}[1]{\multicolumn{4}{l}{\cellcolor{templateaccent!9}\rule[-4pt]{0pt}{17pt}\textcolor{templateaccent}{\textbf{#1}}}}

  \renewcommand{\arraystretch}{1.08}
  \setlength{\extrarowheight}{0.5pt}
  \begin{tabular}{>{\raggedright\arraybackslash}p{\dimexpr.15\linewidth-2\tabcolsep\relax}>{\raggedright\arraybackslash}p{\dimexpr.29\linewidth-2\tabcolsep\relax}>{\raggedright\arraybackslash}p{\dimexpr.24\linewidth-2\tabcolsep\relax}>{\raggedright\arraybackslash}p{\dimexpr.32\linewidth-2\tabcolsep\relax}}
    \rowcolor{templatetitle}
    \LoEIHead{Level} & \LoEIHead{What the system does} & \LoEIHead{What distinguishes it} & \LoEIHead{Examples and evidence} \\[4pt]
    \LoEIBand{L0--L2: from specified behavior to frozen generalists} \\[3pt]
    \LoEILevel{L0}{Scripted} &
    \LoEILead{Execute specified behavior.} A fixed program or control law specifies behavior. &
    Feedback regulates execution under the specified control law. &
    Handwritten scripts; fixed PID controllers; model-based control without a learned component. \\[2.5pt]
    \midrule
    \LoEILevel{L1}{Specialist} &
    \LoEILead{Learn a bounded task family.} Demonstrations or rewards train a specialist policy. &
    Learned competence distinguishes L1 from L0; single-task-family scope separates it from a pretrained generalist. &
    ACT~\citep{zhao2023act} and Diffusion Policy~\citep{chi2023diffusionpolicy}, in specialist evaluation settings. \\[2.5pt]
    \midrule
    \LoEILevel{L2}{Generalist} &
    \LoEILead{Generalize without lasting learning.} Pretraining covers multiple kinds of work, but the repertoire stays frozen after deployment. &
    Multi-task pretraining separates L2 from L1, while staying frozen. Replanning and transient context adaptation do not establish lasting learning. &
    \textbf{Frozen deployments:} RT-2~\citep{brohan2023rt2}, OpenVLA~\citep{kim2024openvla}, and \piz{}~\citep{black2024pi0}. \\[2.5pt]
    \LoEIBand{L3--L5: from learning through experience to improving the learner} \\[3pt]
    \LoEILevel{L3}{Self-Practice} &
    \LoEILead{Improve through operating experience.} Interactions persistently improve weights, memory, skills, or execution code, with bounded human assistance. &
    Crosses from frozen use to retained learning: repeated tests show lasting gains against a matched control, with logged help and breadth. &
    \textbf{Candidate mechanisms:} \pist{}~\citep{pi06star2025} and HIL-SERL~\citep{luo2024hilserl}. Their reports do not establish full L3. \\[2.5pt]
    \midrule
    \LoEILevel{L4}{Lifelong Intelligence} &
    \LoEILead{Accumulate and retain skills.} The system identifies learning needs and initiates cycles that build a lasting repertoire. &
    New skill families are added through self-initiated learning; independent tests verify that earlier skills remain usable. &
    \textbf{Research goal:} build and validate a growing repertoire across self-initiated learning cycles. \\[2.5pt]
    \midrule
    \LoEILevel{L5}{Embodied AGI} &
    \LoEILead{Improve how future learning works.} The system revises how it collects experience, trains, tests updates, or adapts its model, data, and hardware setup for learning. &
    Revisions benefit subsequent learning cycles and are validated on the physical system. &
    \textbf{Research target:} a revised practice or evaluation procedure helps fresh learners on unfamiliar failures (\Cref{sec:scalerroute}). \\[2.5pt]
    \bottomrule
  \end{tabular}
  \par\vspace{4pt}
  \begin{minipage}{\linewidth}\small\raggedright
    \textbf{How to read the table.} A level refers to a specified system and setting; L0--L2 classify the fixed pre-deployment repertoire, while L3--L5 classify post-deployment learning regardless of initial breadth. Report task scope, test conditions, and human help (\Cref{app:protocols,app:audit}).
  \end{minipage}
  \endgroup
\end{table}

\Needspace{3\baselineskip}
We follow one robot arm at a workbench through all six levels. At \textbf{L0}, the arm returns a tool by following a program that specifies how to find, pick up, and place it. Such a program can still react to feedback. In a GelSight experiment, for example, detecting slip triggers a preset release and a firmer regrasp \citep{dong2017gelsight}. The response is written in advance, however, so the robot does not learn from the slip.

At \textbf{L1}, the arm learns to grasp a family of tools from demonstrations or rewards. QT-Opt learned grasping from rewards on physical trials and was tested on objects absent from training \citep{kalashnikov2018qtopt}. The learned grasp is what separates L1 from L0, and tests on unfamiliar objects show how far the skill reaches within the same kind of work.

At \textbf{L2}, the arm uses one learned repertoire for different kinds of work: sorting components, wiping the surface, and putting tools away. More tool shapes would only strengthen the case for a grasping specialist, so evidence for a generalist has to come from different kinds of work. RT-2, for instance, combines web vision--language data with robot trajectories so one policy handles varied manipulation tasks across unfamiliar objects, backgrounds, and environments \citep{brohan2023rt2}. An L2 system can still change its decisions during a job; SayCan selects among existing skills based on the instruction and the robot's current state \citep{ahn2022saycan}. The repertoire itself stays fixed after deployment: offline pretraining sets how broadly the robot generalizes when it arrives, but cannot eliminate site-specific failures on its own. Pushing generalist competence beyond that frozen ceiling requires crossing to L3, where operating experience carries over from one job to the next.

At \textbf{L3}, the arm keeps what it learns from use. Crossing into L3 marks a shift from frozen deployment to retained learning rather than a jump in initial task count: a narrow specialist that reliably retains improvements from physical trials and a broad generalist that does the same both pursue L3, with their different task scopes reported separately as capability breadth. Suppose the arm repeatedly loses a tool as it lifts it. An L3 system uses those attempts to change its grasp and keeps the better grasp for later jobs, with limited and recorded human help. The change can live in weights, persistent memory, or executable skills \citep{zhou2026physicalrsi}. Not every change counts, though. Updating where a tool is kept only refreshes a fact about the bench, whereas learning a better way to search for misplaced tools changes how the robot works on later jobs. The claim also has to show who helped, because help can hide much of the work. Fleet-DAgger made this concrete by measuring performance alongside the human effort needed to supervise a fleet in physical block-pushing trials \citep{hoque2023fleetdagger}. \Cref{sec:terms} describes how an L3 claim is tested.

At \textbf{L4}, the arm decides what to learn next and keeps its earlier skills working. At the workbench, it might notice that an empty parts feeder stops its work every shift and start learning to refill it. It must still sort parts, clean the bench, and return tools after each learning cycle. Voyager shows how an automatic curriculum can propose new goals as an agent explores Minecraft \citep{wang2023voyager}. Keeping old skills is the harder part on hardware: in real-robot jar-opening experiments, learning a new opening motion could reduce success on earlier ones \citep{du2026memoryanchors}. An L4 evaluation therefore records which learning needs the system found on its own and retests earlier skills each time new work is added.

\begin{table}[t]
\centering\small
\caption{\textbf{Key terms.} These terms define what an L3--L5 claim must show. \Cref{app:protocols} gives the numerical thresholds used in the audit.}
\label{tab:terms}
\setlength{\tabcolsep}{5pt}
\renewcommand{\arraystretch}{1.12}
\begin{tabular}{@{}>{\raggedright\arraybackslash}p{0.2\linewidth}>{\raggedright\arraybackslash}p{0.5\linewidth}>{\raggedright\arraybackslash}p{0.24\linewidth}@{}}
\toprule
\textbf{Term} & \textbf{Meaning} & \textbf{Workbench example} \\
\midrule
Operating period & A stretch of normal work after deployment, such as a shift or a week. The system can already do the job when the period starts. & Monday's shift and the next week's shifts. \\
\addlinespace[3pt]
Learning cycle & One round of collecting experience, producing an update, testing it, and deciding whether to keep it. & Practicing a new grasp between shifts. \\
\addlinespace[3pt]
Retained update & A change that outlasts the job and that later jobs can use. It can live in weights, persistent memory, a skill library, or code. Refreshing a fact about the scene does not count. & A better grasp for a replacement tool, not the tool's new location. \\
\addlinespace[3pt]
Held-out tasks & Test tasks or instances kept apart from practice, so that a gain on them is not memorization of practiced cases. & Tools and placements the robot did not practice on. \\
\addlinespace[3pt]
Matched control & A copy of the system that starts from the same checkpoint and does the same work under the same rules for help, with the update under test switched off. & A second arm, or the same arm run in interleaved shifts, with repairs switched off. \\
\addlinespace[3pt]
Human assistance & Demonstrations, resets, corrections, and approvals supplied by people. It is counted for both copies. & An operator re-hangs a dropped tool. \\
\addlinespace[3pt]
Evidence card & A short record of what changed, how it was learned, who helped, and how the system did on later held-out tests (\Cref{tab:evidence-card}). & The report for the new grasp. \\
\bottomrule
\end{tabular}
\end{table}

At \textbf{L5}, the arm improves how it learns. Suppose its practice routine rewards putting a tool roughly in place even when the tool is too loose to stay there. An L5 system could revise that check so that future learning favors a secure placement. Better placement by one policy is only a gain for that policy, whereas a better check helps every later learner. Because an integrated robot learns through its model, data pipeline, evaluation checks, and physical hardware, L5 revisions can span any of these elements when they change how later skills are acquired. The test therefore uses new learners, an idea with a precedent in neural-network training, where a learned update rule was tested on new networks of different widths and depths \citep{andrychowicz2016learnedoptimizer}. Following \citet{luo2026physical2rsi}, we compare the old and new procedures from the same starting point with comparable resources, on unfamiliar failures, and with the same independent physical tests (\Cref{sec:scalerroute}).

\subsection{Key Terms and the Level Test}
\label{sec:terms}

\begin{figure}[t]
  \centering
  \begin{tikzpicture}[
  x=1cm, y=1cm,
  font=\rmfamily\footnotesize,
  >={Stealth[length=1.9mm,width=1.5mm]},
  title/.style={font=\sffamily\scriptsize},
  note/.style={font=\rmfamily\scriptsize\itshape, text=templatebodytext!70},
  lane/.style={rounded corners=6pt, line width=0.5pt},
  work/.style={rounded corners=2.5pt, minimum width=1.3cm, minimum height=0.52cm,
               inner sep=0pt, font=\rmfamily\scriptsize, fill=white, line width=0.5pt},
  test/.style={circle, minimum size=0.48cm, inner sep=0pt, fill=white, line width=0.6pt},
  keep/.style={circle, minimum size=0.28cm, inner sep=0pt, line width=0.6pt},
  chip/.style={rounded corners=2.5pt, draw=templatebodytext!25, fill=white,
               inner xsep=4.5pt, inner ysep=3pt, font=\rmfamily\scriptsize, text=templatebodytext},
]
  \def\yU{1.05}
  \def\yC{-1.05}
  \def\dy{-0.06}
  \def\h{0.74}
  \def\xL{2.6}
  \def\xR{12.1}

  \draw[->, templatebodytext!40, line width=0.5pt] (\xL+0.1,2.2) -- (\xR,2.2);
  \node[note, anchor=east] at (\xL,2.2) {later operating periods};
  \foreach \cx/\lab in {4.3/Period 1, 7.35/Period 2, 10.4/Period 3}{
    \draw[templatebodytext!40, line width=0.5pt] (\cx,2.12) -- (\cx,2.28);
    \node[font=\rmfamily\scriptsize, text=templatebodytext!80, above] at (\cx,2.27) {\lab};
  }

  \draw[lane, draw=templateaccent!40, fill=templateaccent!5] (\xL,\yU-\h) rectangle (\xR,\yU+\h);
  \draw[lane, draw=templatebodytext!25, fill=templatebodytext!3] (\xL,\yC-\h) rectangle (\xR,\yC+\h);

  \node[title, text=templateaccent, anchor=west] (tU) at (\xL+0.15,\yU+0.47) {Updated copy};
  \node[note, anchor=west, inner xsep=2pt] at (tU.east) {keeps what it learns};
  \node[title, text=templatebodytext, anchor=west] (tC) at (\xL+0.15,\yC+0.47) {Matched control};
  \node[note, anchor=west, inner xsep=2pt] at (tC.east) {same work and help rules};

  \draw[templateaccent!50, line width=0.6pt] (\xL+0.15,\yU+\dy) -- (\xR-0.15,\yU+\dy);
  \draw[templatebodytext!30, line width=0.6pt] (\xL+0.15,\yC+\dy) -- (\xR-0.15,\yC+\dy);

  \foreach \cx [count=\i] in {4.3,7.35,10.4}{
    \node[work, draw=templateaccent!65, text=templateaccent!90!black] at (\cx-0.55,\yU+\dy) {work};
    \node[work, draw=templatebodytext!40, text=templatebodytext!85] at (\cx-0.55,\yC+\dy) {work};
    \node[test, draw=templateaccent] (tu\i) at (\cx+0.65,\yU+\dy) {};
    \node[test, draw=templatebodytext!55] (tc\i) at (\cx+0.65,\yC+\dy) {};
    \draw[templateaccent, line width=0.8pt, line cap=round, line join=round]
      ($(tu\i)+(-0.11,0.00)$) -- ($(tu\i)+(-0.03,-0.08)$) -- ($(tu\i)+(0.12,0.09)$);
    \draw[templatebodytext!65, line width=0.8pt, line cap=round, line join=round]
      ($(tc\i)+(-0.11,0.00)$) -- ($(tc\i)+(-0.03,-0.08)$) -- ($(tc\i)+(0.12,0.09)$);
    \draw[templatebodytext!35, dash pattern=on 1.5pt off 1.5pt, line width=0.5pt]
      (\cx+0.65,\yU-\h) -- (\cx+0.65,\yC+\h);
  }
  \node[note, anchor=east] at (4.3+0.57,0) {interleaved tests};

  \foreach \kx in {5.825,8.875}{
    \node[keep, fill=templateaccent, draw=templateaccent] (k) at (\kx,\yU+\dy) {};
    \draw[white, line width=0.7pt, line cap=round]
      ($(k)+(-0.075,0)$) -- ($(k)+(0.075,0)$) ($(k)+(0,-0.075)$) -- ($(k)+(0,0.075)$);
    \node[keep, fill=white, draw=templatebodytext!50] (o) at (\kx,\yC+\dy) {};
    \draw[templatebodytext!50, line width=0.6pt, line cap=round]
      ($(o)+(-0.085,-0.085)$) -- ($(o)+(0.085,0.085)$);
  }
  \node[note, text=templateaccent!85!black] at (5.825,\yU-0.5) {update kept};
  \node[note] at (5.825,\yC-0.5) {update off};

  \node[rounded corners=4pt, draw=templatebodytext!45, fill=white, line width=0.6pt,
        text width=1.85cm, align=center, minimum height=1.3cm, inner sep=4pt]
        (ck) at (1.05,0) {{\sffamily\scriptsize Same checkpoint}\\[2pt]{\scriptsize\color{templatebodytext!75}can already\\do the job}};
  \draw[->, templateaccent!75, line width=0.6pt] (ck.east) to[out=0,in=180] (\xL,\yU+\dy);
  \draw[->, templatebodytext!45, line width=0.6pt] (ck.east) to[out=0,in=180] (\xL,\yC+\dy);

  \node[rounded corners=4pt, draw=templateaccent, fill=templateaccent!9, line width=0.7pt,
        text width=2.35cm, align=center, minimum height=1.5cm, inner sep=4pt]
        (gain) at (14.2,0) {{\sffamily\scriptsize\color{templateaccent}Gain from the\\retained update}\\[3pt]{\scriptsize updated $-$ control\\on held-out tests}};
  \draw[->, templateaccent!75, line width=0.6pt] (\xR,\yU+\dy) to[out=0,in=180] (gain.west);
  \draw[->, templatebodytext!45, line width=0.6pt] (\xR,\yC+\dy) to[out=0,in=180] (gain.west);

  \draw[rounded corners=5pt, draw=templatebodytext!20, fill=templatebackground, line width=0.5pt]
    ($(ck.west)+(0,-2.98)$) rectangle ($(gain.east)+(0,-2.26)$);
  \node[title, text=templatebodytext, anchor=west] (ec) at ($(ck.west)+(0.25,-2.62)$) {Evidence card};
  \node[chip, right=9pt of ec] (c1) {what changed, and how};
  \node[chip, right=5pt of c1] (c2) {who helped and approved};
  \node[chip, right=5pt of c2] (c3) {later held-out results};
  \node[chip, right=5pt of c3] (c4) {earlier skills retested};
\end{tikzpicture}
  \caption{\textbf{Testing a retained update.} Two copies start from the same checkpoint and do the same work under the same rules for human help. Filled markers show where the updated copy keeps what it has learned; hollow markers show the same points in the matched control, where the update is switched off. Check marks are held-out tests, interleaved between the two copies in each later operating period. The difference in their results estimates the gain from the retained update, and the evidence card records how that gain was obtained.}
  \label{fig:evidence-test}
\end{figure}
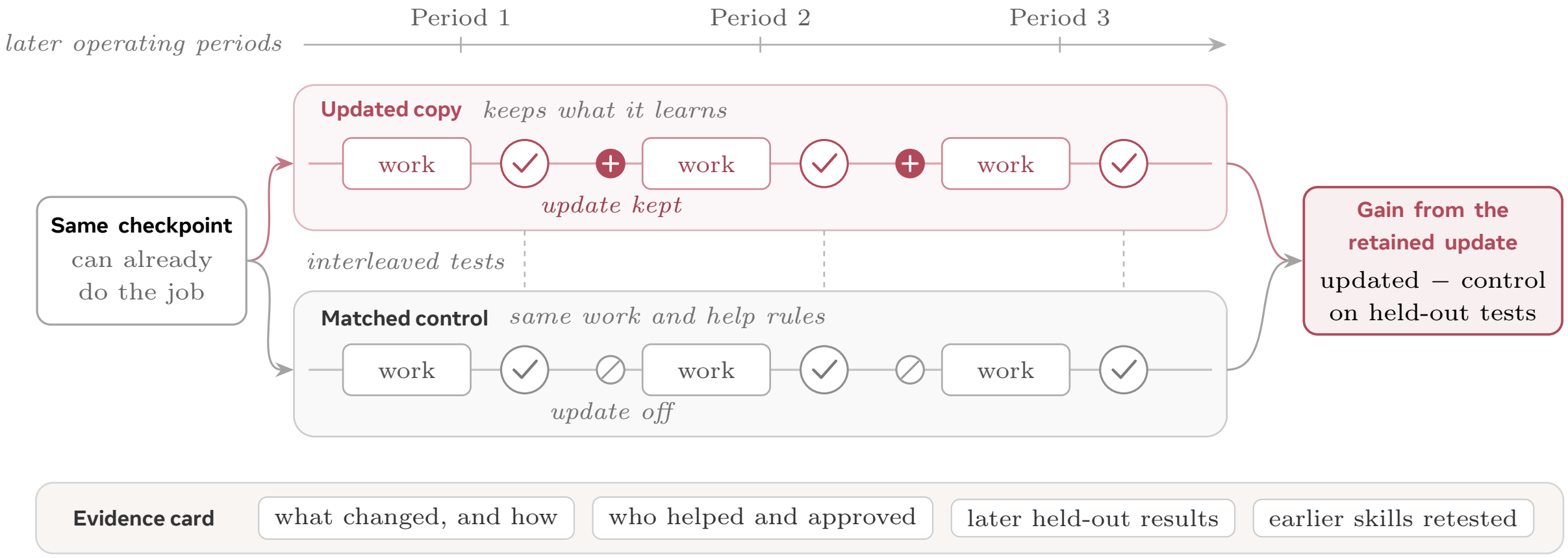

The higher levels depend on a few terms that recur throughout the paper. \Cref{tab:terms} defines them in one place, and \Cref{fig:evidence-test} shows how they fit together in a test.

A level claim compares two copies of the same system rather than one system before and after. The reason is that later results can change for many reasons other than learning, such as a new batch of tools, a recalibrated camera, or an easier week of jobs. Both copies start from the same checkpoint, do the same work (on paired hardware or in interleaved sessions on one robot), and receive help under the same rules. Only the updated copy keeps what it learns, so the matched control shows what would have happened without the update. Both copies are then tested on held-out tasks across later operating periods, with trials interleaved so that changes at the site affect both equally. The difference between them estimates the gain from the retained update.

What to switch off in the control depends on where the update lives. For a skill retained in memory, both copies can use the earlier skill library, but only the updated copy can retrieve the new skill. If the robot can update both its policy and its skill library, the report should state which updates were on, and separate controls can test the contribution of each. The test also starts only after the system can already do the job. DayDreamer, for example, shows that a robot can learn to walk from scratch through physical interaction \citep{wu2022daydreamer}, but learning from scratch answers a different question from learning during later use. In virtual settings, the number of interactions, updates, and compute takes the place of calendar time.

The comparison estimates the gain, but it does not show who did the work. The evidence card therefore records the operating conditions and who chose the repair, reset the scene, and approved the update (\Cref{tab:evidence-card}). \Cref{app:protocols} gives the thresholds that the audit used for each part of the test.

\subsection{Where Current Systems Stand}
\label{sec:matrix}
\label{sec:frontier}

\begin{figure}[t]
  \centering
  \includegraphics[width=1.0\linewidth]{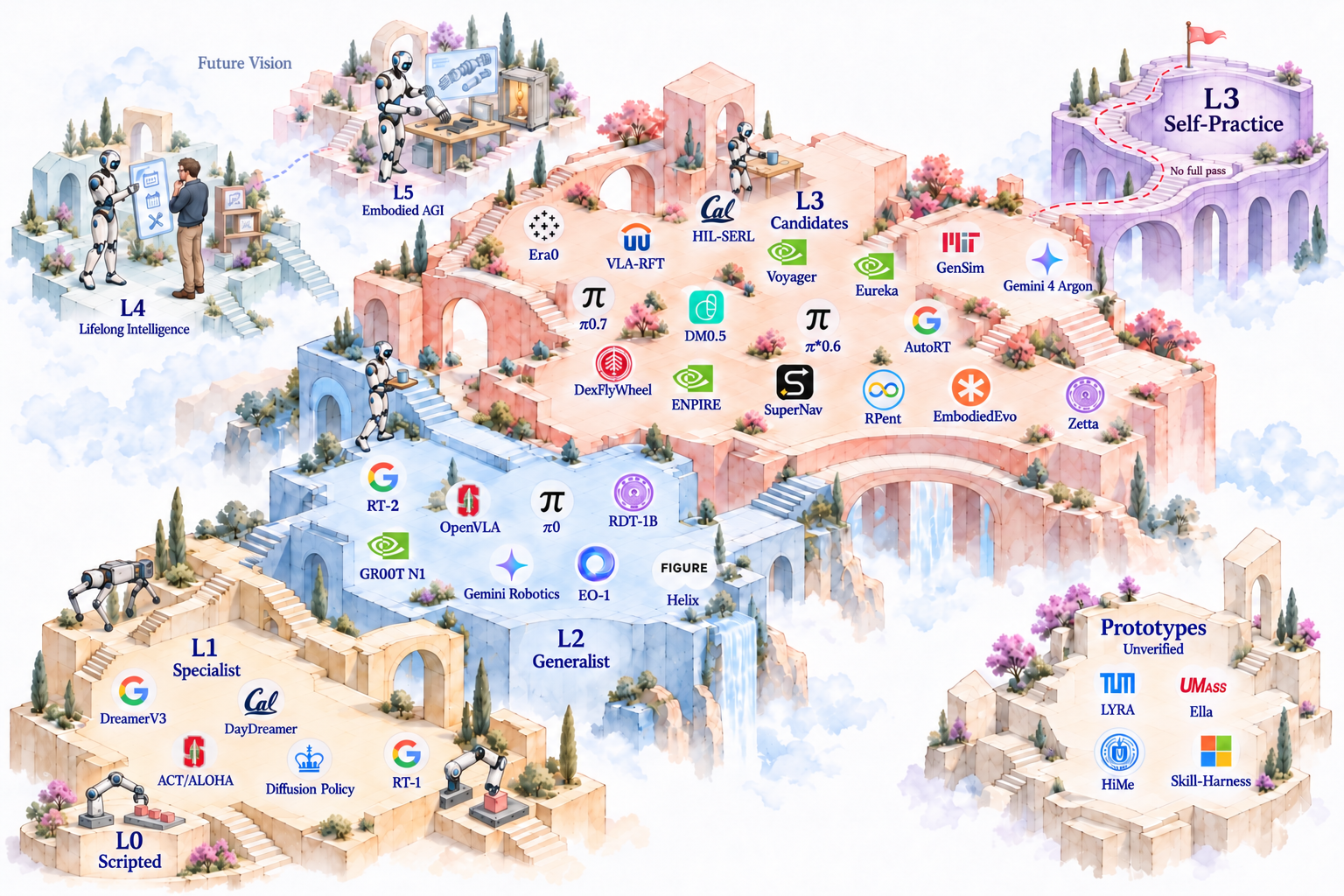}
  \caption{\textbf{Research toward self-evolving embodied systems.} None of the \NAudit{} audited systems met all L3 evidence criteria (\Cref{app:audit}). The L3 Candidates plateau shows systems with learning mechanisms whose public evidence has not established full L3. L4 and L5 illustrate research goals. System sources are in \Cref{app:inventory}.}
  \label{fig:levels-matrix}
\end{figure}

With these terms in place, we can explain why strong results on new tasks and evidence of sustained learning usually appear in different papers. Our system inventory covers \NA{} agent systems and \NC{} components, and \Cref{fig:levels-matrix} shows examples from it. A separate audit then examined \NAudit{} of these systems, chosen because they report improvement or related mechanisms, using the public evidence available at the October 13, 2026 cutoff (\Cref{app:audit}).

Current generalists show how far a fixed repertoire can reach. ACT trains separate policies from teleoperated demonstrations for jobs such as opening a container or threading a strap, so it shows what a learned specialist can do on hardware \citep{zhao2023act}. RT-2, by contrast, trains on web vision--language data together with robot trajectories and is evaluated on unfamiliar objects, backgrounds, and environments \citep{brohan2023rt2}. OpenVLA evaluates one pretrained policy directly on two robot platforms and studies fine-tuning for new setups separately \citep{kim2024openvla}. These fixed-policy evaluations illustrate L2. The step from ACT to these generalists widens the range of work, but none of these evaluations follows what the policy learns after it starts working.

The L3 candidates in \Cref{fig:levels-matrix} take that next step across different capability breadths, though each covers only part of the L3 test. On a narrow task scope, HIL-SERL combines operator corrections with the robot's own experience to improve manipulation policies during training sessions lasting hours \citep{luo2024hilserl}. Starting from a broader generalist base, \pist{} feeds experience from policy rollouts, with expert corrections in some experiments, into later offline reinforcement-learning updates \citep{pi06star2025}. AutoRT shows the scale at which such experience can be collected: its fleet gathered data over seven months, and a separate experiment found that adding those data when fine-tuning RT-1 improved the reported picking and wiping tests \citep{google2024autort}. The seven months describe how long the fleet collected data, whereas the picking and wiping tests describe one later policy. An L3 claim needs both at once: gains followed across later operating periods, a matched control that isolates the retained update, and a record of the help required. None of the \NAudit{} audited systems had public evidence for that full comparison.

The higher levels have even less direct evidence, so we can only point to their parts. In Minecraft, Voyager proposes new objectives, saves successful action programs, and uses its skill library on novel tasks in a new world \citep{wang2023voyager}. LYRA reuses code for new physical manipulation tasks, although users choose the learning tasks and guide skill acquisition \citep{lyra2025}. Voyager thus shows how an agent can start its own learning cycles, while LYRA shows how earlier skills can be combined for new physical work; a physical L4 test would need both together, plus retention checks. For L5, ENPIRE uses physical trials to revise policies and training code. In one experiment, the researchers appended the agent's notes from pin insertion to the instructions for a new run on GPU insertion \citep{enpire2026}. An L5 test would compare learning with and without such a revision from the same starting point across a set of unfamiliar failures.

Taken together, current systems have broad fixed repertoires and several ways to improve one policy or skill from experience. What is missing is a system that collects the right experience, tests each update, and keeps what already works, all during ordinary use. \Cref{sec:landscape} analyzes the methods that support each of these duties.

\ifdefined\BenchmarkTableFont\else
\newcommand{\BenchmarkTableFont}{\normalfont}
\newcommand{\BenchHead}[1]{\begin{tabular}{@{}c@{}}#1\end{tabular}}
\colorlet{benchmarktype}{black!8}
\definecolor{benchmarkpurple}{HTML}{F5F1FA}
\definecolor{benchmarkgreen}{HTML}{F0F3E8}
\fi

\Needspace{6\baselineskip}
\section{The Technical Landscape}
\label{sec:landscape}

\begin{figure}[t]
  \centering
  \includegraphics[width=1.0\linewidth]{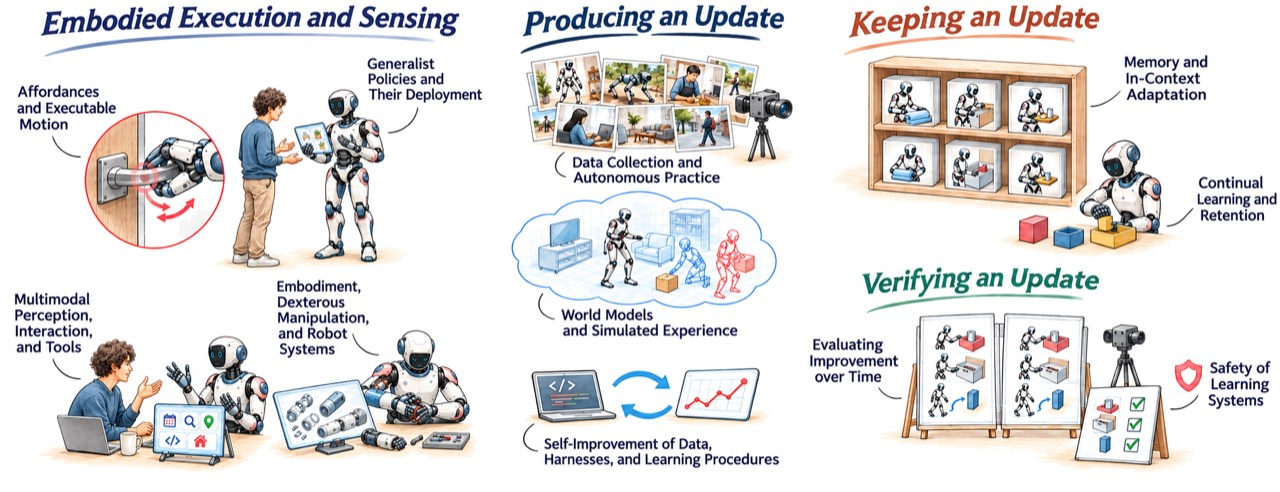}
  \caption{\textbf{The embodied stack and the learning loop.} Left, embodied execution and sensing (policies, motion, hardware, and multimodal interaction) execute work and define where updates land. Middle, data collection, world models, and adaptation procedures produce candidate changes. Lower right, evaluation and safety checks verify whether a change improves later work and can remain in use. Upper right, memory and continual learning keep accepted changes across jobs while retaining earlier skills. The four regions correspond to the method groups in \Cref{sec:substrate,sec:produce,sec:verify,sec:keep}.}
  \label{fig:technical-landscape}
\end{figure}

This section analyzes the embodied stack and learning mechanisms a robot needs to move beyond L2, that is, to learn from its own work and keep what it learns. We separate the acting and sensing substrate from the three learning-loop stages and map each area to the evaluation protocol (\Cref{tab:technical-map}):
\begin{itemize}[leftmargin=1.5em,itemsep=1pt,topsep=2pt]
\item \textbf{Embodied execution and sensing} (\Cref{sec:substrate}): the policies, motion interfaces, hardware, and multimodal perception that execute work, expose failure signals, and define where an update can land.
\item \textbf{Producing an update} (\Cref{sec:produce}): where experience comes from, how simulators and world models expand practice, and the adaptation procedures that turn experience into a candidate change.
\item \textbf{Verifying an update} (\Cref{sec:verify}): how to test whether the change helps on later jobs and how to keep trials and releases safe.
\item \textbf{Keeping an update} (\Cref{sec:keep}): how memory and continual learning carry the change into later jobs without breaking earlier skills.
\end{itemize}
\Cref{sec:scope} first states which work we include and how large this literature is. Each later subsection opens with a one-sentence takeaway and ends with what its methods mean for a level claim. \Cref{fig:technical-landscape} maps these four groups across the embodied stack and learning loop (\Cref{sec:substrate,sec:produce,sec:verify,sec:keep}).

\begin{table}[t]
\centering
\caption{\textbf{A guide to the technical landscape.} The areas separate the embodied execution and sensing substrate from the three learning-loop stages: producing an update, verifying it, and keeping it. Each row pairs a question with representative methods and the evidence needed to assess their role.}\label{tab:technical-map}
\vspace{2pt}
\begingroup
\footnotesize
\setlength{\tabcolsep}{3pt}
\renewcommand{\arraystretch}{1.12}
\newcommand{\MapGroup}[1]{\multicolumn{4}{@{}l}{\textbf{#1}}\\[1pt]}
\begin{tabular}{@{}>{\raggedright\arraybackslash}p{0.14\linewidth}>{\raggedright\arraybackslash}p{0.23\linewidth}>{\raggedright\arraybackslash}p{0.29\linewidth}>{\raggedright\arraybackslash}p{0.27\linewidth}@{}}
\toprule
\textbf{Area} & \textbf{Question} & \textbf{Representative methods} & \textbf{What to verify}\\
\midrule
\MapGroup{Embodied execution and sensing (\ref{sec:substrate})}
Policies (\ref{sec:vla}) & How are actions chosen? & Direct control through VLAs and selection of tools or skills through a harness \citep{kim2024openvla,ahn2022saycan,roboharness2026}. & Precision and latency under the same observations and execution budget.\\
\addlinespace[2pt]
Grounding and motion (\ref{sec:affordance}) & Where and how can an action be executed? & Visual grounding and geometric motion planning \citep{yu2026groundingpi,sundaralingam2023curobo}. & Whether feasible motion achieves the intended physical outcome.\\
\addlinespace[2pt]
Embodiment (\ref{sec:embodiment}) & How do sensing and control depend on the body? & Whole-body control, mobile manipulation, and force-based dexterity \citep{cao2026fact,mendonca2025continuously}. & Which skills still work after changes to the body, sensing, or contact.\\
\addlinespace[2pt]
Interaction (\ref{sec:omni}) & How does a robot interpret a request or correction? & Multimodal interpretation from image, video, text, and speech \citep{yao2024vita}. & Whether the robot identifies the right person and object and responds in time.\\
\midrule
\MapGroup{Producing an update (\ref{sec:produce})}
Data (\ref{sec:data}) & Where does training experience come from? & Physical demonstrations and simulated augmentation \citep{khazatsky2024droid,mimicgen2023}. & Origins of the data, feedback quality, and human effort.\\
\addlinespace[2pt]
World models (\ref{sec:worldmodels}) & How can prediction support practice or control? & Imagined practice, policy gradients, and jointly learned prediction and action \citep{hafner2023dreamerv3,liao2026supermimic,wang2026openwam}. & Whether generated experience or predictions improve control on hardware.\\
\addlinespace[2pt]
Improvement (\ref{sec:selfevolution}) & What changes when experience is used? & Policy, harness, and learning-procedure updates. ENPIRE studies real-robot improvement \citep{enpire2026}. & Which update produced the gain, and how much help it required.\\
\midrule
\MapGroup{Verifying an update (\ref{sec:verify})}
Evaluation (\ref{sec:evaluation}) & How should improvement be measured? & Task benchmarks and matched repeated trials \citep{liu2023libero,atreya2025roboarena}. & Gains and retained abilities on independent tests.\\
\addlinespace[2pt]
Safety (\ref{sec:safety}) & How can action and learning remain controllable? & Interruption and safe policy improvement \citep{orseau2016safe,laroche2019spi}. & Whether safeguards remain effective after an update.\\
\midrule
\MapGroup{Keeping an update (\ref{sec:keep})}
Memory (\ref{sec:memory}) & How can earlier experience help later decisions? & Scene memory, retrieval, and reusable skills, as in Voyager and RAX \citep{wang2023voyager,rax2026}. & What is retained, and whether stale facts are replaced.\\
\addlinespace[2pt]
Continual learning (\ref{sec:continual}) & How do earlier skills survive new learning? & Replay, frozen features, and task-specific adapters \citep{lopezpaz2017gem,rusu2017simtoreal,du2026memoryanchors}. & Whether earlier jobs still succeed after each update.\\
\bottomrule
\end{tabular}
\endgroup
\end{table}

\subsection{Scope and Literature Sample}
\label{sec:scope}

An embodied agent observes its environment, acts, and receives feedback. We include physical robots and agents in virtual environments, and we draw on digital agents where their methods inform robotics \citep{gao2025selfevolving}. Feedback can already improve execution within a single job. Adaptive control, for example, compensates for changes in dynamics \citep{astrom2008adaptive}, and a learned residual dynamics model can help an aerial manipulator track a trajectory with a changed payload \citep{yadav2026aerial}. Our question is different: we ask whether a gain carries into later work. We therefore focus on the acting and sensing substrate through which updates take effect and the methods that produce, verify, or keep such gains. The inventory records world models, datasets, and benchmarks as components.

\begin{figure}[tb]
  \centering
  \includegraphics[width=0.78\linewidth]{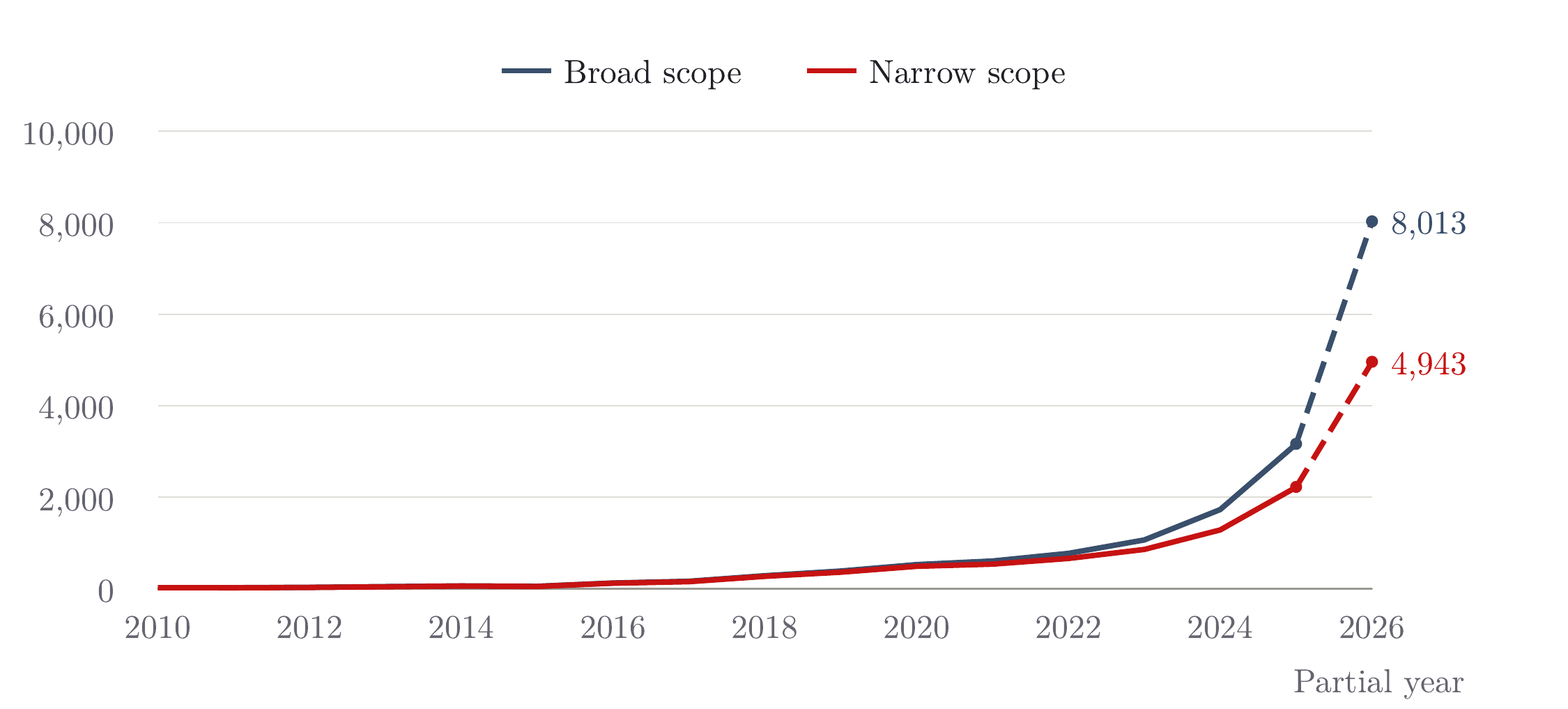}
  \caption{\textbf{Annual arXiv keyword matches.} Physical-robot matches account for most of the increase from 2023 to 2025. The widening gap shows the growing contribution of the five additional queries in the broad sample. Dashed segments lead to the partial 2026 counts through December 1. For search rules and annual counts, see \Cref{app:arxiv-search,app:arxiv-annual-counts}.}
  \label{fig:arxiv-trends}
\end{figure}

To gauge the size of this literature, we searched arXiv titles and abstracts with two scopes. The \emph{narrow scope} covers research aimed at physical robots, including simulation designed for hardware. The \emph{broad scope} adds virtual embodied agents and general-AI topics such as memory, tool use, and self-improvement (\Cref{app:arxiv-search}). \Cref{fig:arxiv-trends} shows that both grew sharply. Physical-robot matches rose from 848 in 2023 to 2,208 in 2025, which accounts for about two thirds of the broad increase, and both partial 2026 counts already exceed those for 2025. These are raw keyword counts, so overall arXiv volume and changing terminology also affect them.

\Cref{app:comentions} analyzes which topics appear together in the broad sample. Manipulation is the largest group (6,881 records), and its most frequent partner is simulation or transfer (2,185 shared records), while VLA and demonstration records likewise concentrate on manipulation. By contrast, memory, continual learning, and in-context learning form a much smaller group (632 records), mirroring the evidence gap noted in \Cref{sec:frontier}: substantial effort has focused on fixed manipulation capabilities, whereas sustained retention after deployment remains thinly studied. A keyword may name a method, a baseline, or an evaluation setting, so these counts show where attention goes but not how the methods work together on a robot. The rest of this section addresses that second question.

\subsection{Embodied Execution and Sensing}
\label{sec:substrate}

Before a robot can learn from operating experience, its execution and sensing stack determines what behaviors it can attempt, which failure signals it can observe, and which components an update can actually modify. \Cref{sec:vla} examines generalist policies and action-generation routes; \Cref{sec:affordance} covers grounding and executable motion; \Cref{sec:embodiment} examines physical bodies, dexterous hardware, and multi-robot or human interfaces; and \Cref{sec:omni} covers multimodal perception, dialogue, and contact sensing. Across all four layers, a level claim must specify which interfaces and hardware are held fixed during comparison and which layer receives the update.

\subsubsection{Generalist Policies and Their Deployment}
\label{sec:vla}

\takeaway{VLAs, world action models, and harness-driven VLMs differ in where an update can land and how fast the robot can respond, so comparisons must fix the interface, the feedback, and the timing.}

Learned controllers differ first in the actions they ask a robot to execute. In early visuomotor learning, guided policy search used training-time controllers with full state to teach a policy that produced motor effort commands from camera images and robot configuration on a PR2 \citep{levine2016visuomotor}. Vision--language--action (VLA) models bring visual and language pretraining into that control loop, and RT-2 transfers web-scale knowledge to manipulation \citep{brohan2023rt2}. They then differ in how they represent actions. OpenVLA uses discrete tokens, \piz{} uses flow matching for continuous action chunks, and RDT-1B applies diffusion-based control to bimanual tasks \citep{kim2024openvla,black2024pi0,chi2023diffusionpolicy,liu2024rdt}. ReconVLA, GR00T, and Gemini Robotics explore other training methods for generalist policies \citep{song2026reconvla,bjorck2025groot,geminirobotics2025}.

World action models (WAMs) bring prediction and action together during training or execution. \Cref{tab:world-model-roles} contrasts training-time predictive supervision in DSWAM with action-time predictive features in VPP2. GigaBrain-0.5M* uses world-model predictions during policy learning and adds expert corrections to its rollouts \citep{gigabrain2026}. OpenWAM varies how information flows between model streams, and AffordanceWAM feeds interaction features to the action expert \citep{wang2026openwam,you2026affordancewam}. Some designs organize actions as frame-level latents or variable-length events, while others train with physical-language targets and demonstrations from several sources \citep{abotm2026,wallwm2026,chen2026uniwam,liberai2026liber0}. LAW coordinates a VLM planner and a WAM executor by checking when a subtask finishes \citep{law2026}. Because a WAM may compute a fresh forecast for each action chunk, a fair test holds the action interface fixed and compares control performance and inference time with and without that forecast.

\begin{table}[t]
  \centering\BenchmarkTableFont
  \caption{\textbf{How learned prediction reaches robot control.} SuperMimic and DSWAM use prediction during training. VPP2 supplies predicted features during action selection, making prediction part of its runtime control budget.}
  \label{tab:world-model-roles}
  \begingroup
  \small
  \setlength{\tabcolsep}{5pt}
  \renewcommand{\arraystretch}{1.13}
  \begin{tabular}{@{}
    >{\raggedright\arraybackslash}p{\dimexpr0.16\linewidth-1.5\tabcolsep\relax}
    >{\raggedright\arraybackslash}p{\dimexpr0.22\linewidth-1.5\tabcolsep\relax}
    >{\raggedright\arraybackslash}p{\dimexpr0.34\linewidth-1.5\tabcolsep\relax}
    >{\raggedright\arraybackslash}p{\dimexpr0.28\linewidth-1.5\tabcolsep\relax}@{}}
    \toprule
    \textbf{System} & \textbf{Predictive signal} & \textbf{Use in control} & \textbf{Training and evaluation} \\
    \midrule
    \textbf{DayDreamer}\par\citep{wu2022daydreamer}
    & Latent state transitions and rewards.
    & Imagined trajectories train the policy and critic. During execution, observations update the latent state used for action selection.
    & Learns from interaction on separate physical locomotion, visual pick-and-place, and navigation tasks. \\
    \addlinespace[4pt]
    \textbf{SuperMimic}\par\citep{liao2026supermimic}
    & State dynamics conditioned on simulator context.
    & Policy gradients pass through short model rollouts during training. The deployed controller tracks motion goals from proprioception.
    & Learns from simulated transitions and reference motions. Evaluated on flat ground in simulation and demonstrated on a Unitree G1. \\
    \addlinespace[4pt]
    \textbf{DSWAM}\par\citep{dswam2026}
    & Future visual tokens.
    & Video prediction supervises training. At inference the executor outputs actions directly, with optional subtask planning.
    & Trained on demonstrations. Bimanual simulation, hardware folding with the planner disabled, and a sorting study. \\
    \addlinespace[4pt]
    \textbf{VPP2}\par\citep{vpp22026}
    & Features from a distilled, instruction-conditioned video predictor.
    & An action expert uses predicted video features to produce action chunks at inference.
    & Video pretraining uses human and robot recordings. The action expert learns from robot actions. Tested on a seen ALOHA embodiment and in simulation. \\
    \bottomrule
  \end{tabular}
  \endgroup
\end{table}

A general-purpose VLM can also act without robot-specific training by selecting tools or skills through a harness that provides observations and an execution interface \citep{roboharness2026}. Results then depend heavily on the setup. RoboDojo reports large performance differences across models without task-specific fine-tuning, and Embodied Agent Arena records simulated episodes in which agents reach early manipulation subgoals without completing the task \citep{zhang2026llmaspolicy,eaa2026}. Physical evaluations also have to account for precision, inference cost, and recovery \citep{robocurve2026rc}, and access to feedback, demonstrations, and episode context can change results \citep{sensenova2026astra,jedlicki2026robomme}. Comparisons should therefore specify the harness, the feedback available, and the permitted interaction budget.

Timing matters across all these control routes. Action chunks spread inference across several control steps, but they can delay responses to disturbances. End-to-end delay includes sensing, inference, communication, and dispatch \citep{howfastvla2026}. Several methods reduce it in different ways. VLA-RAIL and VLASH overlap inference with execution, TIC-VLA uses current observations together with delayed semantic information for navigation, and RT-VLA uses distillation to reduce inference latency in driving simulation \citep{vlarail2025,vlash2025,ticvla2026,rtvla2026}. Local controllers can keep monitoring and responding while a slower planner runs remotely \citep{edgesurvey2026}. For a level claim, timing is part of the test conditions: if a target moves during planning, the robot must check the scene before executing a motion computed from an earlier observation, and an update that changes latency changes what the robot can react to.

\subsubsection{Affordances and Executable Motion}
\label{sec:affordance}

\takeaway{A decision becomes useful only when a contact target, a reachable path, and an outcome check make it executable, and any of the three can be the part that fails.}

A decision to grasp, press, or pour needs a contact target, a reachable path, and a check on the physical outcome. Affordances describe the actions an environment offers an agent \citep{gibson1979ecological}, and a harness uses geometry, calibration, and feedback to make those actions executable \citep{yu2026affordancevla,liang2026a3d}. Methods differ in where they look for evidence of possible actions. Part-level segmentation, cross-view grounding, and interaction or human video each provide a different estimate \citep{deng20213daffordancenet,luo2022agd20k,mo2021where2act,bahl2023vrb}. AFUN extends affordance learning across objects and tasks, while GroundingPI studies visual grounding for embodied perception \citep{wang2026afun,yu2026groundingpi}.

Other methods connect a semantic instruction directly to a feasible action. SayCan and RT-Affordance do so through their respective interfaces \citep{ahn2022saycan,nasiriany2024rtaffordance}. VoxPoser uses language-generated code to compose voxel maps of desired and avoided regions, and it can update the plan as objects move during a subtask \citep{huang2023voxposer}. ReKep instead expresses the limits on a motion as constraints on tracked 3D keypoints. For pouring, these constraints can align the spout with the cup at a stage boundary and keep the container upright during transport \citep{huang2024rekep}. Both methods have been evaluated on physical manipulation tasks.

Sometimes the best next action is to look again. Point-based value iteration backs up values at selected beliefs in a partially observable process; in simulated person search, the policy took a different route after checking a room even though it had returned to almost the same position \citep{pineau2006pbvi}. In interactive perception, pushing an object on purpose can reveal which parts of a scene move together \citep{bohg2017interactive}. This matters because occlusion can defeat part detection and keypoint tracking \citep{huang2023voxposer,huang2024rekep}. Before grasping a partly hidden handle, changing the view can resolve the contact region, and after lifting, watching whether the object moves with the gripper verifies the result.

A grasp scorer judges a contact configuration, while a motion planner checks how to reach it. Dex-Net 2.0 learned to rank parallel-jaw grasps using rendered depth images and analytic grasp-quality labels, then tested the scorer on an ABB YuMi \citep{mahler2017dexnet}. Sampling-based planners such as PRM$^*$ and RRT$^*$ search configuration space for collision-free paths. RRT$^*$ can rewire earlier edges when it finds a lower-cost route to an existing configuration \citep{karaman2011rrtstar}. In GraspGen's hardware evaluation, cuRobo screens grasp candidates for collision and reachability, and the repository exposes grasp generation through a callable interface \citep{murali2025graspgen,sundaralingam2023curobo,graspgen2026mcp}. cuRoboV2 adds torque-aware optimization for robots with many degrees of freedom \citep{sundaralingam2026curobov2}.

A reachable grasp still needs to be checked during execution. Middleware such as ROS~2 provides a control interface for long-running actions \citep{macenski2022ros2}. A trajectory can finish with the object still on the table, and a timeout can arrive after the robot has already moved. Before using a failure to revise a skill, determine whether the starting condition, controller, or outcome check failed. Those conditions depend in part on the body and sensor arrangement for which the motion was planned.

\subsubsection{Embodiment, Dexterous Manipulation, and Robot Systems}
\label{sec:embodiment}

\takeaway{The body limits what a skill can sense and reach, so a hardware change can undo a learned gain, and tests should hold the hardware fixed or report the change.}

What the robot can observe or reach depends on the body on which a policy runs. Manufacturing, durability, sensor placement, and transfer to hardware all constrain that body's design. Morphology--control co-design studies in simulation how body and controller shape one another \citep{cheney2018cooptimization}. Testing a new morphology physically is harder, because people generally have to fabricate another generation of the robot. One example jointly optimizes soft-robot shapes and controllers, fabricates the resulting designs, and tests the physical robots \citep{schaff2022soft}.

Hand geometry shapes the contacts and in-hand motions that a dexterous skill requires, so it also affects how well the skill transfers to another hand. Dactyl reoriented a block with a Shadow Dexterous Hand after training a recurrent policy in randomized simulation, using vision-based object pose and motion-capture fingertip positions \citep{openai2020dexterous}. LEAP Hand supplies a learning-oriented hand design with physical manipulation evaluations \citep{shaw2023leap}. AcrossDEX combines human-motion pretraining, simulation, and robot demonstrations to study transfer across two hand embodiments in simulation \citep{yang2026acrossdex}. Contact measurements can also guide transfer. TouchBridge uses tactile data to retarget demonstrations \citep{zhang2026touchbridge}, and FACT uses human force data for contact-aware execution (\Cref{sec:omni}). PlayPolicy combines initialization from human play, autonomous interaction, and world-model planning, and it evaluates physical in-hand reorientation \citep{he2026playpolicy}.

Whole-body control couples choices that can be separated on a fixed arm. Base motion changes the arm's reach and the camera viewpoint, and manipulating an object changes loads and contacts. The task planner or policy decides which motion advances the job, and the motion tracker follows that trajectory with the available actuators. Power, calibration, and recovery can all affect whether that division works on the assembled robot.

Mobile systems show how navigation and contact can call for different updates. LM-Nav grounds landmarks in a graph built from a prior traversal and uses pretrained policies to follow a route \citep{shah2023lmnav}. LiReN updates a goal-conditioned policy from newly collected transitions, with a supervisor for choosing goals, recovery, charging, and limits on where the robot can go. Physical office trials show adaptation to local conditions \citep{stachowicz2025lifelong}. For manipulation on Spot robots, \citet{mendonca2025continuously} combine motion priors and online reinforcement learning. A planner brings the robot near a goal, where a learned policy can correct for contact interactions left out of a simplified map. In chair moving and sweeping, the policy coordinates base and hand motion within a setup that provides separate approach and task preparation procedures.

The complete system also includes the interface through which people guide it. Intracortical signals can convey motion and grasp commands to physical arms \citep{hochberg2012reach}. NOIR uses scalp EEG for object and skill choices, while an augmented-reality interface combines gaze and EEG with a VLA that executes the motions \citep{zhang2023noir,zhang2026arbri}. In a first-person experiment, ownership responses to robotic hands were stronger when feedback matched the intended movement \citep{alimardani2013ownership}. Such interfaces complicate a learning claim, because when performance improves the gain could come from a more practiced user, a changed decoder, or a better skill retained by the robot. The comparison has to separate the three.

When several robots share a job, the system also has to decide who does what and how their motions fit together. AutoRT organizes data collection across a fleet \citep{google2024autort}, whereas RoCo coordinates robots during an attempt by combining dialogue-based subtask planning with joint motion planning in simulation \citep{mandi2024roco}. To measure the effect of a new coordination routine in a task such as a handoff, keep the motor skills fixed and evaluate completion of the shared task on later attempts.

Wear and sensor drift can also change which parts of a skill still work. Replacing a worn gripper may restore performance, but recalibrating a camera can invalidate a cached grasp. Matched hardware conditions therefore help separate real improvements from changes in equipment or calibration. A robot may keep the task sequence and recompute the trajectory for the new geometry (\Cref{sec:tegi}), and this distinction decides what should carry forward in memory (\Cref{sec:memory}).

\subsubsection{Multimodal Perception, Interaction, and Tools}
\label{sec:omni}

\takeaway{A robot that learns at work must first understand which object, which person, and which correction is meant, and contact sensing then tells it what actually happened.}

A request such as \textquotedblleft{}hand that to me\textquotedblright{} leaves the robot to work out which object is meant and who should receive it. Even a perfect speech transcript may leave several objects in contention, so the robot needs other cues. In a screen-based study, \citet{chai2006multimodal} resolved spoken references using on-screen gestures, which objects were visible, and which had been discussed. The version that modeled how people refer to objects in context resolved more references than the version based on compatibility scores alone, and the order of the cues also mattered for some complex inputs. When the evidence stays unclear, the robot can ask. On a physical picking system, \citet{hatori2018spokenpicking} highlighted candidate objects or destinations and asked the operator for more detail when the scores were close. Additional descriptions improved target selection in the software comparison, and the complete dialogue and picking system was tested with people on an industrial arm. These cases motivate two kinds of tests: ambiguous references with several plausible objects, and clear instructions for which the robot should act without asking.

The robot also has to work out who is speaking and whether that person is addressing it. AVA-ActiveSpeaker labels visible faces according to whether they are speaking and whether the speech is audible, and on annotated movie clips, combining audio and face tracks improved detection over a vision-only model \citep{roth2020ava}. In a shared workspace, deciding whether speech is meant for the robot can use the direction of attention, the current task, and the previous turn. Joint audio, visual, and language models provide signals for that decision \citep{yao2024vita,qwen3omni2025,qwen35omni2026}, and grounding methods connect observations to the scene \citep{rynnbrain2026,yu2026groundanything}. Once the robot is moving, timing matters as well. Mini-Omni can stream a spoken response, and Moshi can listen and respond at the same time \citep{xie2024miniomni,defossez2024moshi}. An urgent correction still needs a low-latency execution interface that can interrupt an ongoing motion safely. Separately, tool-use and code-calling frameworks connect multimodal reasoning to callable robot primitives and external services \citep{yao2022react,schick2023toolformer,patil2023gorilla,liang2023cap}.

After the object is selected, contact provides feedback that speech and external images can miss \citep{tactilefusion2026,tactileforce2026}. GelSight measurements have been used to detect slip and trigger a programmed regrasp with higher force \citep{dong2017gelsight}. \citet{calandra2018regrasping} went a step further and learned the recovery: an external camera and fingertip GelSight images predicted the result of different regrasp motions, and the combined model outperformed its vision-only counterpart in physical trials on held-out objects. Contact can also supply experience for learning new motions. FACT combines calibrated human touch and force demonstrations with robot data and then uses predicted contact forces to refine actions \citep{cao2026fact}. Other tasks call for different sensing, such as locating gas sources, distinguishing materials, or detecting rapid motion \citep{olfaction2025,sniffysquad2024,radartwin2026,eventcam2024}. Returning to the workbench (\Cref{sec:levels,sec:practicechoices}), a level test should check whether the robot asks when speech and gesture disagree, recovers when a grasp slips, and carries a taught procedure into the next job when the instruction was meant to persist.

\subsection{Producing an Update}
\label{sec:produce}

Given an acting and sensing substrate, producing a candidate update requires experience to learn from and a procedure that turns that experience into a change. \Cref{sec:data} compares the four sources of physical and human-guided experience; \Cref{sec:worldmodels} examines how world models and simulation generate practice before hardware trials; and \Cref{sec:selfevolution} analyzes the mechanisms that update data selection, policies, harnesses, and learning procedures themselves.

\subsubsection{Data Collection and Autonomous Practice}
\label{sec:data}

\takeaway{Where experience comes from decides which failures an update can fix and how much human work it hides, so a learning claim should state the source of every trial.}

Experience reaches a robot from four sources, which differ in who produces it and what it costs (\Cref{tab:experience-sources}). Human demonstrations come first in most pipelines. Generated experience multiplies them cheaply, autonomous practice moves collection onto the robot itself, and targeted corrections aim human effort at the moment of failure.

\begin{table}[t]
\centering\small
\caption{\textbf{Four sources of experience.} The sources trade human effort against how closely the experience matches the robot's real failures. A learning claim should report which source each trial came from.}
\label{tab:experience-sources}
\setlength{\tabcolsep}{4pt}
\renewcommand{\arraystretch}{1.12}
\begin{tabular}{@{}>{\raggedright\arraybackslash}p{0.14\linewidth}>{\raggedright\arraybackslash}p{0.2\linewidth}>{\raggedright\arraybackslash}p{0.16\linewidth}>{\raggedright\arraybackslash}p{0.2\linewidth}>{\raggedright\arraybackslash}p{0.19\linewidth}@{}}
\toprule
\textbf{Source} & \textbf{Examples} & \textbf{Main cost} & \textbf{Strength} & \textbf{Blind spot} \\
\midrule
Human demonstrations & DROID, Open X-Embodiment, EgoMimic & Operator time per trajectory & Wide coverage of sites, bodies, and sensors & Seldom shows the failures the robot meets later \\
\addlinespace[3pt]
Generated experience & MimicGen, GR00T, DexFlyWheel & Compute and scene building & Large amounts of cheap variation & Contact and sensing can differ from hardware \\
\addlinespace[3pt]
Autonomous practice & AutoRT, MEDAL++, \pist{} & Robot time, resets, and outcome checks & Matches the conditions of deployment & Practice stalls when resets fail \\
\addlinespace[3pt]
Targeted corrections & DAgger, RaC, AdaDemo & A person present at the failure & Aims directly at the failure & Help must be recorded to judge the gain \\
\bottomrule
\end{tabular}
\end{table}

\textbf{Human demonstrations} broaden the settings, bodies, and sensing conditions a policy sees during training. DROID collects robot demonstrations across sites, and Open X-Embodiment pools them across robots \citep{khazatsky2024droid,octo2024openx}. EgoMimic adds egocentric recordings of people \citep{kareer2025egomimic}. Human video is cheaper still and adds visual and motion diversity, but transferring the behavior requires recovering actions and adapting them to a different body \citep{wu2026sugar}. Force-sensing demonstrations capture contact information that ordinary video omits \citep{cao2026fact}. Demonstrations are costly per trajectory, however, and they rarely show the failures that the robot will meet on the job.

\textbf{Generated experience} addresses that gap by producing variations at low cost. MimicGen and GR00T expand demonstrations in simulation, and DexFlyWheel feeds simulated rollouts into later training \citep{mimicgen2023,bjorck2025groot,dexflywheel2025}. Generated data inherit the limits of the simulator, though, so contact and sensing may not match the hardware (\Cref{sec:worldmodels}).

\textbf{Autonomous practice} collects experience on the robot itself, under the conditions it will work in. AutoRT collects physical trajectories through autonomous control and teleoperation \citep{google2024autort}. Physical practice has supported reset-free visuomotor learning, instruction following, mobile manipulation, and navigation \citep{sharma2023selfimproving,zhou2024autonomous,mendonca2025continuously,stachowicz2025lifelong}, and generalist manipulation systems such as \pist{} also train on experience collected during use \citep{pi06star2025,ghasemipour2025}. The price is the work between attempts. In experiments with a Minitaur quadruped, \citet{ha2021minimalhuman} used a scheduler that chose directional skills based on the robot's location, so the robot walked back toward the center when it neared an edge, and a hand-designed stand-up controller handled falls. Two of three flat-ground runs needed no human intervention, but the smaller workspaces on the mattress and doormat needed more manual resets. Recovery can also be learned alongside the main task. MEDAL++ alternates a forward policy that seeks states near the end of a demonstration with a backward policy that returns the scene to states from which practice can resume, such as extracting and repositioning a peg \citep{sharma2023selfimproving}. Even so, the reported training relied on demonstrations in both directions and occasional manual resets.

\textbf{Targeted corrections} spend human effort where the robot actually fails. DAgger asks an expert to label actions at the states the learner visits \citep{ross2011dagger}. AdaDemo requests new demonstrations where they are likely to fix failures \citep{adademo2024}. RaC records corrective sequences, such as withdrawing a hanger after a missed insertion and trying again: the operator returns the robot to a familiar configuration, demonstrates the correction, and ends the episode. Training then combines these segments with full demonstrations and successful autonomous rollouts. Under comparable human-data budgets, the resulting policy completed more trials on the authors' physical shirt-hanging task than policies trained with full demonstrations or standard takeover data \citep{hu2026rac}. Because a person must be present at the failure, these gains are easy to overstate unless the human time is reported.

Across the four sources, the trade-off is the same: the closer the experience is to the robot's real failures, the more robot time or human time it costs. Beyond where experience comes from, choosing what to practice also changes this trade-off. ALP-GMM samples from a given task space according to measured learning progress, while Voyager proposes its own goals as it explores Minecraft \citep{portelas2020alpgmm,wang2023voyager}. A fixed practice schedule with the same budget gives the baseline for testing whether choosing goals during operation helps. For a level claim, the evidence card should therefore record, for each source, the time spent on demonstrations, resets between attempts, and takeovers during trials, alongside the work completed. That record shows which part of practice or recovery an update improved.

\subsubsection{World Models and Simulated Experience}
\label{sec:worldmodels}

\takeaway{Learned models and simulators make practice cheaper, but a gain counts only after it is checked on hardware under fixed test conditions.}

Learned models let a system try possible actions before spending physical trials. PETS uses an ensemble of probabilistic dynamics models to evaluate candidate action sequences and replans after each step; on simulated control tasks, it reached returns comparable to proximal policy optimization (PPO) with fewer interactions \citep{chua2018pets}. Dreamer and DayDreamer go further and train policies on trajectories imagined in a learned latent space \citep{hafner2023dreamerv3,wu2022daydreamer}, while SuperMimic passes policy gradients through short rollouts of a differentiable state-dynamics model to train humanoid whole-body controllers \citep{liao2026supermimic}. Other models differ in what they predict. Action-conditioned video models predict future observations \citep{yang2023unisim,cosmos2025,ctrlworld2025,clap2026}, whereas JEPA-style methods predict representations \citep{ijepa2023,vjepa2024,vjepa22025}. The prediction target matters because it decides what information the model can pass to the planner or policy \citep{long2025simulators}. \Cref{tab:world-model-roles} compares how training-time prediction (DayDreamer, SuperMimic, DSWAM) and action-time predictive features (VPP2) reach robot control.

Physics simulation and scene generation supply different parts of a practice environment. Newton and Warp support parallel physics simulation, including deformable objects.\footnote{\url{https://github.com/newton-physics/newton} and \url{https://github.com/NVIDIA/warp}.} DeformSmith generates assets from visual or textual inputs, and AgentGarten combines simulation backends with a shared renderer \citep{deformsmith2026,agentgarten2026}. GenSim generates scenes and goals as task programs, trains a policy on simulated demonstrations, and adapts it with real data for the hardware experiments \citep{gensim2023}. A scene that looks right can still reproduce sensing or contact poorly, so each gap needs its own remedy. For visual variation, \citet{tobin2017domainrandomization} varied textures, lighting, viewpoints, and clutter in simulation and then used the resulting object localizer to support prescribed grasps on a Fetch robot. For contact-rich practice, Tacchi models elastomer deformation and optical tactile images in whole-robot simulation, and Tacchi 2.0 extends the approach to dynamic contact \citep{chen2023tacchi,sun2026tacchi2}.

Parallel simulation lets reinforcement learning run at a rate a single physical robot cannot match. \citet{rudin2022walk} collected trajectories from thousands of simulated quadrupeds for on-policy PPO updates. Terrain difficulty rose with progress, and randomized friction and observation noise prepared the policy for transfer. The authors then deployed the fixed policy on an ANYmal C and evaluated it on hardware, including stairs. Simulation can also refine a pretrained policy, as in VLA-RFT, which uses rewards scored in a world simulator \citep{vlarft2025}. For a level claim, the key point is the hardware check. When new physical observations lead to a revised simulator, a fair comparison keeps test conditions fixed across the old and new policies and checks both on hardware, and the difference estimates how much the revised practice transferred.

\subsubsection{Self-Improvement of Data, Harnesses, and Learning Procedures}
\label{sec:selfevolution}

\takeaway{Updates differ in how much of the system they change, from collecting better trials to editing code to revising the learning procedure, and each needs a test that isolates that change.}

The smallest change is to the experience itself: which trials the system collects and what it learns from their outcomes. Zero2Skill, fleet learning, and FIND collect physical experience for training or practice \citep{zero2skill2026,lwd2026,find2026}. A fixed log can support offline policy updates, as in grasping \citep{julian2021neverstop}. In online real-robot reinforcement learning (RL), by contrast, the revised policy also collects new trials. HIL-SERL combines demonstrations, robot trials, and takeovers, using a reward classifier to score outcomes and keeping corrective actions from operators \citep{luo2024hilserl}. Other methods extract more signal from the same trials. Hindsight Experience Replay relabels a trajectory with a goal it actually reached; the authors' Fetch demonstration used a fixed policy trained in simulation, with physical observations initializing the simulator \citep{andrychowicz2017her}. Scheduled Auxiliary Control selects exploratory skills with a learned scheduler and shares their experience during training, and it learned block handling on a Jaco arm with predefined rewards and Cartesian control \citep{riedmiller2018sacx}. In simulation, EmbodiedSmith refines scenes and tasks for future practice, and RoboAware returns to the same simulated state to compare alternatives, using their outcomes to train a coordinator over frozen skills \citep{qin2026embodiedsmith,zhou2026roboaware}.

The next decision is how much of the controller to change. In block insertion on a Sawyer arm, \citet{johannink2019residual} added learned corrections to a fixed compliant controller and improved insertion from misaligned starting poses. RL Token narrows learning to a precision-critical stage. A small actor takes the fixed vision--language--action model's representation and proposed action chunk and generates a revised chunk, while during training a person labels outcomes and signals the handoff. The experiments evaluated these stages in four physical tasks and tested complete trials for screw installation and zip-tie fastening \citep{xu2026rltoken}. RECAP (the reinforcement-learning procedure behind \pist{}), at the other end, updates the task policy itself. It collects physical attempts and trains revised policies offline, conditioning actions on estimated advantage and adding expert corrections where available \citep{pi06star2025}.

An update can also leave the policy alone and change how existing skills are called, coordinated, or recovered. Code as Policies and LATM show how executable programs can represent actions and tools \citep{liang2023cap,cai2024latm}. HexaShell acquires tools through practice and freezes them for evaluation, whereas RACaP generates code offline and invokes the resulting policies at runtime \citep{hexashell2026,racap2026}. Other systems preserve gains outside policy weights through evolving code and skill libraries \citep{embodiedevo2026,rax2026,raxcode2026,gap2026,skillharness2026,etm2026} or memory-guided steering of frozen VLAs, as in Harness VLA (also referred to as RPent) \citep{harnessvla2026}. World Action Agent uses planning feedback for rehearsal and demonstrations for skill acquisition, and SuperNav uses task state and skill guides for navigation \citep{waa2026,supernav2026}. CoEvolve and InstAgent change coordination programs and behavior trees, respectively, while Zetta supplies critics and recovery skills around a frozen policy \citep{coevolve2026,instagent2026,zetta2026}. Because these changes live outside the weights, a test must record what persists between attempts. PhysRSI-Eval does this by comparing conditions with and without a retained workspace in simulation, including tests on unseen layouts \citep{physrsie2026}.

Experience can also change the procedure that produces updates. Eureka revises rewards using feedback from policy training in simulation \citep{eureka2023}. Digital systems explore changing how candidates are generated or assessed \citep{schmidhuber2006goedel,zelikman2024stop,zhang2025dgm,fernando2024promptbreeder,yuan2024selfreward,novikov2025alphaevolve}. On robots, a skill-discovery study found that accepted code edits did not reliably accumulate into task success \citep{wang2026whatstops}. A self-modeling robot used a revised body model to adapt after a physical change \citep{bongard2006resilient}. \citet{luo2026physical2rsi} distinguish task performance, gains for a later learner, procedure improvement, and recursive improvement of the component that revises the procedure; each calls for a different comparison, separate from testing sustained autonomy in deployment. Whereas their framework treats autonomous body redesign separately, LoEI places model, data, evaluation, and hardware revisions within the scope of L5 whenever they change how an integrated system learns (\Cref{sec:leveldefs}). Because a revised procedure or hardware setup may help on one body and not another, L5 claims compare the original and revised procedures on matched fresh learners against a common independent physical outcome, especially when the training reward itself changed (\Cref{sec:scalerroute}). Before any such update can be trusted in service, however, it must pass independent verification and safety checks (\Cref{sec:evaluation,sec:safety}).

\subsection{Verifying an Update}
\label{sec:verify}

A produced update is only a candidate until tests show that it helps and that trying it is safe. \Cref{sec:evaluation} covers how to measure whether a change improves later work and keeps earlier work intact. \Cref{sec:safety} covers the conditions under which a candidate may be practiced, run, and released.

\subsubsection{Evaluating Improvement over Time}
\label{sec:evaluation}

\takeaway{An improvement claim needs held-out tests across later periods, a matched control, repeated runs, and an outcome check that the learner cannot game.}

Measuring an update requires testing both the behavior it was meant to improve and the earlier behavior it should keep. LIBERO measures both across sequences of simulated manipulation tasks \citep{liu2023libero}. A matched control with updates disabled helps attribute later gains (\Cref{sec:terms}), and automated evaluators can score repeated trials \citep{autoeval2025}. Repeated comparisons also depend on what the policy can observe or do through its interface. vla-eval separates policy inference from benchmark execution, and RoboScope Kit uses adapters while keeping each benchmark's scoring rules \citep{vlaeval2026,wu2026roboscopekit}. Embodied First Exam goes further and makes the interface part of the test: a coding agent may act directly, write control programs, or train policies, and the variants change access to observations and resets and whether simulation advances during deliberation \citep{wang2026embodiedfirstexam}. Recording these conditions with the result shows which changes in capability a comparison can support.

On hardware, the testbed decides which conditions can be matched. The Robotarium ran submitted coordination programs on a shared fleet of tracked mobile robots and returned the logs \citep{pickem2017robotarium}, and distributed evaluation can extend the comparison across sites \citep{atreya2025roboarena}. RoboColosseum runs blinded policy comparisons under matched local conditions in its open track and gives all policies the same demonstrations in its fine-tuning track \citep{nguyen2026robocolosseum}. Shared hardware removes one source of variation, but even a common robot can face an easier task in a different setup. In shirt-folding trials, \citet{kressgazit2024evaluation} found that initial configurations affected both policies and that performance fell after a lab reorganization despite matched starting positions. Where possible, therefore, interleave old and new versions within each session, match object placements and perturbations, vary run order, and blind the scorer. Between trials, restore the scene and the saved memory for each checkpoint to limit carryover.

Repeating a rollout measures variation for one checkpoint, whereas independent learning runs measure whether the procedure produces gains consistently. In simulated continuous control, changes in implementation or random seeds substantially changed returns \citep{henderson2018matters}. On Atari 100k, rankings based on a few runs could differ from a larger comparison, and resampling runs within tasks supported uncertainty estimates \citep{agarwal2021statisticalprecipice}. When physical trials share a robot and session, the uncertainty estimate should keep those groups and the old/new pairing. Reports should give successes and attempts by task and condition, together with intervals and recurring failure modes. Failure modes matter because averages can hide them: as noted in \Cref{sec:intro}, in one physical energy-bar placement comparison, two policies had similar completion rates, but one usually failed at grasping and the other at placement \citep{kressgazit2024evaluation}. Reporting where each policy fails shows whether a stage-specific repair fixed the intended problem.

The trials that diagnose a failure and those that confirm an improvement serve different purposes, so they should not be the same trials. \citet{liao2026factorevaluation} fit outcome models for task-specific \piz{} fine-tunes on a UR5e as object position, table height, and viewpoint varied. In an offline replay using measured outcomes from three tabletop tasks, information-guided selection reached similar prediction error with fewer trials than uniform sampling. Once such a diagnosis informs a repair, a separate sample from the intended workload is needed to estimate the gain. Replaying observations can show whether the model would choose a different action, but only a closed-loop test measures what happens after the robot takes it \citep{grid2026envisioning}. To test a change to the skill library, hold the motor policy fixed and compare later tasks with the new skills retained or reset. Outcomes should be scored independently, since learned checkers can mislabel trials and repeated use of a test set can lead to overfitting \citep{wan2026nofreechecker,dwork2015adaptive,luo2026physical2rsi}. \Cref{tab:evidence-card} summarizes the record needed to verify the change, the comparison, and the test conditions.

\begin{table}[tb]
  \centering
  \small
  \caption{\textbf{LoEI evidence card.} Record how a deployed system acquired one retained update and who helped. Compare later held-out results for the updated system and a matched frozen control.}
  \label{tab:evidence-card}
  \setlength{\tabcolsep}{7pt}
  \newcommand{\evidenceitem}[1]{\hangindent=1.15em\hangafter=1\noindent\makebox[1.15em][l]{\textbullet}#1\par}
  \begin{tabular}{@{}>{\raggedright\arraybackslash}p{0.23\linewidth}>{\raggedright\arraybackslash\setlength{\parskip}{1pt}}p{\dimexpr0.77\linewidth-2\tabcolsep\relax}@{}}
    \toprule
    \textbf{Record} & \textbf{What to include} \\
    \midrule
    \textbf{System and setting} &
      \evidenceitem{Task, robot body, and operating environment}
      \evidenceitem{Versions of policy, memory, and code}
      \evidenceitem{Where data collection, training, and deployment run} \\
    \addlinespace[4pt]
    \textbf{Experience and help} &
      \evidenceitem{Operating period, number of trials or interactions, and resources used}
      \evidenceitem{Signals used to judge outcomes}
      \evidenceitem{Failed attempts, resets, demonstrations, and human decisions} \\
    \addlinespace[4pt]
    \textbf{Accepted change} &
      \evidenceitem{What was retained and how it was acquired}
      \evidenceitem{Who initiated and approved the change}
      \evidenceitem{Conditions under which the change can be reused} \\
    \addlinespace[4pt]
    \textbf{Later behavior} &
      \evidenceitem{Held-out task results for updated and frozen systems, with uncertainty}
      \evidenceitem{Retention of previously reliable skills} \\
    \addlinespace[4pt]
    \textbf{Release decision} &
      \evidenceitem{Acceptance test and safety checks}
      \evidenceitem{Response if the update fails in operation}
      \evidenceitem{Hardware and calibration dependencies} \\
    \bottomrule
  \end{tabular}
\end{table}

\subsubsection{Safety of Learning Systems}
\label{sec:safety}

\takeaway{Safety for a learning robot has three checkpoints: before a trial is admitted, while it runs, and before an update is released.}

The previous subsection asks whether an update improves the robot's work. Before trying that update on hardware, however, an operator must decide under which conditions it may be tested \citep{yang2026towards}. In early quadrotor experiments, \citet{berkenkamp2016safequadrotors} started with a known safe controller and used a Gaussian process to choose new gains whose lower confidence bound cleared a minimum flight-performance threshold. The test tuned position tracking along one axis while separate controllers stabilized the other axes, so it shows how to bound exploration before a trial runs. Safe policy improvement similarly evaluates a candidate relative to a baseline \citep{laroche2019spi}, and SafeVLA includes safety costs during policy optimization and evaluates on simulated mobile manipulation \citep{zhang2025safevla}. A deployment report should state the admission conditions for hardware practice and the measurements used to decide whether a candidate meets them.

Conditions can change during an admitted trial, so the robot also needs a controller that can intervene in time. \citet{fisac2019learnsafety} let a learned quadrotor controller act inside a computed safe region and switched to a supervisory controller at its boundary. In a physical flight experiment with an unexpected fan disturbance, checking the model during flight triggered an override and kept the quadrotor out of the affected region. The guarantee depends, however, on what the system can observe and on the bounds assumed for the disturbance. Control barrier functions offer another way to enforce constraints as an action is chosen. When the dynamics and safe set can be modeled, a quadratic-program controller can preserve the barrier constraint by relaxing the performance objective \citep{ames2017cbf}. In contact and whole-body practice, similar safeguards can check force limits or separation independently of the policy that proposes a motion \citep{dexsim2real2026,safelonghorizon2026}.

The same separation matters when an instruction or a model response arrives late. Correction and interruption should remain effective after learning \citep{orseau2016safe,hadfieldmenell2017offswitch}. Asynchronous agents can respond to new inputs while a model is still generating, and a local safety adapter can respond to obstacles while cloud inference is pending, as shown in simulated navigation \citep{asyncagents2026,asyncshield2026}. RoboPAIR shows why the model's reading of a request and the permission to execute a robot action need independent checks \citep{robey2025robopair}. In the workbench case, the robot may revise its grasp while the operator keeps the right to stop it and the controller keeps limits on which tools it can use. The evaluation record should include the times the guard intervened, because fewer failed jobs could reflect either a better policy or a supervisor that takes over more often.

Before an update is released, the signals used by the safety monitor and the responses they trigger should be retested. SAFE detects task failure from VLA features and tests its detector on held-out tasks \citep{gu2025safe}. Causal interventions can help establish whether a feature actually alters behavior \citep{barez2026understanding}. In one UR5 experiment, amplifying features associated with \emph{low} reduced the gripper's peak height, a physical quantity that can be remeasured after an update \citep{haon2025steering}. A release test can therefore pair intended tasks with controlled cases of sensor loss, contact failure, or a delayed instruction and record whether the supervisor intervenes before the unsafe outcome. Software rollback can restore the previous version when a candidate fails, but during the trial itself, safety depends on the physical limits and intervention path already in effect.

\subsection{Keeping an Update}
\label{sec:keep}

An update that passes its tests still has to reach later jobs. Two mechanisms carry it there. Memory and in-context adaptation decide what the robot stores and brings into the next decision (\Cref{sec:memory}). Continual learning decides whether earlier skills survive as new ones are added to the same policy or library (\Cref{sec:continual}).

\subsubsection{Memory and In-Context Adaptation}
\label{sec:memory}
\label{sec:icl}

\takeaway{Memory decides what carries into the next job, so it must replace facts that went stale while keeping skills that still work.}

What a robot should remember depends on what will change before the next job. DynaMem updates a scene representation, and PrediMem uses recent observations and keyframes for long-horizon manipulation \citep{dynamem2024,robomemarena2025}. If a tool moves, the system should replace its old location while keeping any knowledge of how to use it. Evaluations can test this by varying the time, place, and kind of information the agent needs to retrieve. WorldLines builds multi-day household traces with changes to objects, devices, and routines for memory questions and planning \citep{worldlines2026}. EmbodiedMemory-Bench tests whether a prior interaction history helps an agent complete a later simulated task \citep{emembench2026}, and TARSphere studies hierarchical memory as tasks and social conditions change in simulation \citep{tarsphere2026}.

These retrieval demands shape what the system stores, when it writes a record, and how it finds that record again \citep{guo2026memoryevolution}. HiMe coordinates working memory with an executor and a long-term planner \citep{hime2025}. Ella organizes semantic records around names and records the times and locations of virtual social events \citep{ella2025}. ECHO organizes successful VLA experiences for hierarchical retrieval \citep{echo2026}. RePlanMem uses disagreement between action predictions to decide when an experience should enter memory \citep{replanmem2026}.

Once retrieved, past experience can enter the current decision as context. A policy can condition on demonstrations, feedback, or lessons \citep{instantpolicy2024,omnivic2025,synthicl2026,shinn2023reflexion,zhao2024expel}, and a learned language-feedback policy can steer a frozen VLA during execution \citep{jeong2026vlasteer}. Context can also draw on a memory that persists across attempts. RoboScript refines a task memory by rehearsing in simulation from one demonstration per task. Its unseen-scene tests freeze both the memory and the weights, and its physical dual-arm experiment uses an embodiment adapter and offline-planned execution \citep{fang2026roboscript}. Voyager and RAX keep libraries of executable routines \citep{wang2023voyager,rax2026}. In such libraries, a routine's description guides selection or composition in context, while invoking the routine produces the actions. For a level claim, a memory-based update is tested like any other: both copies keep the earlier library, and only the updated copy can retrieve the new entry (\Cref{sec:terms}).

\subsubsection{Continual Learning and Retention}
\label{sec:continual}

\takeaway{A new skill can quietly break an old one, so every update needs retests of the earlier jobs that share objects or motions with the new one.}

Continual learning adds the requirement that earlier capabilities stay available as the system learns new ones. Gradient Episodic Memory redirects updates that would increase loss on stored examples from earlier tasks, to first order, and measures retention over sequences of image classification tasks \citep{lopezpaz2017gem}, while Elastic Weight Consolidation penalizes changes to parameters important for prior tasks \citep{kirkpatrick2017ewc}. Alternatively, earlier representations can be held fixed and reused. In progressive networks, a new column learned visual reaching on a Jaco arm using features from a frozen, simulation-trained column \citep{rusu2017simtoreal}. Replay, consolidation, and task-specific modular adapters such as CLARE bring these trade-offs to newer VLA and navigation architectures \citep{cnav2025,vlacontinual2026,clare2026,nestedvla2026}.

Retention matters even when the robot only adapts an existing skill. \citet{julian2021neverstop} initialized new grasping policies from a previous QT-Opt policy and fine-tuned them offline on saved base data and exploration grasps from the new conditions. Their physical tests changed lighting, objects, workspace, and gripper geometry, and one experiment followed successive checkpoints through a prescribed sequence of changes while retesting the original grasping task. After a gripper-offset change, further optimization on the same batch eventually reduced hardware success below the original checkpoint. The result shows why each candidate checkpoint needs its own physical test before release.

A new skill can also interfere with an old one when similar observations call for different actions. The OpenJar experiments of \citet{du2026memoryanchors} used visually similar jars that required a clockwise turn, a counterclockwise turn, or a direct lift. Much of the approach was shared, but the actions diverged at the lid. The authors therefore enriched the replay buffer with old samples that resembled new-task observations and had potentially conflicting actions. With equal buffer sizes on the jar and sweater-folding sequences, this selection retained earlier behaviors better than random replay, and preserving diverse examples also mattered on the more varied LIBERO suites. The method requires labeled past data and access to the policy's representations. For a level claim, the lesson is to retest earlier jobs that share objects or motions with the new one, since these are where conflicts like the choice of lid action appear, and then to repeat a broader set of earlier jobs after later updates.

\section{A Roadmap for Sustained Improvement}
\label{sec:roadmap}
\label{sec:transitions}

\begin{figure}[tb]
  \centering
  \includegraphics[width=0.86\linewidth]{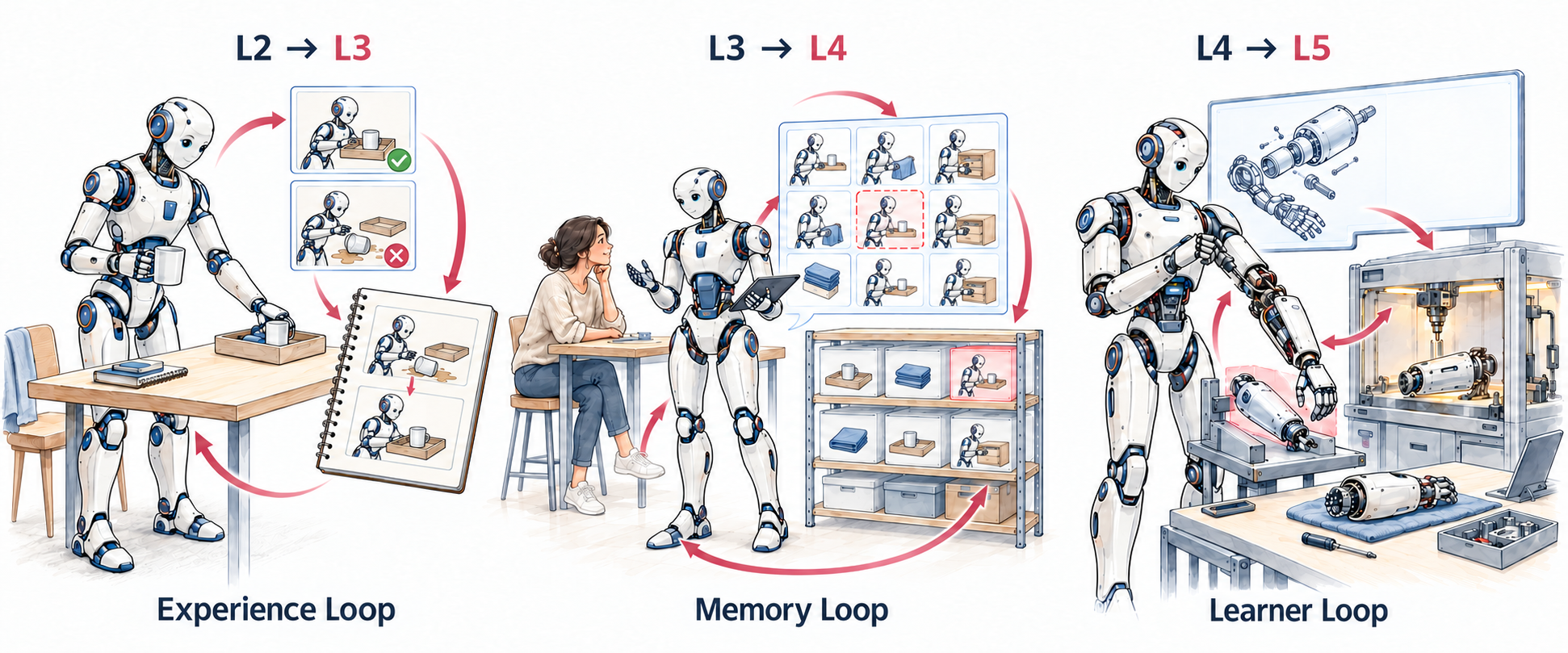}
  \caption{\textbf{Three steps from a fixed repertoire to a better way of learning.} The experience loop turns a recurring failure into a repair that works on later jobs (L2 to L3). The memory loop lets the robot add skills through successive learning cycles and retain earlier ones (L3 to L4). The learner loop improves how future skills are acquired, tested on new problems with fresh learners (L4 to L5).}
  \label{fig:learning-loops}
\end{figure}

Today's generalist policies can bring a learned repertoire to a new job, and several systems can use physical experience to improve a particular skill (\Cref{sec:frontier}). In our audit of \NAudit{} selected systems, however, no public report established the full case for sustained improvement during operation (\Cref{app:audit}). The roadmap starts from that gap and closes it in three steps, each building on the last (\Cref{fig:learning-loops}). First, the robot must turn a recurring failure into a repair that it can use on later jobs (\Cref{sec:l2l3}). Once that works, it must decide what to learn next while keeping the skills people already rely on (\Cref{sec:l3l4}). Finally, it must make the learning process itself better, so that each new skill costs less or reaches a higher standard with the same resources (\Cref{sec:l4l5}). \Cref{sec:tegi} then asks how far such gains carry to a different body. Throughout, we follow the same workbench robot and state what a future study would need to show at each step.

\subsection{Keep Gains from Operating Experience}
\label{sec:l2l3}
\label{sec:practicechoices}

Start with a robot that can return tools and check supplies at the end of each shift. Those responsibilities give the robot real work to complete and a way to observe the same problem again \citep{grid2026envisioning}. Suppose it repeatedly drops a replacement tool while putting it away. The first decision is what needs to change. If the tool moved after planning, a fresh observation and a new pose may restore the original behavior. If the same grasp slips even after the robot looks again, inspect the gripper and collect evidence about the contact. The arm can also finish its motion while leaving the tool outside storage, in which case the completion check needs attention. \Cref{tab:workbench-repair} shows what the robot should retain in each case. Recording the instruction, observation, executed action, and physical outcome helps locate the cause before changing the policy.

\begin{table}[t]
\centering\small
\setlength{\tabcolsep}{5pt}
\renewcommand{\arraystretch}{1.13}
\caption{\textbf{Diagnosing a workbench failure.} In this illustrative case, a stale pose calls for reobservation, repeated slips can call for grasp adaptation, and false success calls for examining the outcome checker.}
\label{tab:workbench-repair}
\begin{tabular}{@{}>{\raggedright\arraybackslash}p{0.29\linewidth}>{\raggedright\arraybackslash}p{0.33\linewidth}>{\raggedright\arraybackslash}p{0.33\linewidth}@{}}
\toprule
\textbf{Observed evidence} & \textbf{Candidate response} & \textbf{What carries forward}\\
\midrule
The target moved after the image used for planning. & Reobserve, update the target pose, and plan again. & A refreshed scene record with its observation time.\\
\addlinespace[3pt]
The tool is held, but a previously assumed storage slot is occupied. & Choose another permitted location and revise the task sequence. & A scene update; a reusable placement rule only if later cases support it.\\
\addlinespace[3pt]
The same grasp slips across fresh observations and repeated trials. & Check the gripper, then collect contact experience and revise the grasp or policy if needed. & A tested skill or policy revision with its tool and body dependencies.\\
\addlinespace[3pt]
A motion ends successfully, but the tool is still outside storage. & Check the physical outcome and revise the completion test. & A revised checker, assessed against independent outcome judgments.\\
\bottomrule
\end{tabular}
\end{table}

\Needspace{3\baselineskip}
When a fault does call for learning, the next problem is getting informative attempts under the conditions in which the robot works. Replaying the same successful approach says little about why this tool slips, so practice should include the contact conditions where the grasp fails and possible corrections. Getting those attempts takes work: someone or something has to set up the tool, recover it after a drop, and judge what happened. A study should therefore define the space, force limits, and staff assistance allowed during practice, and record who starts and supervises the trials. Existing systems cover parts of this. AutoRT demonstrates fleet-scale collection, while \pist{} shows how attempts and expert corrections can inform a later policy update \citep{google2024autort,pi06star2025}. ENPIRE combines physical trials with automated resets and outcome checks for specific tasks \citep{enpire2026}. Resets and checks matter because they decide how much practice fits between jobs (\Cref{sec:data}). Simulated rollouts can widen the range of alternatives, as in DexFlyWheel and EmbodiedSmith, but whether a proposed repair survives real contact and sensing still has to be checked on hardware \citep{dexflywheel2025,qin2026embodiedsmith}.

To make the L3 claim, a study must show that later gains come from the retained repair under the stated limits on human help. The design follows \Cref{fig:evidence-test}. Start two copies from the same checkpoint, let only one learn from the failures it meets, and interleave held-out trials across later shifts. Score whether the tool stays in storage, and record assistance under the same rules for both copies. Extending the two-arm design in \Cref{fig:evidence-test}, a third copy can receive comparable extra resources for offline training or human data collection. That copy asks whether the gain depends on learning during work or whether the same investment would achieve as much offline. To study model size as well, repeat the comparison at each size from a common checkpoint for that size. In all cases, report robot time, compute and model calls, and staff time for setup, resets, corrections, review, and revalidation, and when these resources cannot all be matched, state the trade-off in those units. Automated evaluation can reduce the work of scoring repeated trials \citep{autoeval2025}. See \Cref{sec:evaluation,tab:evidence-card} for the reporting details.

If the repair passes, save the tested version with the tool family, gripper, and calibration for which it worked. Check those conditions before reuse, and keep the previous version available for rollback (\Cref{sec:safety}). A logged, reversible release matters because a repair that helps the new tool can affect other work. Once the robot can retain one change in this way, the next problem is how to repeat the process while its responsibilities grow.

\subsection{Add Skills without Losing Earlier Ones}
\label{sec:l3l4}

The repaired grasp lets the workbench robot return a replacement tool on later shifts. As the robot takes on more work, it may encounter jobs for which it has no validated procedure. Suppose work repeatedly stops because a parts feeder is empty. Refilling it requires locating the right stock, transferring loose parts, and checking that the feeder supplies them correctly. This adds a family of tasks alongside tool return, sorting, and cleaning. A change in a tool's location may need only a fresh observation, while a new instruction may be handled by combining skills the robot already has. \Cref{tab:deploymentchoices} shows how the kind of change and the cost of a failure determine when to consider a new learning cycle.

\begin{table}[t]
\centering\small
\caption{\textbf{Deployment conditions and design choices.} The changes expected at a site guide which mechanism to try and what to test before relying on it.}
\label{tab:deploymentchoices}
\begin{tabular}{@{}>{\raggedright\arraybackslash}p{0.26\linewidth}>{\raggedright\arraybackslash}p{0.32\linewidth}>{\raggedright\arraybackslash}p{0.34\linewidth}@{}}
\toprule
\textbf{Deployment need} & \textbf{Reasonable starting point} & \textbf{What to verify}\\
\midrule
Stable tasks with costly failures & Fixed policy with bounded recovery and human-reviewed changes & Reliability and recovery after disturbances\\
\addlinespace[3pt]
Changing instructions with reliable motor skills & Language-based selection and composition of existing skills & Correct skill selection, response time, and performance on earlier instructions\\
\addlinespace[3pt]
New contacts or motor behaviors & Targeted data collection and supervised adaptation & Success on hardware, intervention cost, and effects on earlier work\\
\addlinespace[3pt]
Recurring new kinds of work & Versioned skill library and a learning scheduler & Whether the system initiates learning when needed and retains earlier skills\\
\bottomrule
\end{tabular}
\end{table}

At L4, the robot identifies the unmet need and initiates a learning cycle. A scheduler can weigh how often each problem occurs, how much work it delays, and whether the robot can practice within the site's supervision and safety limits. An empty feeder that stops work every shift can take priority over a rare failure with a dependable recovery. Feeder practice could run between shifts, with a way to restore the station and a rule for deferring to an incoming service request. Record who identified the need, who chose the practice window, and who supplied resets, demonstrations, or approval. That record distinguishes the work performed by the robot from the decisions and assistance supplied by staff.

After the refill skill passes its acceptance tests, save a versioned entry that records the parts, feeder geometry, and sensing conditions under which it worked. If a later shift uses different stock, those conditions guide whether the robot can reuse the skill, needs another trial, or should ask for help. Keep the prior entry and its validation record so a failed revision can be traced and withdrawn. Voyager illustrates the combination of goal selection and executable skill reuse in Minecraft \citep{wang2023voyager}. On robot tasks, CLARE shows how a system can select or add policy adapters as it receives externally supplied demonstrations \citep{clare2026}. A workbench trial can put goal selection and retention together by following what the robot decides to learn, what it saves, and which skills it can still execute after later updates.

After each cycle, test the new skill on instances set aside from practice and independently retest the jobs the operator already relies on. For example, a change that helps pass loose parts into the feeder can alter a shared gripper policy and bring back earlier failures in tool return. Continual-learning benchmarks such as LIBERO measure acquisition and retention across task sequences \citep{liu2023libero}. Across the same operating period, compare staff time spent supervising practice, restoring the station, and checking releases with time saved through fewer service interruptions. Repeating that accounting shows whether the growing repertoire reduces staff workload. It also reveals costs that recur in every cycle, which motivate testing whether the robot can improve the procedure it uses to learn the next skill.

\subsection{Improve How the Next Skill Is Learned}
\label{sec:l4l5}
\label{sec:scalerroute}

Even after the robot learns to refill a parts feeder and keeps the grasping and sorting skills it already uses, each new failure can still be expensive to resolve. The same practice routine may repeatedly collect the wrong evidence or accept a poor repair. Suppose that a motion is credited whenever the arm reaches a storage position. That signal can reward a tool placement that soon slips out. Revising the grasp fixes a particular action. Revising the practice check to reward secure placement changes which behaviors future learners acquire and which updates they accept. The difference matters at L5 because the benefit should reach the next learning problem, where the robot has no ready-made repair.

What the system revises should follow from where learning is failing. Repeated trials near the same starting pose point to changing which examples it collects. Spending most of each shift recovering the scene points to changing how practice is scheduled or reset. A mismatch between the recorded reward and the physical outcome calls for a better training signal. Where sensing blind spots or tooling bottlenecks stall every new skill, revising the hardware or sensor setup used during practice can likewise improve future learning. Eureka demonstrates how feedback from simulated policy training can guide revisions to an executable reward \citep{eureka2023}. Meta-learning offers a way to improve how examples turn into policy updates. A learned optimizer transferred an update rule across changes in network width and depth, while MAML learns a starting point from which the same gradient rule adapts more quickly \citep{andrychowicz2016learnedoptimizer,finn2017maml}. These approaches address different sources of cost. The physical test needs to establish which revision helps the next learner under the robot's operating constraints.

Test the procedure by giving matched fresh learners the old and revised versions and asking both to handle failures held out from the revision process \citep{luo2026physical2rsi}. For the workbench, the new check might have been developed after a slipping tool, and the new learners might face other fixtures and tools whose placement can fail in different ways. Use the same physical outcome checks, task conditions, and safety limits for both procedures. Record what experience led the system to propose the revision and which steps required human approval. Count the cost of finding and verifying it as well as the cost of using it. Measure whether the revised procedure gives better performance with the same resources or reaches a specified standard with less robot time, compute, or expert supervision. Keep earlier tasks in the test set. A procedure that changes how success is scored during training still needs to be judged by an independent check of what happened on the robot.

If a revised procedure helps, a separate experiment can ask whether experience also improves the component that proposes such revisions---for example, the routine that diagnoses failed practice checks and drafts replacements. Compare the revised component with its unchanged predecessor and with a version revised without access to the prior repair record. Give all three the same new problems and budget, and evaluate the procedures they produce on matched new learners. The unchanged version measures what the old component can do, and withholding the repair record tests the contribution of acquired experience \citep{luo2026physical2rsi}. Its results also give a reference for the next challenge, in which a change of body alters what the robot can sense, how it acts, and which experience it can still use.

\subsection{Learning across Bodies}
\label{sec:tegi}

The L5 comparison can be run within one deployed system, but moving the revised learning procedure to a different body tests how far the improvement carries. A new body changes what the procedure works with. A new camera can alter the evidence used to judge an outcome, and a new gripper can alter which examples help the robot learn. Both changes are concrete reasons to revalidate the choices about practice and verification that worked on the original body.

\textbf{Transferring skills and learning procedures.} Policy transfer shows what may carry over. RT-X found gains from pooling training data across robots \citep{octo2024openx}. HPT adapted a shared representation to two Franka Panda setups with different camera and action interfaces, and it beat training from scratch with about a hundred target demonstrations per task \citep{wang2024hpt}. SHADOW uses geometric masks to align observations at matching end-effector poses, which lets it transfer tabletop skills between arms or grippers without target demonstrations. It relies, however, on pair-specific training, calibrated cameras, fixed scenes, and comparable Cartesian actions \citep{lepert2025shadow}. To test transfer of the learning procedure itself, run both procedures on the receiving body with the same outcome check, and account for calibration and target data.

These comparisons also show what a cross-body claim should report. The receiving body, its calibration, and the target data used for adaptation belong in the evidence card beside the result, because each can explain part of the gain. A procedure that needs fewer target demonstrations on the new body to reach the same held-out success has carried something useful across; one that needs as many as training from scratch has not. Reporting both numbers, as HPT did against training from scratch, makes this difference visible.

\textbf{Continuing work across bodies.} Continuing a job on a new body also requires knowing which steps are already complete. RoboEarth separated task recipes from robot-specific skills \citep{waibel2011roboearth}, and studies of migratable agents and telepresence examined continuity across graphical and robotic interfaces or across physical proxies \citep{kriegel2011cmion,tejwani2020migratable,kishore2016beaming}. A robot taking over an inspection, for example, checks the record against the scene to decide which parts need another pass, and bodies working at the same time must agree on which observations are current. A test can compare the same receiving system at the same handoff point under three conditions: with the full task record and shared skills, with shared skills alone, or with only the receiver's starting repertoire. It should measure completion, repeated work, and human assistance, and separately retest prior skills and report the calibration and demonstrations needed to keep them. Even so, the roadmap begins with one deployed system, a recurring failure, and an independent test of whether the repair holds on later jobs (\Cref{sec:open} returns to agents that move between bodies).

\section{Conclusion and Open Problems}
\label{sec:conclusion}

\subsection{Summary}
\label{sec:summary}

The Levels of Embodied Intelligence (LoEI) framework describes how a system gains capabilities across six levels, from programmed control to improving the way it learns, and it reports the range of tasks the system can perform beside the level. Because the higher levels depend on what happens after deployment, LoEI pairs them with a test: a retained update must show gains on later held-out jobs against a matched control, with a record of the help it required. Our technical analysis separates the embodied acting and sensing substrate from the learning-loop mechanisms that produce, verify, and keep an update, and maps each area to that protocol. Applied to the public reports for \NAudit{} systems, the test finds months of experience collection and real improvements from short periods of practice, but no system with public evidence for all of our criteria for sustained autonomous improvement (\Cref{app:audit}). The roadmap therefore starts with that gap. It asks first whether an improvement lasts in everyday use, then whether the robot can choose what to learn next and keep its earlier skills, and finally whether it can improve how it learns and show the benefit on unfamiliar tasks (\Cref{sec:roadmap}).

\subsection{Open Problems}
\label{sec:open}

The roadmap names experiments that can be run with current methods. Even if those experiments succeed, several problems remain open.

\begin{enumerate}[leftmargin=1.6em,itemsep=3pt,topsep=2pt]
\item \textbf{Cheaper long-term evidence.} Matched tests over weeks of work cost robot time and staff time, which is one reason such evidence is rare. Shared testbeds and automated scoring can lower the cost (\Cref{sec:evaluation}), but only if the scorer stays independent of the learner.
\item \textbf{Checking the checker.} Learned outcome checkers can mislabel trials, and an L5 system may revise the very check that judges it. It is open how to keep an independent physical outcome check that scales with the number of tasks.
\item \textbf{Retention as the repertoire grows.} Retesting every earlier skill after each update soon becomes too expensive. We do not yet know how to choose the subset of earlier jobs to retest so that conflicts, like the different jar lids in \Cref{sec:continual}, are still caught.
\item \textbf{Safe practice during real work.} L3 and L4 require practice at the site while people rely on the robot. Bounding exploration, sharing time between practice and service, and keeping interruption effective after each update have not yet been solved together (\Cref{sec:safety}).
\item \textbf{Learning across bodies.} In the longer term, an agent might carry its tasks, memories, and skills as it moves between digital and physical bodies or operates several bodies at once. We call this possibility \emph{Trans-Embodied General Intelligence} (TEGI). Which parts carry over, such as task records, skills, or the learning procedure, and which must be relearned is still open, and the tests in \Cref{sec:tegi} are only a first step.
\end{enumerate}

\subsection{Outlook}
\label{sec:outlook}

Researchers can use the levels to state what a study has shown and what it should test next. The evidence card gives the community a common way to report what changed, how long the improvement lasted, and how much help people provided (\Cref{tab:evidence-card}). The companion repository helps readers find related studies with their code and data, and the leaderboard lets them check the sources and test conditions behind reported scores. Together, these resources can help researchers build on results from other labs and judge whether a result applies to their own setting. We hope that more researchers will follow robots over months of real use and share what held up, where the robots struggled, and when people had to step in. Over time, robots that learn reliably from everyday work could take on more of the repetitive and physically demanding tasks people face, provided that the people who work with them can see what has changed and decide when to trust them with new responsibilities.

\FloatBarrier
\begingroup
\hypersetup{urlcolor=black}
\setlength{\bibsep}{2.7pt plus 0.4pt minus 0.4pt}

\endgroup

\clearpage
\beginappendix
\crefalias{section}{appendix}
\crefalias{subsection}{appendix}
\crefname{appendix}{appendix}{appendices}
\Crefname{appendix}{Appendix}{Appendices}
\label{app:appendix}

\section{The System Matrix (Snapshot)}
\label{app:matrix}

\Cref{tab:matrix-snapshot} shows how the evidence can differ across systems. DayDreamer has task-specific training results, while OpenVLA is evaluated on a broader repertoire. Both the level and the breadth describe the cited setting.

\begingroup
  \BenchmarkTableFont
  \small
  \setlength{\tabcolsep}{5pt}
  \setlength{\LTpre}{4pt}
  \setlength{\LTpost}{4pt}
  \setlength{\LTcapwidth}{\linewidth}
  \renewcommand{\arraystretch}{1.15}
  \begin{longtable}{@{}>{\raggedright\arraybackslash}p{0.48\linewidth}p{0.08\linewidth}p{0.09\linewidth}>{\raggedright\arraybackslash}p{0.27\linewidth}@{}}
  \caption{\textbf{Selected systems and experiments.} The entries distinguish the breadth of a system's repertoire from the evidence for how it acquired it. Year refers to the first public release.}\label{tab:matrix-snapshot}\\
  \toprule
  \textbf{System} & \textbf{Year} & \textbf{Level} & \textbf{Breadth} \\
  \midrule
  \endfirsthead
  \multicolumn{4}{@{}l}{\tablename~\thetable{} (continued)}\\
  \toprule
  \textbf{System} & \textbf{Year} & \textbf{Level} & \textbf{Breadth} \\
  \midrule
  \endhead
  \bottomrule
  \endfoot
  QT-Opt \citep{kalashnikov2018qtopt} & 2018 & L1 & narrow \\
  ACT / ALOHA \citep{zhao2023act} & 2023 & L1 & narrow \\
  ALOHA Unleashed \citep{zhao2024alohaunleashed} & 2024 & L1 & narrow \\
  Diffusion Policy \citep{chi2023diffusionpolicy} & 2023 & L1 & narrow \\
  DayDreamer \citep{wu2022daydreamer} & 2022 & L1 & task-specific training \\
  RT-1 \citep{brohan2022rt1} & 2022 & L1 & tested on a common robot platform \\
  BC-Z \citep{jang2022bcz} & 2022 & L1.5 & one platform, multiple skills \\
  RT-2 \citep{brohan2023rt2} & 2023 & L2 & broad \\
  Octo \citep{octo2024} & 2024 & L2 & broad \\
  OpenVLA \citep{kim2024openvla} & 2024 & L2 & broad \\
  \piz \citep{black2024pi0} & 2024 & L2 & broad \\
  RDT-1B \citep{liu2024rdt} & 2024 & L2 & broad \\
  GR-2 \citep{liu2024gr2} & 2024 & L2 & broad \\
  GR00T N1 \citep{bjorck2025groot} & 2025 & L2 & broad \\
  SmolVLA \citep{smolvla2025} & 2025 & L2 & broad \\
  Gemini Robotics (initial release) \citep{geminirobotics2025} & 2025 & L2 & broad \\
  RoboCat \citep{robocat2023} & 2023 & L3 cand. & simulated and physical arms \\
  \pist \citep{pi06star2025} & 2025 & L3 cand. & several deployment tasks \\
  HIL-SERL \citep{luo2024hilserl} & 2024 & L3 cand. & narrow \\
  AutoRT \citep{google2024autort} & 2024 & L3 cand. & narrow \\
  ENPIRE \citep{enpire2026} & 2026 & L3 cand. & narrow \\
  VLA-RFT \citep{vlarft2025} & 2025 & L3 cand. & narrow \\*
  Voyager \citep{wang2023voyager} & 2023 & L3 cand. & narrow (virtual) \\*
  LYRA \citep{lyra2025} & 2025 & Prototype & narrow \\
  \end{longtable}
\endgroup

\paragraph{Reading the labels.} L1.5 denotes a working placement between specialists and generalists. ``L3 cand.'' marks systems with mechanisms for L3 whose public evidence does not pass the full L3 test, and ``Prototype'' identifies systems that study later learning mechanisms without verified evidence. The audit in \Cref{app:audit} records the evidence behind those judgments for the systems it covers.

\section{Measurement Protocols}
\label{app:protocols}

The thresholds below document the audit's working choices. Measure performance of the deployed system on tasks kept separate from practice; \Cref{tab:evidence-card} in \Cref{sec:evaluation} summarizes the information needed to assess the result.

\paragraph{P1: Improvement during operation.}
Use a fixed evaluation suite, separate from practice, and compare performance across operating periods. The audit used a proposed eight-week window, at least 20 tasks and 20 trials per task per evaluation, and at least three task categories for claims extending beyond one skill family. It looked for a gain of 10 percentage points in success rate. For a baseline of at least 90\% and below 100\%, halving the remaining error also qualified. Attribute the gain using P5. For future virtual evaluations, set the window by interactions and successive update cycles, and report compute and elapsed time.

Record who selected the data, triggered training, approved the update, and supplied resets or feedback. The audit allowed up to 10 human corrections per 100 episodes and excluded operator-led retraining and newly collected human demonstrations. Automatic optimization using labeled data and a human decision to start or approve an update are separate parts of this record.

\paragraph{P2: Source of the update.}
Record what was retained and how it was acquired. A weight update must use some autonomous interaction experience or rollouts from models updated during operation. Report this share separately from offline synthetic data and human input. For memory and code, identify the retained change and the later behavior it improves. Re-observing a moved object refreshes state. Evidence for learning comes from a change that helps on later trials, such as a better way to search or recover.

\paragraph{P3: Retention.}
For each earlier task with a positive baseline, divide its new success rate by its baseline success rate and cap the ratio at 1. Average these ratios across tasks. After the system acquires at least five new skill families through self-initiated learning, the protocol calls for average retention of at least 95\% and retention of at least 80\% on each included task. Set the evaluation plan in advance and report per-task success rates, including tasks with a zero baseline.

\paragraph{P4: Breadth.}
Report the task families, bodies, and environments used in evaluation. When assessing transfer to a new body, report zero-shot success and, where available, the result of fine-tuning on that body for the same tasks.

\paragraph{P5: Attributing the gain.}
Compare the change in performance with a matched control that holds the relevant weights, persistent memory, or code fixed. Use a paired 95\% bootstrap interval over tasks for the difference in gains. The lower bound must exceed zero. Report any separate tests of the contribution of human feedback.

The audit uses P1, P2, and P5 to assess sustained improvement. P3 describes retention, and P4 describes breadth where evidence is available. See \Cref{sec:transitions} for research directions on improving the learner.

\FloatBarrier

\section{Benchmark Collection and Literature Snapshot}
\label{app:aggregation}

\subsection{Benchmark Collection}
\label{app:benchmark-method}

The initial search cutoff was October 13, 2026. Sources comprise official benchmark sites and leaderboards, benchmark and model papers on arXiv, and the resources compared in \Cref{tab:related-artifacts}. Repository-logged queries combine benchmark names with ``leaderboard'', ``SOTA'', and ``success rate'' across arXiv listings, general web search, and official sites. Inclusion requires a public embodied-AI evaluation and at least one numerical result with an identifiable primary source. Benchmarks without public numbers and single-model pages without evaluation details are excluded. Duplicate names are consolidated, including VLN-CE into VLN-CE (R2R) and SimplerEval into SimplerEnv.

Every retained number was checked against its cited source; entries record the model, score, date, and source link. A SOTA entry denotes the highest reported value among included records for a fixed benchmark setting. Ties and mismatched settings are flagged and never averaged. We verified sources only and did not independently reproduce any result.

The benchmark collection was updated on October 20, 2026. \Cref{app:sota-sample} gives examples from the original papers. The audit examines a separate sample from October 13. The technical discussion also cites relevant work outside these snapshots.

\subsection{arXiv Search Scopes and Counting}
\label{app:arxiv-search}

\noindent\textbf{Narrow scope (Query 1 only).}
This scope covers work aimed at physical robots, including simulation intended for hardware. For example, simulated grasping for a physical manipulator belongs to this scope.

\noindent\textbf{Broad scope (Queries 1--6).}
The broad series takes the deduplicated union of all six queries. The scope includes the physical-robot work above and adds virtual embodied agents and relevant general-AI capabilities such as memory, tool use, and self-improvement. A skill learner designed for a virtual world belongs to this broader scope.

\paragraph{Search fields and dates.}
We queried the arXiv metadata archive as of December 1, 2026, matching paper titles and abstracts across all subject categories without category filtering. Records were included if their initial submission date fell between January 1, 2010 and December 1, 2026 (inclusive; the latest matched initial submission was dated November 27, 2026). The dashed segments in \Cref{fig:arxiv-trends} reflect this partial-year 2026 total.

\paragraph{Exact queries.}
Each Boolean expression below is evaluated over paper titles and abstracts; quotation marks denote exact phrases, \texttt{*} matches token prefixes, and a record may match multiple queries.

\begingroup
\raggedright
\setlength{\parskip}{4pt}
\textsf{\textbf{1. Physical robots (included in both scopes).}} \texttt{("robot learning" OR "robotic learning" OR "robot manipulation" OR "robotic manipulation" OR "robot grasping" OR "robotic grasping" OR "robot navigation" OR "robotic navigation" OR "humanoid robot" OR "humanoid robots" OR "vision language action" OR "robot control" OR "robotic control")}

\textsf{\textbf{Additional queries for the broad scope (2--6)}}\par\nobreak

\textsf{\textbf{2. Embodied agents.}} \texttt{("embodied ai" OR "embodied intelligence" OR "embodied artificial intelligence" OR "embodied agent" OR "embodied agents" OR "vision language navigation")}

\textsf{\textbf{3. World models.}} \texttt{("world model" OR "world models") AND (robot* OR embodied OR "physical intelligence" OR "physical ai")}

\textsf{\textbf{4. Agent memory.}} \texttt{("long term memory" OR "agent memory" OR "agent memories" OR "memory augmented" OR "episodic memory") AND ("language agent" OR "language agents" OR "llm agent" OR "llm agents" OR "embodied agent" OR "embodied agents")}

\textsf{\textbf{5. Agent tool use.}} \texttt{("tool use" OR "tool using" OR "tool learning" OR "tool augmented") AND ("language agent" OR "language agents" OR "llm agent" OR "llm agents" OR "embodied agent" OR "embodied agents")}

\textsf{\textbf{6. Agent self-improvement.}} \texttt{("recursive self improvement" OR "self improving agent" OR "self improving agents" OR "self improvement" OR "self evolving agent" OR "self evolving agents") AND (agent* OR robot* OR embodied)}
\par
\endgroup

\paragraph{Deduplication and annual counts.}
We key each record by its arXiv paper ID, keep all query labels it matched, and assign it to the calendar year of its first version. For each year, the narrow series counts distinct IDs matching Query 1. The broad series counts distinct IDs matching any of Queries 1--6. A paper that matches Queries 1, 3, and 4 contributes one to each series. A paper that matches only Query 4 contributes one to the broad series. Across all years the resulting samples contain 11,945 narrow records and 16,898 broad records. In 2025, 2,208 of 3,149 broad records match Query 1, so the five extra queries add 941 distinct IDs. These are raw counts from a metadata search. Paper terminology and total arXiv submissions can affect them.

\paragraph{Co-mentions and source files.}
\Cref{fig:keyword-comentions} uses the same 16,898-record broad sample. For each record, we join its title and abstract and apply 13 fixed regular-expression rules. Each matched group and each unordered pair of matched groups counts once per record. Node area is proportional to the group count, and link width scales with the square root of the joint count. The displayed links are the union of each group's two strongest eligible pairs by joint count. Ties are broken by the ordered group identifiers, and the dexterity--manipulation pair is excluded because their matching rules overlap. To compare scopes in \Cref{app:comentions}, we apply the same rules to the records that match query group 1. Each reported share divides the joint count by the number of records matching the specified topic within that scope. The search queries, annual counts, co-mention rules, and pairwise counts are archived in the companion GitHub repository. Reproducing the exact totals requires the same metadata snapshot, since subsequent updates to arXiv records can change match counts.

\subsection{Keyword Co-mentions by Group}
\label{app:comentions}

\begin{figure}[t]
  \centering
  \includegraphics[width=0.86\linewidth]{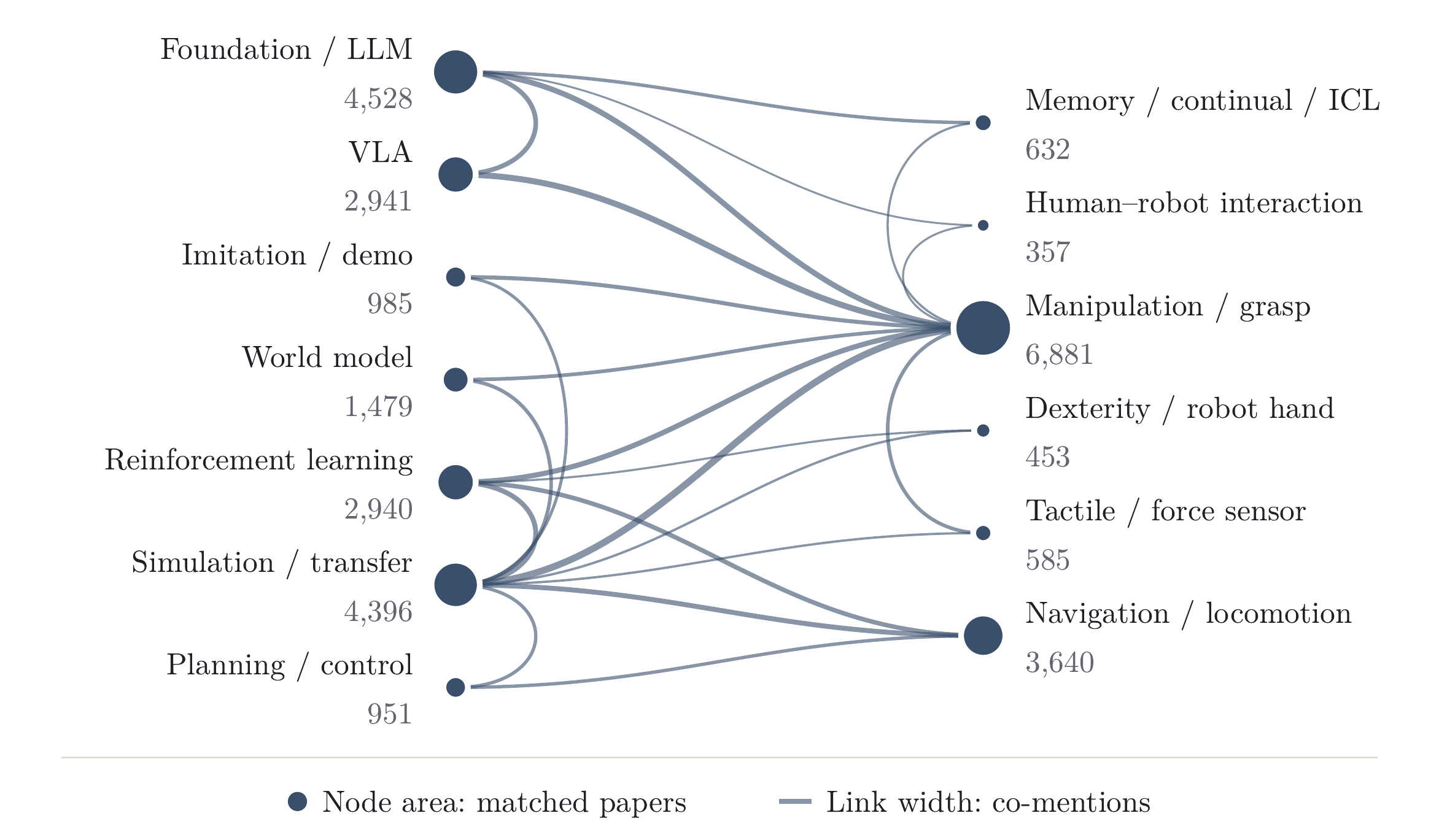}
  \caption{\textbf{Keyword co-mentions in the arXiv candidate set.} Each node represents a keyword group. Its area shows how many records match that group, and thicker links indicate more records matching both connected groups. LLM, VLA, and ICL denote large language model, vision--language--action, and in-context learning. Manipulation and simulation or transfer form the largest overlap, with 2,185 records. Simulation or transfer also appears in about three in ten navigation records. VLA and tactile terms most often overlap with manipulation, while memory terms most often overlap with foundation or LLM terms in this sample. See \Cref{app:arxiv-search} for the counting rules and the discussion below for per-group overlaps.}
  \label{fig:keyword-comentions}
\end{figure}

This subsection gives the per-group overlaps behind \Cref{fig:keyword-comentions}. Each share divides the number of records matching both groups by the size of the group being discussed, so that pairs can be compared across groups of different sizes. A record can count in several groups.

\paragraph{Task groups.} Manipulation and grasping form the largest group, and their most frequent pairing is with simulation or transfer. About three in ten records in both the manipulation and the navigation groups mention simulation or transfer. VLA terms appear in nearly a quarter of manipulation records but in only about one in twenty navigation records. Planning and control terms have their largest overlaps with navigation and with simulation.

\paragraph{Model and training groups.} More than half of the VLA records and about two thirds of the imitation and demonstration records also mention manipulation. The foundation-model and LLM group has its largest overlap with manipulation, followed by VLA. Reinforcement learning is spread more widely: two in five of its records also match manipulation, slightly more than a third match simulation or transfer, and nearly three in ten match navigation or locomotion. The world-model group overlaps almost equally with manipulation and with simulation or transfer, each covering about a third of the group. Simulation therefore links several task and training areas, whereas VLA and demonstration records concentrate on manipulation.

\paragraph{Smaller groups.} About four in five tactile or force-sensing records also mention manipulation. Most dexterity and robot-hand records do as well, partly because the two keyword rules overlap. Once that pair is left out of the drawing, the leading dexterity links are to simulation or transfer and to reinforcement learning. Human--robot interaction is spread more evenly: manipulation, foundation models, and navigation each appear in roughly a fifth to a quarter of the group, although the graph draws only its two largest pairs. Memory, continual learning, and in-context learning are more concentrated. About two thirds of that group also match foundation models or LLMs, and about one fifth match manipulation.

\paragraph{Narrow scope.} The search scope can change which patterns stand out. In the physical-robot subset, about 32\% of manipulation records mention simulation or transfer, as in the broad sample. The leading overlap for memory changes, however. About a third of the physical-robot memory records match foundation models, while just over half match manipulation.

\Needspace{15\baselineskip}
\subsection{Annual arXiv Counts}
\label{app:arxiv-annual-counts}

These are the exact values plotted in \Cref{fig:arxiv-trends}. Counts are grouped by first-version year using the rules in Appendix~\ref{app:arxiv-search}.

\noindent\begin{minipage}{\linewidth}
\centering
\captionsetup{type=table}
\caption{\textbf{Annual counts of distinct arXiv records.} Both series rise sharply after 2023. The starred 2026 row covers the partial year through December 1.}
\label{tab:arxiv-annual-counts}
\begin{tabular}{@{}rrr@{\hspace{3em}}rrr@{}}
\toprule
\textbf{Year} & \textbf{Narrow scope} & \textbf{Broad scope} & \textbf{Year} & \textbf{Narrow scope} & \textbf{Broad scope} \\
\cmidrule(r){1-3}\cmidrule(l){4-6}
2010 & 11 & 11  & 2019 & 351 & 376 \\
2011 & 10 & 13  & 2020 & 479 & 516 \\
2012 & 16 & 18  & 2021 & 526 & 595 \\
2013 & 32 & 35  & 2022 & 649 & 761 \\
2014 & 47 & 51  & 2023 & 848 & 1,055 \\
2015 & 39 & 44  & 2024 & 1,274 & 1,719 \\
2016 & 109 & 115 & 2025 & 2,208 & 3,149 \\
2017 & 143 & 152 & 2026\textsuperscript{*} & 4,943 & 8,013 \\
2018 & 260 & 275 & & & \\
\bottomrule
\end{tabular}
\end{minipage}

\Needspace{22\baselineskip}
\section{System Source Index}
\label{app:inventory}

\subsection{Agent Systems (\NA)}

\Cref{tab:system-source-index} links the working placements to the reports behind them. The number after each name gives its working level; C marks an L3 candidate (the \NCand{} candidates audited in \Cref{app:audit} plus three additional inventory candidates outside that October 13 batch: RoboCat, GigaBrain-0.5M*, and SuperNav), F marks an audited system whose reported setup did not satisfy an L3 audit condition (CLARE; \Cref{app:audit}), and P marks a prototype, as in \Cref{app:matrix}. For frameworks such as DreamerV3, StarVLA, and RoboVLMs, the labels describe the evaluated policies. Skill-Harness Evolution is the inventory name for SHAPER. Gemini Robotics 1.5 links to its own technical report, whereas \Cref{app:matrix} cites the earlier Gemini Robotics paper.

\begingroup
\scriptsize
\setlength{\tabcolsep}{2pt}
\setlength{\LTleft}{0pt}
\setlength{\LTright}{\fill}
\setlength{\LTpre}{8pt}
\setlength{\LTpost}{4pt}
\begin{longtable}{@{}lllll@{}}
\caption{\textbf{Sources for the system inventory.} Use each link to check the system and evaluation that its working placement refers to.}\label{tab:system-source-index}\\
\toprule
\endfirsthead
\multicolumn{5}{@{}l}{\textbf{Agent systems (continued)}}\\
\toprule
\endhead
\bottomrule
\endfoot
\href{https://arxiv.org/abs/2304.13705}{ACT/ALOHA (1)} & \href{https://arxiv.org/abs/2303.04137}{Diffusion Policy (1)} & \href{https://arxiv.org/abs/1806.10293}{QT-Opt (1)} & \href{https://arxiv.org/abs/1903.11239}{TossingBot (1)} & \href{https://arxiv.org/abs/2212.06817}{RT-1 (1)} \\
\href{https://arxiv.org/abs/2301.04104}{DreamerV3 (1)} & \href{https://arxiv.org/abs/2206.14176}{DayDreamer (1)} & \href{https://arxiv.org/abs/2410.13126}{ALOHA Unleashed (1)} & \href{https://arxiv.org/abs/2202.02005}{BC-Z (1.5)} & \href{https://arxiv.org/abs/2309.01918}{RoboAgent (1.5)} \\
\href{https://arxiv.org/abs/2303.03378}{PaLM-E (2)} & \href{https://arxiv.org/abs/2307.15818}{RT-2 (2)} & \href{https://arxiv.org/abs/2405.12213}{Octo (2)} & \href{https://arxiv.org/abs/2406.09246}{OpenVLA (2)} & \href{https://arxiv.org/abs/2410.24164}{\piz{} (2)} \\
\href{https://arxiv.org/abs/2410.07864}{RDT-1B (2)} & \href{https://arxiv.org/abs/2410.06158}{GR-2 (2)} & \href{https://arxiv.org/abs/2501.09747}{\piz-FAST (2)} & \href{https://arxiv.org/abs/2506.01844}{SmolVLA (2)} & \href{https://arxiv.org/abs/2503.19757}{Dita (2)} \\
\href{https://arxiv.org/abs/2503.08950}{FP3 (2)} & \href{https://arxiv.org/abs/2508.21112}{EO-1 (2)} & \href{https://arxiv.org/abs/2502.14420}{ChatVLA (2)} & \href{https://arxiv.org/abs/2605.31286}{DeMaVLA (2)} & \href{https://arxiv.org/abs/2609.01596}{Facet-0 (2)} \\
\href{https://www.figure.ai/news/helix}{Helix (2)} & \href{https://arxiv.org/abs/2503.14734}{GR00T N1 (2)} & \href{https://arxiv.org/abs/2510.03342}{Gemini Robotics 1.5 (2)} & \href{https://arxiv.org/abs/2504.16054}{\pizf{} (2)} & \href{https://arxiv.org/abs/2204.01691}{SayCan (2)} \\
\href{https://arxiv.org/abs/2307.05973}{VoxPoser (2)} & \href{https://arxiv.org/abs/2409.01652}{ReKep (2)} & \href{https://arxiv.org/abs/2605.30280}{Qwen-VLA (2)} & \href{https://arxiv.org/abs/2607.17977}{RynnBrain 1.1 (2)} & \href{https://model.lejurobot.com/kuavo-vla-1}{KUAVO-VLA-1.0 (2)} \\
\href{https://www.perceptron.inc/blog/introducing-isaac-0-5}{Isaac-0.5 (2)} & \href{https://arxiv.org/abs/2608.16885}{$\tau$0-VLA (2)} & \href{https://arxiv.org/abs/2607.27205}{TurboVLA (2)} & \href{https://arxiv.org/abs/2607.15330}{Xiaomi-Robotics-1 (2)} & \href{https://arxiv.org/abs/2607.08575}{FabriVLA (2)} \\
\href{https://arxiv.org/abs/2607.06403}{LingBot-VLA 2.0 (2)} & \href{https://arxiv.org/abs/2606.17846}{Qwen-RobotManip (2)} & \href{https://arxiv.org/abs/2606.14409}{Hy-Embodied-0.5-VLA (2)} & \href{https://arxiv.org/abs/2605.30877}{Wall-OSS-0.5 (2)} & \href{https://arxiv.org/abs/2604.05014}{StarVLA (2)} \\
\href{https://generalistai.com/blog/gen-1}{GEN-1 (2)} & \href{https://arxiv.org/abs/2602.12684}{Xiaomi-Robotics-0 (2)} & \href{https://huggingface.co/Spirit-AI-robotics/Spirit-v1.5}{Spirit-v1.5 (2)} & \href{https://arxiv.org/abs/2503.06669}{GO-1 (2)} & \href{https://arxiv.org/abs/2412.14058}{RoboVLMs (2)} \\
\href{https://arxiv.org/abs/2608.20430}{RISE (2)} & \href{https://arxiv.org/abs/2607.08639}{LingBot-VA 2.0 (2)} & \href{https://generalistai.com/blog/gen-0}{GEN-0 (2)} & \href{https://arxiv.org/abs/2411.04999}{DynaMem (2)} & \href{https://arxiv.org/abs/2306.11706v2}{RoboCat (C)} \\
\href{https://arxiv.org/abs/2401.12963}{AutoRT (C)} & \href{https://arxiv.org/abs/2510.00406}{VLA-RFT (C)} & \href{https://arxiv.org/abs/2509.23829}{DexFlyWheel (C)} & \href{https://arxiv.org/abs/2404.07428}{AdaDemo (C)} & \href{https://arxiv.org/abs/2310.01361}{GenSim (C)} \\
\href{https://arxiv.org/abs/2310.12931}{Eureka (C)} & \href{https://arxiv.org/abs/2305.16291}{Voyager (C)} & \href{https://arxiv.org/abs/2601.09512}{CLARE (F)} & \href{https://arxiv.org/abs/2610.12126}{SuperNav (C)} & \href{https://arxiv.org/abs/2607.08448}{Harness VLA (RPent) (C)} \\
\href{https://arxiv.org/abs/2604.15483}{\pizs{} (C)} & \href{https://arxiv.org/abs/2602.12099}{GigaBrain-0.5M* (C)} & \href{https://github.com/dexmal/opendm}{DM0.5 (C)} & \href{https://robochallenge.ai/}{Era0 (C)} & \href{https://arxiv.org/abs/2610.18867}{EmbodiedEvo (C)} \\
\href{https://arxiv.org/abs/2607.14047}{Zero2Skill (C)} & \href{https://arxiv.org/abs/2605.00416}{Learning While Deploying (C)} & \href{https://arxiv.org/abs/2609.32069}{FIND (C)} & \href{https://arxiv.org/abs/2610.07969}{EmbodiedSmith (C)} & \href{https://arxiv.org/abs/2608.16590}{Zetta (C)} \\*
\href{https://arxiv.org/abs/2605.10993}{ECHO (C)} & \href{https://arxiv.org/abs/2510.20685}{C-NAV (C)} & \href{https://developers.googleblog.com/gemini-4-argon-for-robotics/}{Gemini 4 Argon (C)} & \href{https://arxiv.org/abs/2606.19980}{ENPIRE (C)} & \href{https://arxiv.org/abs/2410.21845}{HIL-SERL (C)} \\*
\href{https://arxiv.org/abs/2511.14759}{\pist{} (C)} & \href{https://arxiv.org/abs/2509.18597}{LYRA (P)} & \href{https://proceedings.mlr.press/v306/ji26k.html}{HiMe (P)} & \href{https://arxiv.org/abs/2506.24019}{Ella (P)} & \href{https://arxiv.org/abs/2608.11350}{Skill-Harness Evolution (P)} \\
\end{longtable}
\endgroup

\subsection{Components (\NC)}
\begingroup\scriptsize

Self-Evolving Humanoids, Open X-Embodiment, Genie 3, COSMOS, V-JEPA 2, UniSim, Ctrl-World, CLAP, Where2Act, VRB, RT-Affordance, AFUN, ABot-M0, ABot-M0.5, WALL-WM, cuRobo (including cuRoboV2), GraspGen.
\endgroup

\section{Examples from the Benchmark Collection}
\label{app:sota-sample}
The companion benchmark collection tracks \NB{} embodied-AI evaluation suites with source links and test settings. As \Cref{tab:benchmark-examples} illustrates, two LIBERO scores can look close while reflecting different training and evaluation setups, so the collection keeps those details alongside every author-reported score to help readers judge comparability.

\noindent\begin{minipage}{\linewidth}
\small\setlength{\tabcolsep}{4pt}
\captionsetup{type=table}
\caption{\textbf{Author-reported benchmark examples.} Similar scores can come from distinct setups, so the rows retain the training and evaluation settings.}
\label{tab:benchmark-examples}
\begin{tabular}{@{}p{2.2cm}>{\raggedright\arraybackslash}p{4.3cm}>{\raggedright\arraybackslash}p{8.5cm}@{}}
\toprule
\textbf{Suite} & \textbf{Model} & \textbf{Setting and result} \\
\midrule
RoboDojo-Sim & VPP2 \citep{vpp22026} & Full-task instructions, no subtask planning: score 39.26 and 32.26\% success \\
\midrule
LIBERO & G0.5 \citep{liu2026g05} & Fine-tuned on LIBERO: 98.9\% mean success \\
 & VPP2 \citep{vpp22026} & Post-trained on the four standard suites: 98.8\% mean in-distribution success \\
\midrule
SimplerEnv & G0.5 \citep{liu2026g05} & WidowX, post-trained on BridgeData V2: 87.3\% mean success \\
\bottomrule
\end{tabular}
\end{minipage}

\section{Audit of Public Evidence}
\label{app:audit}

The October 13, 2026 audit examined \NAudit{} systems drawn from the system inventory of \NA{} systems to assess public evidence of continued improvement and related mechanisms. Three other systems carrying candidate working placements in \Cref{app:inventory} (RoboCat, GigaBrain-0.5M*, and SuperNav), along with real-robot learning studies discussed in the technical landscape such as LiReN, SOAR, and online RL for mobile manipulation, fall outside this October 13 audit batch \citep{robocat2023,gigabrain2026,supernav2026,stachowicz2025lifelong,zhou2024autonomous,mendonca2025continuously,sharma2023selfimproving,ghasemipour2025}.

Table~\ref{tab:audit} summarizes the October 13 audit. Of the \NAudit{} sampled systems, \NFull{} met the full protocol, \NCand{} had partial or insufficient evidence, and one reported setup failed an audit condition. The rows point to recurring evidence gaps. Short physical runs leave durability open, and gains after multiple changes are difficult to attribute without a matched control. Extended audit notes are available in the companion GitHub repository.

\clearpage
\begingroup
\footnotesize
\setlength{\tabcolsep}{4pt}
\setlength{\LTpre}{4pt}
\renewcommand{\arraystretch}{1.14}
\begin{longtable}{@{}>{\raggedright\arraybackslash}p{0.26\linewidth}>{\raggedright\arraybackslash}p{0.355\linewidth}>{\raggedright\arraybackslash}p{0.345\linewidth}@{}}
\caption{\textbf{Audit of public evidence for sustained improvement.} None of the \NAudit{} sampled systems met the full protocol. The entries show where repeated tests or controls would strengthen the evidence.}\label{tab:audit}\\
\toprule
\textbf{System and source} & \textbf{Reported evidence} & \textbf{Scope of the evidence} \\
\midrule
\endfirsthead
\multicolumn{3}{l}{\tablename~\thetable{} (continued)}\\
\toprule
\textbf{System and source} & \textbf{Reported evidence} & \textbf{Scope of the evidence} \\
\midrule
\endhead
\bottomrule
\endfoot
\multicolumn{3}{@{}l}{\textbf{Candidate evidence (\NCand{})}}\\*
\pist{} \citep{pi06star2025} & Training uses deployments, autonomous rollouts, and expert interventions. & The role of the update and the full intervention budget remain open. \\
HIL-SERL \citep{luo2024hilserl} & Real-robot gains with logged corrections. & Training sessions span hours. \\
AutoRT \citep{google2024autort} & Seven months of collection. RT-1 co-fine-tuning improved the reported pick and wipe tests. & Collection duration and post-update evaluation measure different periods. \\
ENPIRE \citep{enpire2026} & Physical trials inform policy and training-code updates. & The real-robot learning runs span hours. \\
VLA-RFT \citep{vlarft2025} & World-model rollouts support fine-tuning for LIBERO. & Benchmark results measure the resulting policy. \\
DexFlyWheel \citep{dexflywheel2025} & Simulated rollouts and augmentation feed successive training rounds. & Iterative gains were assessed in simulation. Final policies also transferred to two physical tasks. \\
AdaDemo \citep{adademo2024} & Active demonstration collection improves a policy across training rounds. & Reported gains concern simulation training. \\
GenSim \citep{gensim2023} & Generated tasks and demonstrations support policy training. & Physical tests concern transfer after adaptation. \\
Eureka \citep{eureka2023} & Simulation feedback guides reward-code search. & Evaluation measures policies trained on the generated rewards. \\
Voyager \citep{wang2023voyager} & Retains executable skills in a virtual environment. & The skill-library ablation measures reuse within the reported interaction budget. \\
\pizs{} \citep{pi072026} & Generalist policy and steering results. & The audit found insufficient evidence for a sustained autonomous update. \\
DM0.5 \citep{dm052026} & The code release identifies the model and its implementation. & Insufficient evidence for a deployment update. \\
Era0 \citep{era02026} & The public benchmark lists the system and task scores. & Insufficient evidence for a deployment update. \\
Harness VLA \citep{harnessvla2026} & Retains interaction traces and prior experience for use in later tasks. & Benchmark and robot demonstrations establish short-run behavior. \\
Zero2Skill \citep{zero2skill2026} & Automates collection and resets, with reusable operator corrections. & The reported comparison measures human effort and policy success in desktop clearing. \\
Learning While Deploying \citep{lwd2026} & Fleet rollouts and human interventions update a shared policy. & The reported online study ran for four hours. \\
FIND \citep{find2026} & Real-robot practice trains a residual policy. & The representative six-hour run included human scene recoveries. \\
EmbodiedSmith \citep{qin2026embodiedsmith} & Simulation-generated experience feeds later training. & Reports a data pipeline and downstream results. \\
Zetta \citep{zetta2026} & Self-exploration adds critic and recovery code. & Gains are reported on a simulation benchmark. \\
EmbodiedEvo \citep{embodiedevo2026} & Success rises from 8.50\% to 30.17\% with retained skills and lessons. & Matched simulation comparison with the same executor. \\
C-NAV \citep{cnav2025} & Feature replay and distillation support retention of navigation categories. & Measured in a continual-learning benchmark. \\
ECHO \citep{echo2026} & Success rollouts build a memory tested on held-out evaluations. & Ablations address memory within the benchmark setting. \\
Gemini 4 Argon \citep{argon2026robotics} & A vendor report describes synthetic data for a separate policy and hardware trial-and-revision. & Limited information on the role of human assistance and persistence. \\
\midrule
\multicolumn{3}{@{}l}{\textbf{Reported setup fails an audit condition (\NFail{})}}\\*
CLARE \citep{clare2026} & New adapters are trained from externally supplied demonstrations. & The assessed training lacks the autonomous experience required by P2. \\
\end{longtable}
\endgroup


\begin{thebibliography}{266}
\providecommand{\natexlab}[1]{#1}
\providecommand{\url}[1]{\texttt{#1}}
\expandafter\ifx\csname urlstyle\endcsname\relax
  \providecommand{\doi}[1]{doi: #1}\else
  \providecommand{\doi}{doi: \begingroup \urlstyle{rm}\Url}\fi

\bibitem[{AEI Team} et~al.(2026){AEI Team}, Zhang, Huang, Xia, Dai, Nian, Fei,
  Wu, Lyu, Chen, Dong, Zhang, Shen, and Duan]{aei2026agentic}
{AEI Team}, Zhang, S., Huang, S., Xia, C., Dai, C., Nian, C., et~al.
\newblock \href{https://arxiv.org/abs/2611.40518}{Towards agentic embodied
  intelligence}.
\newblock \href{https://arxiv.org/abs/2611.40518}{arXiv:2611.40518}, 2026.

\bibitem[Agarwal et~al.(2021)Agarwal, Schwarzer, Castro, Courville, and
  Bellemare]{agarwal2021statisticalprecipice}
Agarwal, R., Schwarzer, M., Castro, P.~S., Courville, A.~C., and Bellemare,
  M.~G.
\newblock Deep reinforcement learning at the edge of the statistical precipice.
\newblock In \emph{Advances in Neural Information Processing Systems},
  volume~34, pp.\  29304--29320, 2021.

\bibitem[Ahn et~al.(2024)Ahn, Dwibedi, Finn, Arenas, et~al.]{google2024autort}
Ahn, M., Dwibedi, D., Finn, C., Arenas, M.~G., et~al.
\newblock \href{https://arxiv.org/abs/2401.12963}{{AutoRT}: Embodied foundation
  models for large scale orchestration of robotic agents}.
\newblock \href{https://arxiv.org/abs/2401.12963}{arXiv:2401.12963}, 2024.

\bibitem[Alimardani et~al.(2013)Alimardani, Nishio, and
  Ishiguro]{alimardani2013ownership}
Alimardani, M., Nishio, S., and Ishiguro, H.
\newblock \href{https://doi.org/10.1038/srep02396}{Humanlike robot hands
  controlled by brain activity arouse illusion of ownership in operators}.
\newblock \emph{Scientific Reports}, 3:\penalty0 2396, 2013.

\bibitem[Ames et~al.(2017)Ames, Xu, Grizzle, and Tabuada]{ames2017cbf}
Ames, A.~D., Xu, X., Grizzle, J.~W., and Tabuada, P.
\newblock \href{https://doi.org/10.1109/TAC.2016.2638961}{Control barrier
  function based quadratic programs for safety critical systems}.
\newblock \emph{IEEE Transactions on Automatic Control}, 62\penalty0
  (8):\penalty0 3861--3876, 2017.

\bibitem[Amin et~al.(2026)Amin, Aniceto, Balakrishna, Black,
  et~al.]{pi06star2025}
Amin, A., Aniceto, R., Balakrishna, A., Black, K., et~al.
\newblock \href{https://doi.org/10.15607/RSS.2026.XXII.087}{{$\pi^{*}_{0.6}$}:
  A {VLA} that learns from experience}.
\newblock In \emph{Robotics: Science and Systems}, 2026.

\bibitem[Andrychowicz et~al.(2016)Andrychowicz, Denil, G{\'o}mez~Colmenarejo,
  Hoffman, Pfau, Schaul, Shillingford, and
  de~Freitas]{andrychowicz2016learnedoptimizer}
Andrychowicz, M., Denil, M., G{\'o}mez~Colmenarejo, S., Hoffman, M.~W., Pfau,
  D., Schaul, T., et~al.
\newblock Learning to learn by gradient descent by gradient descent.
\newblock In \emph{Advances in Neural Information Processing Systems},
  volume~29, pp.\  3981--3989, 2016.

\bibitem[Andrychowicz et~al.(2017)Andrychowicz, Wolski, Ray, Schneider, Fong,
  Welinder, McGrew, Tobin, Abbeel, and Zaremba]{andrychowicz2017her}
Andrychowicz, M., Wolski, F., Ray, A., Schneider, J., Fong, R., Welinder, P.,
  et~al.
\newblock Hindsight experience replay.
\newblock In \emph{Advances in Neural Information Processing Systems},
  volume~30, pp.\  5048--5058, 2017.

\bibitem[Assran et~al.(2023)Assran, Duval, Misra, Bojanowski, Vincent, Rabbat,
  LeCun, and Ballas]{ijepa2023}
Assran, M., Duval, Q., Misra, I., Bojanowski, P., Vincent, P., Rabbat, M.,
  et~al.
\newblock
  \href{https://openaccess.thecvf.com/content/CVPR2023/html/Assran_Self-Supervised_Learning_From_Images_With_a_Joint-Embedding_Predictive_Architecture_CVPR_2023_paper.html}{Self-supervised
  learning from images with a joint-embedding predictive architecture}.
\newblock In \emph{Proceedings of the IEEE/CVF Conference on Computer Vision
  and Pattern Recognition}, pp.\  15619--15629, 2023.

\bibitem[Assran et~al.(2025)Assran, Bardes, Fan, Garrido, Howes, Komeili,
  et~al.]{vjepa22025}
Assran, M., Bardes, A., Fan, D., Garrido, Q., Howes, R., Komeili, M., et~al.
\newblock \href{https://arxiv.org/abs/2506.09985}{{V-JEPA 2}: Self-supervised
  video models enable understanding, prediction and planning}.
\newblock \href{https://arxiv.org/abs/2506.09985}{arXiv:2506.09985}, 2025.

\bibitem[{\AA}str{\"o}m \& Wittenmark(2008){\AA}str{\"o}m and
  Wittenmark]{astrom2008adaptive}
{\AA}str{\"o}m, K.~J. and Wittenmark, B.
\newblock
  \emph{\href{https://portal.research.lu.se/en/publications/adaptive-control-2-rev-dover-ed/}{Adaptive
  Control}}.
\newblock Dover Publications, 2nd edition, 2008.

\bibitem[Atreya et~al.(2025)Atreya, Pertsch, Lee, Kim, Jain, Kuramshin,
  et~al.]{atreya2025roboarena}
Atreya, P., Pertsch, K., Lee, T., Kim, M.~J., Jain, A., Kuramshin, A., et~al.
\newblock \href{https://proceedings.mlr.press/v305/atreya25a.html}{{RoboArena}:
  Distributed real-world evaluation of generalist robot policies}.
\newblock In \emph{Proceedings of the 9th Conference on Robot Learning}, volume
  305 of \emph{Proceedings of Machine Learning Research}, pp.\  336--364, 2025.

\bibitem[Bahl et~al.(2023)Bahl, Mendonca, Chen, Jain, and Pathak]{bahl2023vrb}
Bahl, S., Mendonca, R., Chen, L., Jain, U., and Pathak, D.
\newblock
  \href{https://openaccess.thecvf.com/content/CVPR2023/html/Bahl_Affordances_From_Human_Videos_as_a_Versatile_Representation_for_Robotics_CVPR_2023_paper.html}{Affordances
  from human videos as a versatile representation for robotics}.
\newblock In \emph{Proceedings of the IEEE/CVF Conference on Computer Vision
  and Pattern Recognition}, pp.\  13778--13790, 2023.

\bibitem[Bardes et~al.(2024)Bardes, Garrido, Ponce, Chen, Rabbat, LeCun,
  Assran, and Ballas]{vjepa2024}
Bardes, A., Garrido, Q., Ponce, J., Chen, X., Rabbat, M., LeCun, Y., et~al.
\newblock \href{https://openreview.net/forum?id=QaCCuDfBk2}{Revisiting feature
  prediction for learning visual representations from video}.
\newblock \emph{Transactions on Machine Learning Research}, 2024.
\newblock Featured Certification.

\bibitem[Barez et~al.(2026)Barez, Wu, Batra, Dominici, Draye, Elazar,
  Fornasiere, Garc{\'i}a, Harrasse, Harris, Hooker, Lan, Li, Maiwald, Oozeer,
  Saphra, Shafran, Simhi, Trager, Upadhyay, Yao, Zhao, Cohen, Geva, Bengio,
  Biderman, and Sajjad]{barez2026understanding}
Barez, F., Wu, T.-Y., Batra, H., Dominici, G., Draye, F., Elazar, Y., et~al.
\newblock \href{https://arxiv.org/abs/2611.08438}{Understanding {AI} from the
  inside: The state of mechanistic interpretability for {AI} safety}.
\newblock \href{https://arxiv.org/abs/2611.08438}{arXiv:2611.08438}, 2026.

\bibitem[Bejerano et~al.(2026)Bejerano, Tondolo, Gupta, Cherian,
  et~al.]{radartwin2026}
Bejerano, E., Tondolo, F., Gupta, D., Cherian, A.~M., et~al.
\newblock \href{https://arxiv.org/abs/2606.28396}{{RadarTwin}: Scene-specific
  {mmWave} radar simulation and learning for mobile indoor perception}.
\newblock \href{https://arxiv.org/abs/2606.28396}{arXiv:2606.28396}, 2026.

\bibitem[Berkenkamp et~al.(2016)Berkenkamp, Schoellig, and
  Krause]{berkenkamp2016safequadrotors}
Berkenkamp, F., Schoellig, A.~P., and Krause, A.
\newblock \href{https://doi.org/10.1109/ICRA.2016.7487170}{Safe controller
  optimization for quadrotors with {Gaussian} processes}.
\newblock In \emph{IEEE International Conference on Robotics and Automation
  (ICRA)}, pp.\  491--496, 2016.

\bibitem[Black et~al.(2025)Black, Brown, Driess, et~al.]{black2024pi0}
Black, K., Brown, N., Driess, D., et~al.
\newblock \href{https://doi.org/10.15607/RSS.2025.XXI.010}{{$\pi_0$}: A
  vision-language-action flow model for general robot control}.
\newblock In \emph{Robotics: Science and Systems XXI}, 2025.

\bibitem[Bohg et~al.(2017)Bohg, Hausman, Sankaran, Brock, Kragic, Schaal, and
  Sukhatme]{bohg2017interactive}
Bohg, J., Hausman, K., Sankaran, B., Brock, O., Kragic, D., Schaal, S., et~al.
\newblock \href{https://doi.org/10.1109/TRO.2017.2721939}{Interactive
  perception: Leveraging action in perception and perception in action}.
\newblock \emph{IEEE Transactions on Robotics}, 33\penalty0 (6):\penalty0
  1273--1291, 2017.

\bibitem[Bongard et~al.(2006)Bongard, Zykov, and Lipson]{bongard2006resilient}
Bongard, J., Zykov, V., and Lipson, H.
\newblock \href{https://doi.org/10.1126/science.1133687}{Resilient machines
  through continuous self-modeling}.
\newblock \emph{Science}, 314\penalty0 (5802):\penalty0 1118--1121, 2006.

\bibitem[Bousmalis et~al.(2023)]{robocat2023}
Bousmalis, K. et~al.
\newblock \href{https://openreview.net/forum?id=vsCpILiWHu}{{RoboCat}: A
  self-improving generalist agent for robotic manipulation}.
\newblock \emph{Transactions on Machine Learning Research}, 2023.

\bibitem[Brohan et~al.(2023)Brohan, Brown, Carbajal, et~al.]{brohan2022rt1}
Brohan, A., Brown, N., Carbajal, J., et~al.
\newblock \href{https://doi.org/10.15607/RSS.2023.XIX.025}{{RT-1}: Robotics
  transformer for real-world control at scale}.
\newblock In \emph{Robotics: Science and Systems XIX}, 2023.

\bibitem[Cai et~al.(2024)Cai, Wang, Ma, Chen, and Zhou]{cai2024latm}
Cai, T., Wang, X., Ma, T., Chen, X., and Zhou, D.
\newblock
  \href{https://proceedings.iclr.cc/paper_files/paper/2024/hash/ed91353f700d113e5d848c7e04a858b0-Abstract-Conference.html}{Large
  language models as tool makers}.
\newblock In \emph{International Conference on Learning Representations}, 2024.

\bibitem[Calandra et~al.(2018)Calandra, Owens, Jayaraman, Lin, Yuan, Malik,
  Adelson, and Levine]{calandra2018regrasping}
Calandra, R., Owens, A., Jayaraman, D., Lin, J., Yuan, W., Malik, J., et~al.
\newblock \href{https://doi.org/10.1109/LRA.2018.2852779}{More than a feeling:
  Learning to grasp and regrasp using vision and touch}.
\newblock \emph{IEEE Robotics and Automation Letters}, 3\penalty0 (4):\penalty0
  3300--3307, 2018.

\bibitem[Cao et~al.(2026{\natexlab{a}})Cao, Tang, Zhang, et~al.]{law2026}
Cao, J., Tang, K., Zhang, B., et~al.
\newblock \href{https://arxiv.org/abs/2610.23334}{{LAW}: Unifying language,
  action, and world modeling for agentic physical intelligence}.
\newblock \href{https://arxiv.org/abs/2610.23334}{arXiv:2610.23334},
  2026{\natexlab{a}}.

\bibitem[Cao et~al.(2026{\natexlab{b}})Cao, Hong, Yang, Choi, Li, Wu, and
  Huang]{cao2026fact}
Cao, Z., Hong, Y., Yang, J., Choi, Y., Li, F.-F., Wu, J., et~al.
\newblock \href{https://arxiv.org/abs/2610.19155}{{FACT}: A multimodal
  force-action-track foundation model for human-to-robot dexterity}.
\newblock \href{https://arxiv.org/abs/2610.19155}{arXiv:2610.19155},
  2026{\natexlab{b}}.

\bibitem[Cao et~al.(2026{\natexlab{c}})Cao, Tian, Guan, Mu,
  et~al.]{tactilefusion2026}
Cao, Z., Tian, D., Guan, R., Mu, Y., et~al.
\newblock \href{https://arxiv.org/abs/2605.17336}{Tactile-based multimodal
  fusion in embodied intelligence: A survey of vision, language, and
  contact-driven paradigms}.
\newblock \href{https://arxiv.org/abs/2605.17336}{arXiv:2605.17336},
  2026{\natexlab{c}}.

\bibitem[Chai et~al.(2006)Chai, Prasov, and Qu]{chai2006multimodal}
Chai, J.~Y., Prasov, Z., and Qu, S.
\newblock \href{https://doi.org/10.1613/jair.1936}{Cognitive principles in
  robust multimodal interpretation}.
\newblock \emph{Journal of Artificial Intelligence Research}, 27:\penalty0
  55--83, 2006.

\bibitem[Cheang et~al.(2024)Cheang, Chen, Jing, Kong, et~al.]{liu2024gr2}
Cheang, C.-L., Chen, G., Jing, Y., Kong, T., et~al.
\newblock \href{https://arxiv.org/abs/2410.06158}{{GR-2}: A generative
  video-language-action model with web-scale knowledge for robot manipulation}.
\newblock \href{https://arxiv.org/abs/2410.06158}{arXiv:2410.06158}, 2024.

\bibitem[Chen et~al.(2026{\natexlab{a}})Chen, Song, Wang, Zhou, Gong, Fan,
  Zhou, E, Yan, Li, Yu, Huang, Wang, Chen, Zhou, and Li]{chen2026uniwam}
Chen, J., Song, W., Wang, J., Zhou, S., Gong, X., Fan, Z., et~al.
\newblock \href{https://arxiv.org/abs/2610.02054v1}{{UniWAM}: Unified
  world-action model}.
\newblock \href{https://arxiv.org/abs/2610.02054v1}{arXiv:2610.02054v1},
  2026{\natexlab{a}}.

\bibitem[Chen et~al.(2026{\natexlab{b}})Chen, Xie, Fu, Yu, Pacini, Bajamahal,
  Kim, Drake, Kim, Xue, Francis, Juette, Schaldenbrand, Seker, Wickramarachchi,
  Yoo, Wang, Murali, Sundaralingam, Sastry, Zhu, Fan, Huang, and
  Goldberg]{gap2026}
Chen, K., Xie, S., Fu, L., Yu, J., Pacini, W., Bajamahal, S., et~al.
\newblock \href{https://openreview.net/forum?id=C96z0RnFh8}{{GaP}: A
  graph-as-policy multi-agent self-learning harness for variational automation
  tasks}.
\newblock In \emph{10th Conference on Robot Learning}, 2026{\natexlab{b}}.

\bibitem[Chen et~al.(2026{\natexlab{c}})Chen, Yang, Tang, Huo,
  et~al.]{abotm2026}
Chen, R., Yang, Y., Tang, Z., Huo, D., et~al.
\newblock \href{https://arxiv.org/abs/2607.00678}{{ABot-M0.5}: Unified
  mobility-and-manipulation world action model}.
\newblock \href{https://arxiv.org/abs/2607.00678}{arXiv:2607.00678},
  2026{\natexlab{c}}.

\bibitem[Chen et~al.(2023)Chen, Zhang, Luo, Sun, and Fang]{chen2023tacchi}
Chen, Z., Zhang, S., Luo, S., Sun, F., and Fang, B.
\newblock \href{https://doi.org/10.1109/LRA.2023.3237042}{{Tacchi}: A pluggable
  and low computational cost elastomer deformation simulator for optical
  tactile sensors}.
\newblock \emph{IEEE Robotics and Automation Letters}, 8\penalty0 (3):\penalty0
  1239--1246, 2023.

\bibitem[Cheney et~al.(2018)Cheney, Bongard, SunSpiral, and
  Lipson]{cheney2018cooptimization}
Cheney, N., Bongard, J., SunSpiral, V., and Lipson, H.
\newblock \href{https://doi.org/10.1098/rsif.2017.0937}{Scalable
  co-optimization of morphology and control in embodied machines}.
\newblock \emph{Journal of the Royal Society Interface}, 15:\penalty0 20170937,
  2018.

\bibitem[Cheng et~al.(2026)Cheng, Chen, Yang, Wang, et~al.]{sniffysquad2024}
Cheng, Y., Chen, X., Yang, Y., Wang, H., et~al.
\newblock \href{https://doi.org/10.1145/3786599}{{SniffySquad}:
  Patchiness-aware gas source localization with multi-robot collaboration}.
\newblock \emph{ACM Transactions on Sensor Networks}, 22:\penalty0 1--27, 2026.
\newblock Article 8, issue 2.

\bibitem[Chi et~al.(2023)Chi, Feng, Du, Xu, Cousineau, Burchfiel, and
  Song]{chi2023diffusionpolicy}
Chi, C., Feng, S., Du, Y., Xu, Z., Cousineau, E., Burchfiel, B., et~al.
\newblock \href{https://doi.org/10.15607/RSS.2023.XIX.026}{Diffusion policy:
  Visuomotor policy learning via action diffusion}.
\newblock In \emph{Robotics: Science and Systems XIX}, 2023.

\bibitem[Chi et~al.(2026)Chi, Miao, Shi, Wu, et~al.]{agentgarten2026}
Chi, J., Miao, S., Shi, Z., Wu, K., et~al.
\newblock \href{https://arxiv.org/abs/2610.12374}{{AgentGarten}: Code worlds
  for evolving agents}.
\newblock \href{https://arxiv.org/abs/2610.12374}{arXiv:2610.12374}, 2026.

\bibitem[Choi et~al.(2026)Choi, Lee, Park, Kim, Krishna, Fox, and
  Yu]{vlaeval2026}
Choi, S., Lee, Y., Park, Y., Kim, C.~D., Krishna, R., Fox, D., et~al.
\newblock \href{https://arxiv.org/abs/2603.13966}{{vla-eval}: A unified
  evaluation harness for vision-language-action models}.
\newblock \href{https://arxiv.org/abs/2603.13966}{arXiv:2603.13966}, 2026.

\bibitem[Chua et~al.(2018)Chua, Calandra, McAllister, and Levine]{chua2018pets}
Chua, K., Calandra, R., McAllister, R., and Levine, S.
\newblock Deep reinforcement learning in a handful of trials using
  probabilistic dynamics models.
\newblock In \emph{Advances in Neural Information Processing Systems},
  volume~31, pp.\  4754--4765, 2018.

\bibitem[D{\'e}fossez et~al.(2024)D{\'e}fossez, Mazar{\'e}, Orsini,
  et~al.]{defossez2024moshi}
D{\'e}fossez, A., Mazar{\'e}, L., Orsini, M., et~al.
\newblock \href{https://arxiv.org/abs/2410.00037}{Moshi: A speech-text
  foundation model for real-time dialogue}.
\newblock \href{https://arxiv.org/abs/2410.00037}{arXiv:2410.00037}, 2024.

\bibitem[Deng et~al.(2021)Deng, Xu, Wu, Chen, and Jia]{deng20213daffordancenet}
Deng, S., Xu, X., Wu, C., Chen, K., and Jia, K.
\newblock
  \href{https://openaccess.thecvf.com/content/CVPR2021/html/Deng_3D_AffordanceNet_A_Benchmark_for_Visual_Object_Affordance_Understanding_CVPR_2021_paper.html}{{3D
  AffordanceNet}: A benchmark for visual object affordance understanding}.
\newblock In \emph{Proceedings of the IEEE/CVF Conference on Computer Vision
  and Pattern Recognition}, pp.\  1778--1787, 2021.

\bibitem[{Dexmal}(2026)]{dm052026}
{Dexmal}.
\newblock \href{https://github.com/dexmal/opendm}{{OpenDM} ({DM0.5}): An
  open-world foundation model for general-purpose embodied intelligence}.
\newblock GitHub repository, 2026.
\newblock URL \url{https://github.com/dexmal/opendm}.

\bibitem[Ding et~al.(2026)Ding, Mi, Huang, Wang, Zhang, Hao, Chen, Li, Zheng,
  Guo, Wang, Li, Wu, Liu, and Cao]{zetta2026}
Ding, X., Mi, L., Huang, M., Wang, Z., Zhang, C., Hao, Z., et~al.
\newblock \href{https://arxiv.org/abs/2608.16590}{{Zetta} $\zeta$: An efficient
  closed-loop embodied harness for self-evolving physical intelligence}.
\newblock \href{https://arxiv.org/abs/2608.16590}{arXiv:2608.16590}, 2026.

\bibitem[Dong et~al.(2026)Dong, Xia, Song, Yang, Liu, Wong, Li, Qin, Wang,
  Liang, Hao, Chen, Ouyang, Zhang, Xu, Yu, Dong, Sung, Chen, Li, Huang, Dayoub,
  Hoai, Liu, and Xu]{dong2026eva}
Dong, C., Xia, J., Song, W., Yang, L., Liu, J., Wong, K.~H., et~al.
\newblock \href{https://arxiv.org/abs/2611.39809}{Self-improving embodied
  agents: Making the leap from virtual to real worlds}.
\newblock \href{https://arxiv.org/abs/2611.39809}{arXiv:2611.39809}, 2026.

\bibitem[Dong et~al.(2017)Dong, Yuan, and Adelson]{dong2017gelsight}
Dong, S., Yuan, W., and Adelson, E.~H.
\newblock \href{https://doi.org/10.1109/IROS.2017.8202149}{Improved {GelSight}
  tactile sensor for measuring geometry and slip}.
\newblock In \emph{IEEE/RSJ International Conference on Intelligent Robots and
  Systems (IROS)}, pp.\  137--144, 2017.

\bibitem[Du \& Lin(2026)Du and Lin]{nestedvla2026}
Du, G. and Lin, W.
\newblock \href{https://arxiv.org/abs/2610.23271}{Nested{VLA}: Learning to
  consolidate and generate skills for vision-language-action models}.
\newblock \href{https://arxiv.org/abs/2610.23271}{arXiv:2610.23271}, 2026.

\bibitem[Du et~al.(2026)Du, Sun, Xu, Shah, Itkina, and
  Song]{du2026memoryanchors}
Du, M., Sun, Z., Xu, C., Shah, P., Itkina, M., and Song, S.
\newblock \href{https://openreview.net/forum?id=dSbtHPqFj9}{Memory anchors for
  continual robot learning}.
\newblock In \emph{10th Conference on Robot Learning}, 2026.

\bibitem[Duarte et~al.(2024)Duarte, Polito, Gastaldi, Neto, and
  Pastorelli]{eventcam2024}
Duarte, L., Polito, M., Gastaldi, L., Neto, P., and Pastorelli, S.
\newblock \href{https://doi.org/10.1007/978-3-031-64553-2_41}{Demonstration of
  real-time event camera to collaborative robot communication}.
\newblock In \emph{Advances in Italian Mechanism Science}, volume 163 of
  \emph{Mechanisms and Machine Science}, pp.\  351--358, 2024.

\bibitem[Dwork et~al.(2015)Dwork, Feldman, Hardt, Pitassi, Reingold, and
  Roth]{dwork2015adaptive}
Dwork, C., Feldman, V., Hardt, M., Pitassi, T., Reingold, O., and Roth, A.
\newblock Generalization in adaptive data analysis and holdout reuse.
\newblock In \emph{Advances in Neural Information Processing Systems},
  volume~28. Curran Associates, 2015.

\bibitem[Fang et~al.(2026{\natexlab{a}})Fang, Guo, Zhang, Du, Liang, and
  Bai]{fang2026roboscript}
Fang, H., Guo, Z., Zhang, Y., Du, M., Liang, D., and Bai, X.
\newblock \href{https://arxiv.org/abs/2611.12885}{World in-context learning for
  agentic robot manipulation}.
\newblock \href{https://arxiv.org/abs/2611.12885}{arXiv:2611.12885},
  2026{\natexlab{a}}.

\bibitem[Fang et~al.(2026{\natexlab{b}})Fang, Li, Tong, Liu, and
  Chalvatzaki]{find2026}
Fang, Y., Li, Z., Tong, H., Liu, P., and Chalvatzaki, G.
\newblock \href{https://arxiv.org/abs/2609.32069}{Find something you can't do:
  Agentic real-world reinforcement learning for self-improving {VLA} models}.
\newblock \href{https://arxiv.org/abs/2609.32069}{arXiv:2609.32069},
  2026{\natexlab{b}}.

\bibitem[Fernando et~al.(2024)Fernando, Banarse, Michalewski, Osindero, and
  Rockt\"{a}schel]{fernando2024promptbreeder}
Fernando, C., Banarse, D.~S., Michalewski, H., Osindero, S., and
  Rockt\"{a}schel, T.
\newblock
  \href{https://proceedings.mlr.press/v235/fernando24a.html}{{Promptbreeder}:
  Self-referential self-improvement via prompt evolution}.
\newblock In \emph{Proceedings of the 41st International Conference on Machine
  Learning}, volume 235 of \emph{Proceedings of Machine Learning Research},
  pp.\  13481--13544, 2024.

\bibitem[Finn et~al.(2017)Finn, Abbeel, and Levine]{finn2017maml}
Finn, C., Abbeel, P., and Levine, S.
\newblock Model-agnostic meta-learning for fast adaptation of deep networks.
\newblock In \emph{Proceedings of the 34th International Conference on Machine
  Learning}, volume~70 of \emph{Proceedings of Machine Learning Research}, pp.\
   1126--1135. PMLR, 2017.

\bibitem[Fisac et~al.(2019)Fisac, Akametalu, Zeilinger, Kaynama, Gillula, and
  Tomlin]{fisac2019learnsafety}
Fisac, J.~F., Akametalu, A.~K., Zeilinger, M.~N., Kaynama, S., Gillula, J., and
  Tomlin, C.~J.
\newblock \href{https://doi.org/10.1109/TAC.2018.2876389}{A general safety
  framework for learning-based control in uncertain robotic systems}.
\newblock \emph{IEEE Transactions on Automatic Control}, 64\penalty0
  (7):\penalty0 2737--2752, 2019.

\bibitem[Fu et~al.(2024)]{yao2024vita}
Fu, C. et~al.
\newblock \href{https://arxiv.org/abs/2408.05211}{{VITA}: Towards open-source
  interactive omni multimodal {LLM}}.
\newblock \href{https://arxiv.org/abs/2408.05211}{arXiv:2408.05211}, 2024.

\bibitem[Gao et~al.(2026{\natexlab{a}})Gao, Zhou, Zhu, et~al.]{hexashell2026}
Gao, H., Zhou, A., Zhu, J., et~al.
\newblock \href{https://arxiv.org/abs/2610.23479v1}{{HexaShell}: A thin harness
  for exploring the limits of {VLM} agents as robot coding agents}.
\newblock \href{https://arxiv.org/abs/2610.23479v1}{arXiv:2610.23479v1},
  2026{\natexlab{a}}.

\bibitem[Gao et~al.(2026{\natexlab{b}})Gao, Geng, Hua, Hu,
  et~al.]{gao2025selfevolving}
Gao, H.-a., Geng, J., Hua, W., Hu, M., et~al.
\newblock \href{https://openreview.net/forum?id=CTr3bovS5F}{A survey of
  self-evolving agents: What, when, how, and where to evolve on the path to
  artificial super intelligence}.
\newblock \emph{Transactions on Machine Learning Research}, 2026{\natexlab{b}}.

\bibitem[{Gemini Robotics Team}(2025)]{geminirobotics2025}
{Gemini Robotics Team}.
\newblock \href{https://arxiv.org/abs/2503.20020}{Gemini robotics: Bringing
  {AI} into the physical world}.
\newblock \href{https://arxiv.org/abs/2503.20020}{arXiv:2503.20020}, 2025.

\bibitem[Ghasemipour et~al.(2025)Ghasemipour, Wahid, Tompson, Sanketi, and
  Mordatch]{ghasemipour2025}
Ghasemipour, S. K.~S., Wahid, A., Tompson, J., Sanketi, P., and Mordatch, I.
\newblock \href{https://doi.org/10.52202/085713-3762}{Self-improving embodied
  foundation models}.
\newblock In \emph{Advances in Neural Information Processing Systems},
  volume~38, pp.\  124887--124922, 2025.

\bibitem[Ghosh et~al.(2024)Ghosh, Walke, Pertsch, Black, et~al.]{octo2024}
Ghosh, D., Walke, H.~R., Pertsch, K., Black, K., et~al.
\newblock \href{https://doi.org/10.15607/RSS.2024.XX.090}{{Octo}: An
  open-source generalist robot policy}.
\newblock In \emph{Robotics: Science and Systems}, 2024.

\bibitem[Gibson(1979)]{gibson1979ecological}
Gibson, J.~J.
\newblock \emph{The Ecological Approach to Visual Perception}.
\newblock Houghton Mifflin, 1979.

\bibitem[{GigaBrain Team}(2026)]{gigabrain2026}
{GigaBrain Team}.
\newblock \href{https://arxiv.org/abs/2602.12099}{{GigaBrain-0.5M}*: A {VLA}
  that learns from world model-based reinforcement learning}.
\newblock \href{https://arxiv.org/abs/2602.12099}{arXiv:2602.12099}, 2026.

\bibitem[{Grid Robotics} et~al.(2026){Grid Robotics}, Lan, Li, Li, Lyu, Lu, Qi,
  Wang, Wang, Yang, Yang, Yang, and Yu]{grid2026envisioning}
{Grid Robotics}, Lan, Q., Li, D., Li, S., Lyu, Y., Lu, S., et~al.
\newblock \href{https://arxiv.org/abs/2611.18359}{Envisioning agentic robotics:
  A new era of robotic systems}.
\newblock \href{https://arxiv.org/abs/2611.18359}{arXiv:2611.18359}, 2026.

\bibitem[Grover et~al.(2026)Grover, Ranjan, Mao, Dong, et~al.]{edgesurvey2026}
Grover, U., Ranjan, R., Mao, M., Dong, T.~T., et~al.
\newblock \href{https://arxiv.org/abs/2603.16952}{Embodied foundation models at
  the edge: A survey of deployment constraints and mitigation strategies}.
\newblock \href{https://arxiv.org/abs/2603.16952}{arXiv:2603.16952}, 2026.

\bibitem[Gu et~al.(2025)Gu, Ju, Sun, Gilitschenski, Nishimura, Itkina, and
  Shkurti]{gu2025safe}
Gu, Q., Ju, Y., Sun, S., Gilitschenski, I., Nishimura, H., Itkina, M., et~al.
\newblock \href{https://doi.org/10.52202/085713-1337}{{SAFE}: Multitask failure
  detection for vision-language-action models}.
\newblock In \emph{Advances in Neural Information Processing Systems},
  volume~38, pp.\  40041--40076, 2025.

\bibitem[Guo et~al.(2026{\natexlab{a}})Guo, Jiao, Liu,
  et~al.]{guo2026memoryevolution}
Guo, M., Jiao, Q., Liu, X., et~al.
\newblock \href{https://arxiv.org/abs/2610.19366}{Seeing, maintaining, and
  learning: The evolution of multimodal agent memory}.
\newblock \href{https://arxiv.org/abs/2610.19366}{arXiv:2610.19366},
  2026{\natexlab{a}}.

\bibitem[Guo et~al.(2026{\natexlab{b}})Guo, Shi, Chen, and Finn]{ctrlworld2025}
Guo, Y., Shi, L.~X., Chen, J., and Finn, C.
\newblock \href{https://openreview.net/forum?id=748bHL2BAv}{{Ctrl-World}: A
  controllable generative world model for robot manipulation}.
\newblock In \emph{International Conference on Learning Representations},
  2026{\natexlab{b}}.

\bibitem[Guo et~al.(2026{\natexlab{c}})]{vpp22026}
Guo, Y. et~al.
\newblock \href{https://arxiv.org/abs/2610.10270}{Video prediction policy 2:
  Predict better, act better}.
\newblock \href{https://arxiv.org/abs/2610.10270}{arXiv:2610.10270},
  2026{\natexlab{c}}.

\bibitem[Ha et~al.(2021)Ha, Xu, Tan, Levine, and Tan]{ha2021minimalhuman}
Ha, S., Xu, P., Tan, Z., Levine, S., and Tan, J.
\newblock Learning to walk in the real world with minimal human effort.
\newblock In \emph{Proceedings of the 2020 Conference on Robot Learning},
  volume 155 of \emph{Proceedings of Machine Learning Research}, pp.\
  1110--1120, 2021.

\bibitem[Hadfield-Menell et~al.(2017)Hadfield-Menell, Dragan, Abbeel, and
  Russell]{hadfieldmenell2017offswitch}
Hadfield-Menell, D., Dragan, A., Abbeel, P., and Russell, S.
\newblock \href{https://doi.org/10.24963/ijcai.2017/32}{The off-switch game}.
\newblock In \emph{Proceedings of the Twenty-Sixth International Joint
  Conference on Artificial Intelligence}, pp.\  220--227, 2017.

\bibitem[Hafner et~al.(2025)Hafner, Pasukonis, Ba, and
  Lillicrap]{hafner2023dreamerv3}
Hafner, D., Pasukonis, J., Ba, J., and Lillicrap, T.
\newblock \href{https://doi.org/10.1038/s41586-025-08744-2}{Mastering diverse
  control tasks through world models}.
\newblock \emph{Nature}, 640:\penalty0 647--653, 2025.

\bibitem[H{\"a}on et~al.(2025)H{\"a}on, Stocking, Chuang, and
  Tomlin]{haon2025steering}
H{\"a}on, B., Stocking, K.~C., Chuang, I., and Tomlin, C.
\newblock \href{https://proceedings.mlr.press/v305/haon25a.html}{Mechanistic
  interpretability for steering vision-language-action models}.
\newblock In \emph{Proceedings of the 9th Conference on Robot Learning}, volume
  305 of \emph{Proceedings of Machine Learning Research}, pp.\  2743--2762,
  2025.

\bibitem[Hatori et~al.(2018)Hatori, Kikuchi, Kobayashi, Takahashi, Tsuboi,
  Unno, Ko, and Tan]{hatori2018spokenpicking}
Hatori, J., Kikuchi, Y., Kobayashi, S., Takahashi, K., Tsuboi, Y., Unno, Y.,
  et~al.
\newblock \href{https://doi.org/10.1109/ICRA.2018.8460699}{Interactively
  picking real-world objects with unconstrained spoken language instructions}.
\newblock In \emph{IEEE International Conference on Robotics and Automation
  (ICRA)}, pp.\  3774--3781, 2018.

\bibitem[He et~al.(2026)He, Dou, Aloimonos, Malik, Sharma, and
  Liu]{he2026playpolicy}
He, B., Dou, Y., Aloimonos, Y., Malik, J., Sharma, A., and Liu, R.
\newblock \href{https://arxiv.org/abs/2610.22340}{{PlayPolicy}: Dexterity from
  supervised play}.
\newblock \href{https://arxiv.org/abs/2610.22340}{arXiv:2610.22340}, 2026.

\bibitem[Henderson et~al.(2018)Henderson, Islam, Bachman, Pineau, Precup, and
  Meger]{henderson2018matters}
Henderson, P., Islam, R., Bachman, P., Pineau, J., Precup, D., and Meger, D.
\newblock \href{https://doi.org/10.1609/aaai.v32i1.11694}{Deep reinforcement
  learning that matters}.
\newblock In \emph{Proceedings of the AAAI Conference on Artificial
  Intelligence}, volume~32, pp.\  3207--3214, 2018.

\bibitem[Hochberg et~al.(2012)Hochberg, Bacher, Jarosiewicz, Masse, Simeral,
  Vogel, Haddadin, Liu, Cash, van~der Smagt, and Donoghue]{hochberg2012reach}
Hochberg, L.~R., Bacher, D., Jarosiewicz, B., Masse, N.~Y., Simeral, J.~D.,
  Vogel, J., et~al.
\newblock \href{https://doi.org/10.1038/nature11076}{Reach and grasp by people
  with tetraplegia using a neurally controlled robotic arm}.
\newblock \emph{Nature}, 485\penalty0 (7398):\penalty0 372--375, 2012.

\bibitem[Hoque et~al.(2023)Hoque, Chen, Sharma, Dharmarajan, Thananjeyan,
  Abbeel, and Goldberg]{hoque2023fleetdagger}
Hoque, R., Chen, L.~Y., Sharma, S., Dharmarajan, K., Thananjeyan, B., Abbeel,
  P., et~al.
\newblock {Fleet-DAgger}: Interactive robot fleet learning with scalable human
  supervision.
\newblock In \emph{Proceedings of the 6th Conference on Robot Learning}, volume
  205 of \emph{Proceedings of Machine Learning Research}, pp.\  368--380. PMLR,
  2023.

\bibitem[Hu et~al.(2026{\natexlab{a}})]{etm2026}
Hu, K. et~al.
\newblock \href{https://arxiv.org/abs/2610.12369}{{Embodied Turing Machines}:
  Stateful code for robot recursive self-improvement}.
\newblock \href{https://arxiv.org/abs/2610.12369}{arXiv:2610.12369},
  2026{\natexlab{a}}.

\bibitem[Hu et~al.(2026{\natexlab{b}})Hu, Cui, Lu, et~al.]{echo2026}
Hu, Y., Cui, J., Lu, J., et~al.
\newblock \href{https://arxiv.org/abs/2605.10993}{{ECHO}: Continuous
  hierarchical memory for vision-language-action models}.
\newblock \href{https://arxiv.org/abs/2605.10993}{arXiv:2605.10993},
  2026{\natexlab{b}}.

\bibitem[Hu et~al.(2026{\natexlab{c}})Hu, Wu, Enock, Li, Kadakia, Erickson, and
  Kumar]{hu2026rac}
Hu, Z., Wu, R., Enock, N., Li, J., Kadakia, R., Erickson, Z., et~al.
\newblock \href{https://doi.org/10.1109/TRO.2026.3706552}{{RaC}: Robot learning
  for long-horizon tasks by scaling recovery and correction}.
\newblock \emph{{IEEE} Transactions on Robotics}, 42:\penalty0 2843--2860,
  2026{\natexlab{c}}.

\bibitem[Huang et~al.(2026{\natexlab{a}})Huang, Zhao, Li, Zhang, Wei, Li, Yang,
  Zhou, Chen, and Li]{eaa2026}
Huang, H., Zhao, P., Li, Z., Zhang, Y., Wei, Y., Li, W., et~al.
\newblock \href{https://arxiv.org/abs/2610.00854}{Are frontier {VLM} agents
  ready to be robot generalists? {An} empirical study with the embodied agent
  arena}.
\newblock \href{https://arxiv.org/abs/2610.00854}{arXiv:2610.00854},
  2026{\natexlab{a}}.

\bibitem[Huang et~al.(2026{\natexlab{b}})Huang, Zhang, Chen, Li, Wang, Lyu, Ye,
  Hong, Wang, Su, Xiong, Wu, Xie, Manderson, Ermon, Abbeel, Torralba, Song, Ye,
  and Du]{rax2026}
Huang, R., Zhang, X., Chen, H., Li, Y., Wang, Y.-J., Lyu, B., et~al.
\newblock \href{https://arxiv.org/abs/2610.22496}{Scaling online exploration
  for robot agents}.
\newblock \href{https://arxiv.org/abs/2610.22496}{arXiv:2610.22496},
  2026{\natexlab{b}}.

\bibitem[Huang et~al.(2023)Huang, Wang, Zhang, Li, Wu, and
  Li]{huang2023voxposer}
Huang, W., Wang, C., Zhang, R., Li, Y., Wu, J., and Li, F.-F.
\newblock \href{https://proceedings.mlr.press/v229/huang23b.html}{{VoxPoser}:
  Composable {3D} value maps for robotic manipulation with language models}.
\newblock In \emph{Proceedings of the 7th Conference on Robot Learning}, volume
  229 of \emph{Proceedings of Machine Learning Research}, pp.\  540--562, 2023.

\bibitem[Huang et~al.(2025)Huang, Wang, Li, Zhang, and Li]{huang2024rekep}
Huang, W., Wang, C., Li, Y., Zhang, R., and Li, F.-F.
\newblock \href{https://proceedings.mlr.press/v270/huang25g.html}{{ReKep}:
  Spatio-temporal reasoning of relational keypoint constraints for robotic
  manipulation}.
\newblock In \emph{Proceedings of the 8th Conference on Robot Learning}, volume
  270 of \emph{Proceedings of Machine Learning Research}, pp.\  4573--4602,
  2025.

\bibitem[Huang et~al.(2026{\natexlab{c}})Huang, Hua, Zhou, Sural, and
  Rajkumar]{rtvla2026}
Huang, X., Hua, Z., Zhou, H., Sural, S., and Rajkumar, R.
\newblock \href{https://arxiv.org/abs/2606.14010}{{RT-VLA}: Real-time
  vision-language-action models via knowledge distillation}.
\newblock \href{https://arxiv.org/abs/2606.14010}{arXiv:2606.14010},
  2026{\natexlab{c}}.

\bibitem[Huang et~al.(2026{\natexlab{d}})Huang, Zhang, Liu, Song, Tang, and
  Ma]{ticvla2026}
Huang, Z., Zhang, Y., Liu, J., Song, R., Tang, C., and Ma, J.
\newblock \href{https://proceedings.mlr.press/v306/huang26cd.html}{{TIC}-{VLA}:
  A think-in-control vision-language-action model for robot navigation in
  dynamic environments}.
\newblock In \emph{Proceedings of the 43rd International Conference on Machine
  Learning}, volume 306 of \emph{Proceedings of Machine Learning Research},
  pp.\  48344--48367, 2026{\natexlab{d}}.

\bibitem[Ichter et~al.(2023)Ichter, Brohan, Chebotar, et~al.]{ahn2022saycan}
Ichter, B., Brohan, A., Chebotar, Y., et~al.
\newblock \href{https://proceedings.mlr.press/v205/ichter23a.html}{Do as {I}
  can, not as {I} say: Grounding language in robotic affordances}.
\newblock In \emph{Proceedings of the 6th Conference on Robot Learning}, volume
  205 of \emph{Proceedings of Machine Learning Research}, pp.\  287--318, 2023.

\bibitem[Jang et~al.(2022)Jang, Irpan, Khansari, Kappler, Ebert, Lynch, Levine,
  and Finn]{jang2022bcz}
Jang, E., Irpan, A., Khansari, M., Kappler, D., Ebert, F., Lynch, C., et~al.
\newblock \href{https://proceedings.mlr.press/v164/jang22a.html}{{BC-Z}:
  Zero-shot task generalization with robotic imitation learning}.
\newblock In \emph{Proceedings of the 5th Conference on Robot Learning}, volume
  164 of \emph{Proceedings of Machine Learning Research}, pp.\  991--1002,
  2022.

\bibitem[Jedlicki et~al.(2026)Jedlicki, Sethi, and Yang]{jedlicki2026robomme}
Jedlicki, J.~B., Sethi, A., and Yang, H.
\newblock \href{https://arxiv.org/abs/2610.17350}{Can a frontier {VLM} serve as
  a robot policy for memory-dependent manipulation tasks?}
\newblock \href{https://arxiv.org/abs/2610.17350}{arXiv:2610.17350}, 2026.

\bibitem[Jeong et~al.(2026)Jeong, Swamy, and Bajcsy]{jeong2026vlasteer}
Jeong, H.~J., Swamy, G., and Bajcsy, A.
\newblock \href{https://openreview.net/forum?id=z47bcul4Zk}{Learning what to
  say to your {VLA}: Mostly harmless vision language action model steering}.
\newblock In \emph{10th Conference on Robot Learning}, 2026.

\bibitem[Ji et~al.(2026)Ji, Wang, Qian, Yu, Tian, Fei, Gong, and Qiu]{hime2025}
Ji, L., Wang, S., Qian, P., Yu, X., Tian, Y., Fei, Z., et~al.
\newblock \href{https://proceedings.mlr.press/v306/ji26k.html}{{HiMe}:
  Hierarchical embodied memory for long-horizon vision-language-action
  control}.
\newblock In \emph{Proceedings of the 43rd International Conference on Machine
  Learning}, volume 306 of \emph{Proceedings of Machine Learning Research},
  pp.\  51611--51631, 2026.

\bibitem[Jiang et~al.(2026)Jiang, Clemons, Sankaralingam, and
  Kozyrakis]{howfastvla2026}
Jiang, W., Clemons, J., Sankaralingam, K., and Kozyrakis, C.
\newblock \href{https://arxiv.org/abs/2602.18397}{How fast can {I} run my
  {VLA}? {Demystifying} {VLA} inference performance with {VLA-Perf}}.
\newblock \href{https://arxiv.org/abs/2602.18397}{arXiv:2602.18397}, 2026.

\bibitem[Johannink et~al.(2019)Johannink, Bahl, Nair, Luo, Kumar, Loskyll,
  Aparicio~Ojea, Solowjow, and Levine]{johannink2019residual}
Johannink, T., Bahl, S., Nair, A., Luo, J., Kumar, A., Loskyll, M., et~al.
\newblock \href{https://doi.org/10.1109/ICRA.2019.8794127}{Residual
  reinforcement learning for robot control}.
\newblock In \emph{IEEE International Conference on Robotics and Automation},
  pp.\  6023--6029, 2019.

\bibitem[Julian et~al.(2021)Julian, Swanson, Sukhatme, Levine, Finn, and
  Hausman]{julian2021neverstop}
Julian, R., Swanson, B., Sukhatme, G., Levine, S., Finn, C., and Hausman, K.
\newblock Never stop learning: The effectiveness of fine-tuning in robotic
  reinforcement learning.
\newblock In \emph{Proceedings of the 2020 Conference on Robot Learning},
  volume 155 of \emph{Proceedings of Machine Learning Research}, pp.\
  2120--2136. PMLR, 2021.

\bibitem[Kalashnikov et~al.(2018)Kalashnikov, Irpan, Pastor,
  et~al.]{kalashnikov2018qtopt}
Kalashnikov, D., Irpan, A., Pastor, P., et~al.
\newblock \href{https://proceedings.mlr.press/v87/kalashnikov18a.html}{Scalable
  deep reinforcement learning for vision-based robotic manipulation}.
\newblock In \emph{Proceedings of the 2nd Conference on Robot Learning},
  volume~87 of \emph{Proceedings of Machine Learning Research}, pp.\  651--673,
  2018.

\bibitem[Karaman \& Frazzoli(2011)Karaman and Frazzoli]{karaman2011rrtstar}
Karaman, S. and Frazzoli, E.
\newblock \href{https://doi.org/10.1177/0278364911406761}{Sampling-based
  algorithms for optimal motion planning}.
\newblock \emph{The International Journal of Robotics Research}, 30\penalty0
  (7):\penalty0 846--894, 2011.

\bibitem[Kareer et~al.(2025)Kareer, Patel, Punamiya, Mathur, Cheng, Wang,
  Hoffman, and Xu]{kareer2025egomimic}
Kareer, S., Patel, D., Punamiya, R., Mathur, P., Cheng, S., Wang, C., et~al.
\newblock \href{https://doi.org/10.1109/ICRA55743.2025.11127989}{{EgoMimic}:
  Scaling imitation learning via egocentric video}.
\newblock In \emph{IEEE International Conference on Robotics and Automation},
  pp.\  13226--13233, 2025.

\bibitem[Khazatsky et~al.(2024)Khazatsky, Pertsch, Nair,
  et~al.]{khazatsky2024droid}
Khazatsky, A., Pertsch, K., Nair, S., et~al.
\newblock \href{https://doi.org/10.15607/RSS.2024.XX.120}{{DROID}: A
  large-scale in-the-wild robot manipulation dataset}.
\newblock In \emph{Robotics: Science and Systems XX}, 2024.

\bibitem[Kim et~al.(2026)Kim, Park, Lee, Kim, et~al.]{safelonghorizon2026}
Kim, D., Park, D., Lee, S., Kim, J., et~al.
\newblock \href{https://arxiv.org/abs/2606.05660}{Safe embodied {AI} for
  long-horizon tasks: A cross-layer analysis of robotic manipulation}.
\newblock \href{https://arxiv.org/abs/2606.05660}{arXiv:2606.05660}, 2026.

\bibitem[Kim et~al.(2025)Kim, Pertsch, Karamcheti, et~al.]{kim2024openvla}
Kim, M.~J., Pertsch, K., Karamcheti, S., et~al.
\newblock \href{https://proceedings.mlr.press/v270/kim25c.html}{{OpenVLA}: An
  open-source vision-language-action model}.
\newblock In \emph{Proceedings of the 8th Conference on Robot Learning}, volume
  270 of \emph{Proceedings of Machine Learning Research}, pp.\  2679--2713,
  2025.

\bibitem[Kirkpatrick et~al.(2017)Kirkpatrick, Pascanu, Rabinowitz,
  et~al.]{kirkpatrick2017ewc}
Kirkpatrick, J., Pascanu, R., Rabinowitz, N., et~al.
\newblock \href{https://doi.org/10.1073/pnas.1611835114}{Overcoming
  catastrophic forgetting in neural networks}.
\newblock \emph{Proceedings of the National Academy of Sciences}, 114\penalty0
  (13):\penalty0 3521--3526, 2017.

\bibitem[Kishore et~al.(2016)Kishore, Muncunill, Bourdin, Or-Berkers, Friedman,
  and Slater]{kishore2016beaming}
Kishore, S., Muncunill, X.~N., Bourdin, P., Or-Berkers, K., Friedman, D., and
  Slater, M.
\newblock \href{https://doi.org/10.3389/frobt.2016.00065}{Multi-destination
  beaming: Apparently being in three places at once through robotic and virtual
  embodiment}.
\newblock \emph{Frontiers in Robotics and AI}, 3:\penalty0 65, 2016.

\bibitem[Kress-Gazit et~al.(2024)Kress-Gazit, Hashimoto, Kuppuswamy, Shah,
  Horgan, Richardson, Feng, and Burchfiel]{kressgazit2024evaluation}
Kress-Gazit, H., Hashimoto, K., Kuppuswamy, N., Shah, P., Horgan, P.,
  Richardson, G., et~al.
\newblock \href{https://arxiv.org/abs/2409.09491}{Robot learning as an
  empirical science: Best practices for policy evaluation}.
\newblock \href{https://arxiv.org/abs/2409.09491}{arXiv:2409.09491}, 2024.

\bibitem[Kriegel et~al.(2011)Kriegel, Aylett, Cuba, Vala, and
  Paiva]{kriegel2011cmion}
Kriegel, M., Aylett, R., Cuba, P., Vala, M., and Paiva, A.
\newblock \href{https://doi.org/10.1007/978-3-642-23974-8_31}{Robots meet
  {IVAs}: A mind-body interface for migrating artificial intelligent agents}.
\newblock In \emph{Intelligent Virtual Agents}, volume 6895 of \emph{Lecture
  Notes in Computer Science}, pp.\  282--295. Springer, 2011.

\bibitem[Laroche et~al.(2019)Laroche, Trichelair, and {Tachet des
  Combes}]{laroche2019spi}
Laroche, R., Trichelair, P., and {Tachet des Combes}, R.
\newblock \href{https://proceedings.mlr.press/v97/laroche19a.html}{Safe policy
  improvement with baseline bootstrapping}.
\newblock In \emph{Proceedings of the 36th International Conference on Machine
  Learning}, volume~97 of \emph{Proceedings of Machine Learning Research}, pp.\
   3652--3661, 2019.

\bibitem[Lei et~al.(2026)Lei, Song, Zhang, Pei, Chen, Yan, Zhao, Ding, Zhang,
  Huang, Wang, Wang, and Li]{robomemarena2025}
Lei, H., Song, W., Zhang, H., Pei, J., Chen, J., Yan, H., et~al.
\newblock \href{https://arxiv.org/abs/2605.10921}{{RoboMemArena}: A
  comprehensive and challenging robotic memory benchmark}.
\newblock \href{https://arxiv.org/abs/2605.10921}{arXiv:2605.10921}, 2026.

\bibitem[Lepert et~al.(2025)Lepert, Doshi, and Bohg]{lepert2025shadow}
Lepert, M., Doshi, R., and Bohg, J.
\newblock {SHADOW}: Leveraging segmentation masks for cross-embodiment policy
  transfer.
\newblock In \emph{Proceedings of the 8th Conference on Robot Learning}, volume
  270 of \emph{Proceedings of Machine Learning Research}, pp.\  3536--3550.
  PMLR, 2025.

\bibitem[Levine et~al.(2016)Levine, Finn, Darrell, and
  Abbeel]{levine2016visuomotor}
Levine, S., Finn, C., Darrell, T., and Abbeel, P.
\newblock End-to-end training of deep visuomotor policies.
\newblock \emph{Journal of Machine Learning Research}, 17\penalty0
  (39):\penalty0 1--40, 2016.

\bibitem[Li et~al.(2026{\natexlab{a}})Li, Gu, Deng, Chen, and
  Sun]{deformsmith2026}
Li, C., Gu, J., Deng, Z., Chen, J., and Sun, L.
\newblock \href{https://arxiv.org/abs/2609.18620}{{DeformSmith}: Physics
  harness-guided hierarchical generation of deformable assets for robot
  manipulation}.
\newblock \href{https://arxiv.org/abs/2609.18620}{arXiv:2609.18620},
  2026{\natexlab{a}}.

\bibitem[Li et~al.(2025)Li, Ding, Suo, Wang, et~al.]{vlarft2025}
Li, H., Ding, P., Suo, R., Wang, Y., et~al.
\newblock \href{https://arxiv.org/abs/2510.00406}{{VLA-RFT}:
  Vision-language-action reinforcement fine-tuning with verified rewards in
  world simulators}.
\newblock \href{https://arxiv.org/abs/2510.00406}{arXiv:2510.00406}, 2025.

\bibitem[Li et~al.(2026{\natexlab{b}})Li, Hou, Zhu, et~al.]{rynnbrain2026}
Li, K., Hou, B., Zhu, M., et~al.
\newblock \href{https://arxiv.org/abs/2607.17977}{{RynnBrain 1.1}: Towards more
  capable and generalizable embodied foundation model}.
\newblock \href{https://arxiv.org/abs/2607.17977}{arXiv:2607.17977},
  2026{\natexlab{b}}.

\bibitem[Li et~al.(2026{\natexlab{c}})Li, Yao, Yang, Qu, et~al.]{wallwm2026}
Li, S., Yao, V., Yang, C., Qu, T., et~al.
\newblock \href{https://arxiv.org/abs/2606.01955}{{WALL-WM}: Carving world
  action modeling at the event joints}.
\newblock \href{https://arxiv.org/abs/2606.01955}{arXiv:2606.01955},
  2026{\natexlab{c}}.

\bibitem[Li et~al.(2026{\natexlab{d}})Li, Chi, Zheng, Liu, Wang, Gao, Jiang,
  Hong, Xiao, Yang, and Na]{embodiedevo2026}
Li, W., Chi, Y., Zheng, Y., Liu, C., Wang, X., Gao, M., et~al.
\newblock \href{https://arxiv.org/abs/2610.18867}{{EmbodiedEvo}: Self-evolving
  coding agent for physical intelligence}.
\newblock \href{https://arxiv.org/abs/2610.18867}{arXiv:2610.18867},
  2026{\natexlab{d}}.

\bibitem[Li et~al.(2026{\natexlab{e}})Li, Yu, Zhang, Niu, Qi,
  et~al.]{physrsie2026}
Li, Z., Yu, J., Zhang, J., Niu, L., Qi, Z., et~al.
\newblock \href{https://arxiv.org/abs/2610.26848}{Where is physical {RSI}
  capability from? {An} observational scaling law of {LLM}-as-policy}.
\newblock \href{https://arxiv.org/abs/2610.26848}{arXiv:2610.26848},
  2026{\natexlab{e}}.

\bibitem[Li et~al.(2026{\natexlab{f}})Li, Zhang, Huang, Zhou, Li, Wang, Chang,
  Wei, Zhang, Chen, Zhou, Li, and Cheng]{racap2026}
Li, Z., Zhang, Y., Huang, H., Zhou, B., Li, W., Wang, C., et~al.
\newblock \href{https://arxiv.org/abs/2609.29394}{{RACaP}: Agentic reasoning,
  acting, and coding as policies for evolvable robot learning}.
\newblock \href{https://arxiv.org/abs/2609.29394}{arXiv:2609.29394},
  2026{\natexlab{f}}.

\bibitem[Liang et~al.(2023)Liang, Huang, Xia, Xu, Hausman, Ichter, Florence,
  and Zeng]{liang2023cap}
Liang, J., Huang, W., Xia, F., Xu, P., Hausman, K., Ichter, B., et~al.
\newblock \href{https://doi.org/10.1109/ICRA48891.2023.10160591}{Code as
  policies: Language model programs for embodied control}.
\newblock In \emph{IEEE International Conference on Robotics and Automation},
  pp.\  9493--9500, 2023.

\bibitem[Liang et~al.(2026{\natexlab{a}})Liang, Chen, Yu, Shen, Zhang, Dong,
  and Wu]{liang2026a3d}
Liang, J., Chen, Y., Yu, Q., Shen, Y., Zhang, H., Dong, H., et~al.
\newblock \href{https://doi.org/10.1609/aaai.v40i22.38907}{{A3D}: Adaptive
  affordance assembly with dual-arm manipulation}.
\newblock \emph{Proceedings of the AAAI Conference on Artificial Intelligence},
  40\penalty0 (22):\penalty0 18425--18433, 2026{\natexlab{a}}.

\bibitem[Liang et~al.(2026{\natexlab{b}})Liang, Zhong, Pan, Zhou, Liu, Li, Li,
  Chen, Zhang, and Zhang]{emembench2026}
Liang, L., Zhong, X., Pan, M., Zhou, X., Liu, X., Li, Q., et~al.
\newblock \href{https://arxiv.org/abs/2609.28236}{{EmbodiedMemory-Bench}:
  Benchmarking embodied memory for long-horizon embodied tasks}.
\newblock \href{https://arxiv.org/abs/2609.28236}{arXiv:2609.28236},
  2026{\natexlab{b}}.

\bibitem[Liao et~al.(2026{\natexlab{a}})Liao, Cui, Desingh, and
  Deshwal]{liao2026factorevaluation}
Liao, A., Cui, H., Desingh, K., and Deshwal, A.
\newblock \href{https://arxiv.org/abs/2607.14439}{Active real-world
  factor-based evaluation for generalist robot policies}.
\newblock \href{https://arxiv.org/abs/2607.14439}{arXiv:2607.14439},
  2026{\natexlab{a}}.

\bibitem[Liao et~al.(2026{\natexlab{b}})Liao, Shao, Long, Zakka, Horowitz,
  Abbeel, and Sreenath]{liao2026supermimic}
Liao, Q., Shao, Y., Long, J., Zakka, K., Horowitz, R., Abbeel, P., et~al.
\newblock \href{https://arxiv.org/abs/2610.28480}{{SuperMimic}: Scaling
  humanoid whole-body control with one differentiable world model}.
\newblock In \emph{Conference on Robot Learning (CoRL)}, 2026{\natexlab{b}}.

\bibitem[{Liberai Team}(2026)]{liberai2026liber0}
{Liberai Team}.
\newblock \href{https://www.liberai.com/blog/liber0/}{Liber-0: Emergent
  zero-shot capabilities in multi-step manipulation from 2.2 million-hour human
  experience}, 2026.
\newblock URL \url{https://www.liberai.com/blog/liber0/}.

\bibitem[Liu et~al.(2023)Liu, Zhu, Gao, Feng, Liu, Zhu, and
  Stone]{liu2023libero}
Liu, B., Zhu, Y., Gao, C., Feng, Y., Liu, Q., Zhu, Y., et~al.
\newblock \href{https://doi.org/10.52202/075280-1939}{{LIBERO}: Benchmarking
  knowledge transfer for lifelong robot learning}.
\newblock In \emph{Advances in Neural Information Processing Systems Datasets
  and Benchmarks Track}, volume~36, pp.\  44776--44791, 2023.

\bibitem[Liu \& Shorinwa(2026)Liu and Shorinwa]{clap2026}
Liu, K. and Shorinwa, O.
\newblock \href{https://arxiv.org/abs/2608.27406}{{CLAP}: Cross-embodiment
  video world models are zero-shot physical simulators}.
\newblock \href{https://arxiv.org/abs/2608.27406}{arXiv:2608.27406}, 2026.

\bibitem[Liu et~al.(2025{\natexlab{a}})Liu, Guo, Warke, Chintala, Paxton,
  Shafiullah, and Pinto]{dynamem2024}
Liu, P., Guo, Z., Warke, M., Chintala, S., Paxton, C., Shafiullah, N. M.~M.,
  et~al.
\newblock \href{https://doi.org/10.1109/ICRA55743.2025.11127619}{{DynaMem}:
  Online dynamic spatio-semantic memory for open world mobile manipulation}.
\newblock In \emph{IEEE International Conference on Robotics and Automation
  (ICRA)}, pp.\  13346--13355, 2025{\natexlab{a}}.

\bibitem[Liu et~al.(2025{\natexlab{b}})Liu, Wu, Li, Tan, Chen, Wang, Xu, Su,
  and Zhu]{liu2024rdt}
Liu, S., Wu, L., Li, B., Tan, H., Chen, H., Wang, Z., et~al.
\newblock
  \href{https://proceedings.iclr.cc/paper_files/paper/2025/hash/49f80e4d2471ad4f2edf4f5f1ab62339-Abstract-Conference.html}{{RDT-1B}:
  A diffusion foundation model for bimanual manipulation}.
\newblock In \emph{International Conference on Learning Representations}, pp.\
  29982--30009, 2025{\natexlab{b}}.

\bibitem[Liu et~al.(2026{\natexlab{a}})Liu, Dong, Ye, Yuan, et~al.]{liu2026g05}
Liu, Y., Dong, Z., Ye, B., Yuan, T., et~al.
\newblock \href{https://arxiv.org/abs/2608.11739}{{G0.5}: One autoregressive
  stream for robot reasoning and action}.
\newblock \href{https://arxiv.org/abs/2608.11739}{arXiv:2608.11739},
  2026{\natexlab{a}}.

\bibitem[Liu et~al.(2026{\natexlab{b}})Liu, Wu, He, et~al.]{coevolve2026}
Liu, Z., Wu, H., He, J., et~al.
\newblock \href{https://arxiv.org/abs/2610.23288}{{CoEvolve}: Self-evolving
  code policies from skills to strategies for humanoid robots}.
\newblock \href{https://arxiv.org/abs/2610.23288}{arXiv:2610.23288},
  2026{\natexlab{b}}.

\bibitem[Long et~al.(2025)Long, Zhao, Zhang, Zhang, et~al.]{long2025simulators}
Long, X., Zhao, Q., Zhang, K., Zhang, Z., et~al.
\newblock \href{https://arxiv.org/abs/2507.00917}{A survey: Learning embodied
  intelligence from physical simulators and world models}.
\newblock \href{https://arxiv.org/abs/2507.00917}{arXiv:2507.00917}, 2025.

\bibitem[Lopez-Paz \& Ranzato(2017)Lopez-Paz and Ranzato]{lopezpaz2017gem}
Lopez-Paz, D. and Ranzato, M.
\newblock Gradient episodic memory for continual learning.
\newblock In \emph{Advances in Neural Information Processing Systems},
  volume~30, pp.\  6467--6476, 2017.

\bibitem[Luo et~al.(2022)Luo, Zhai, Zhang, Cao, and Tao]{luo2022agd20k}
Luo, H., Zhai, W., Zhang, J., Cao, Y., and Tao, D.
\newblock
  \href{https://openaccess.thecvf.com/content/CVPR2022/html/Luo_Learning_Affordance_Grounding_From_Exocentric_Images_CVPR_2022_paper.html}{Learning
  affordance grounding from exocentric images}.
\newblock In \emph{Proceedings of the IEEE/CVF Conference on Computer Vision
  and Pattern Recognition}, pp.\  2252--2261, 2022.

\bibitem[Luo et~al.(2026{\natexlab{a}})Luo, Qin, Cao, et~al.]{instagent2026}
Luo, H., Qin, J., Cao, J., et~al.
\newblock \href{https://arxiv.org/abs/2610.23098}{{InstAgent}: A recursively
  self-improving agent operating system for heterogeneous robot collaboration}.
\newblock \href{https://arxiv.org/abs/2610.23098}{arXiv:2610.23098},
  2026{\natexlab{a}}.

\bibitem[Luo et~al.(2025)Luo, Xu, Wu, and Levine]{luo2024hilserl}
Luo, J., Xu, C., Wu, J., and Levine, S.
\newblock \href{https://doi.org/10.1126/scirobotics.ads5033}{Precise and
  dexterous robotic manipulation via human-in-the-loop reinforcement learning}.
\newblock \emph{Science Robotics}, 10\penalty0 (105):\penalty0 eads5033, 2025.

\bibitem[Luo et~al.(2026{\natexlab{b}})Luo, Bai, Xu, Li, Li, Qian, Lu, Zhang,
  Zou, Luo, Chen, and Lin]{luo2026physical2rsi}
Luo, M., Bai, Z., Xu, S., Li, Y., Li, K., Qian, M., et~al.
\newblock \href{https://arxiv.org/abs/2610.29677}{Toward recursive
  self-improvement in physical {AI}}.
\newblock \href{https://arxiv.org/abs/2610.29677}{arXiv:2610.29677},
  2026{\natexlab{b}}.
\newblock Version 1, 21 October 2026.

\bibitem[Ma et~al.(2024)Ma, Liang, Wang, et~al.]{eureka2023}
Ma, Y.~J., Liang, W., Wang, G., et~al.
\newblock
  \href{https://proceedings.iclr.cc/paper_files/paper/2024/hash/70c26937fbf3d4600b69a129031b66ec-Abstract-Conference.html}{Eureka:
  Human-level reward design via coding large language models}.
\newblock In \emph{International Conference on Learning Representations}, 2024.

\bibitem[Macenski et~al.(2022)Macenski, Foote, Gerkey, Lalancette, and
  Woodall]{macenski2022ros2}
Macenski, S., Foote, T., Gerkey, B., Lalancette, C., and Woodall, W.
\newblock \href{https://doi.org/10.1126/scirobotics.abm6074}{{Robot Operating
  System 2}: Design, architecture, and uses in the wild}.
\newblock \emph{Science Robotics}, 7\penalty0 (66):\penalty0 eabm6074, 2022.

\bibitem[Machcha et~al.(2026)Machcha, Menon, Zou, Chan, and
  Chooi]{robocurve2026rc}
Machcha, S., Menon, A., Zou, S., Chan, T.~K., and Chooi, J.
\newblock \href{https://robocurve.org/opus-5-5-robodojo-rc-tier-1/}{Opus 5.5 on
  {RoboDojo-RC} tier 1: Higher scores at lower cost}.
\newblock Robocurve, September 2026.
\newblock URL \url{https://robocurve.org/opus-5-5-robodojo-rc-tier-1/}.

\bibitem[Mahler et~al.(2017)Mahler, Liang, Niyaz, Laskey, Doan, Liu,
  Aparicio~Ojea, and Goldberg]{mahler2017dexnet}
Mahler, J., Liang, J., Niyaz, S., Laskey, M., Doan, R., Liu, X., et~al.
\newblock \href{https://doi.org/10.15607/RSS.2017.XIII.058}{{Dex-Net 2.0}: Deep
  learning to plan robust grasps with synthetic point clouds and analytic grasp
  metrics}.
\newblock In \emph{Robotics: Science and Systems}, 2017.

\bibitem[Mandi et~al.(2024)Mandi, Jain, and Song]{mandi2024roco}
Mandi, Z., Jain, S., and Song, S.
\newblock \href{https://doi.org/10.1109/ICRA57147.2024.10610855}{{RoCo}:
  Dialectic multi-robot collaboration with large language models}.
\newblock In \emph{IEEE International Conference on Robotics and Automation
  (ICRA)}, pp.\  286--299, 2024.

\bibitem[Mandlekar et~al.(2023)Mandlekar, Nasiriany, Wen, Akinola, Narang, Fan,
  Zhu, and Fox]{mimicgen2023}
Mandlekar, A., Nasiriany, S., Wen, B., Akinola, I., Narang, Y., Fan, L., et~al.
\newblock
  \href{https://proceedings.mlr.press/v229/mandlekar23a.html}{{MimicGen}: A
  data generation system for scalable robot learning using human
  demonstrations}.
\newblock In \emph{Proceedings of the 7th Conference on Robot Learning}, volume
  229 of \emph{Proceedings of Machine Learning Research}, pp.\  1820--1864,
  2023.

\bibitem[McCloskey \& Cohen(1989)McCloskey and
  Cohen]{mccloskey1989catastrophic}
McCloskey, M. and Cohen, N.~J.
\newblock \href{https://doi.org/10.1016/S0079-7421(08)60536-8}{Catastrophic
  interference in connectionist networks: The sequential learning problem}.
\newblock In \emph{Psychology of Learning and Motivation}, volume~24, pp.\
  109--165. Academic Press, 1989.

\bibitem[Mendonca et~al.(2025)Mendonca, Panov, Bucher, Wang, and
  Pathak]{mendonca2025continuously}
Mendonca, R., Panov, E., Bucher, B., Wang, J., and Pathak, D.
\newblock
  \href{https://proceedings.mlr.press/v270/mendonca25a.html}{Continuously
  improving mobile manipulation with autonomous real-world {RL}}.
\newblock In \emph{Proceedings of the 8th Conference on Robot Learning}, volume
  270 of \emph{Proceedings of Machine Learning Research}, pp.\  5204--5219,
  2025.

\bibitem[Meng et~al.(2026)Meng, Sun, Fest, Yao, Li, Bing, and Knoll]{lyra2025}
Meng, Y., Sun, Z., Fest, M., Yao, X., Li, X., Bing, Z., et~al.
\newblock \href{https://doi.org/10.1109/LRA.2026.3744999}{Robotic
  ultra-long-horizon manipulation skills via human-guided lifelong code
  generation}.
\newblock \emph{IEEE Robotics and Automation Letters}, 11\penalty0
  (12):\penalty0 13845--13852, 2026.

\bibitem[Mershin et~al.(2025)Mershin, Stefanou, Rotteveel, Kung,
  et~al.]{olfaction2025}
Mershin, A., Stefanou, N., Rotteveel, A., Kung, M., et~al.
\newblock \href{https://arxiv.org/abs/2510.19660}{Machine olfaction and
  embedded {AI} are shaping the new global sensing industry}.
\newblock \href{https://arxiv.org/abs/2510.19660}{arXiv:2510.19660}, 2025.

\bibitem[{MINT Lab, SJTU and EvoMind Tech}(2026)]{evosota2026}
{MINT Lab, SJTU and EvoMind Tech}.
\newblock {Evo-SOTA.io}: Community-maintained {VLA} {SOTA} tracker.
\newblock \url{https://github.com/MINT-SJTU/Evo-SOTA.io}, 2026.

\bibitem[Mo et~al.(2021)Mo, Guibas, Mukadam, Gupta, and
  Tulsiani]{mo2021where2act}
Mo, K., Guibas, L.~J., Mukadam, M., Gupta, A., and Tulsiani, S.
\newblock
  \href{https://openaccess.thecvf.com/content/ICCV2021/html/Mo_Where2Act_From_Pixels_to_Actions_for_Articulated_3D_Objects_ICCV_2021_paper.html}{{Where2Act}:
  From pixels to actions for articulated {3D} objects}.
\newblock In \emph{Proceedings of the IEEE/CVF International Conference on
  Computer Vision}, pp.\  6813--6823, 2021.

\bibitem[Morris et~al.(2024)Morris, Sohl-Dickstein, Fiedel, Warkentin, Dafoe,
  Faust, Farabet, and Legg]{morris2024levelsofagi}
Morris, M.~R., Sohl-Dickstein, J., Fiedel, N., Warkentin, T., Dafoe, A., Faust,
  A., et~al.
\newblock \href{https://proceedings.mlr.press/v235/morris24b.html}{Position:
  Levels of {AGI} for operationalizing progress on the path to {AGI}}.
\newblock In \emph{Proceedings of the 41st International Conference on Machine
  Learning}, volume 235 of \emph{Proceedings of Machine Learning Research},
  pp.\  36308--36321, 2024.

\bibitem[Mu et~al.(2024)Mu, Guo, Xu, Goyal, Su, Fox, and Garg]{adademo2024}
Mu, T., Guo, Y., Xu, J., Goyal, A., Su, H., Fox, D., et~al.
\newblock
  \href{https://research.nvidia.com/labs/srl/publication/mu-2024-ada-demo/}{{AdaDemo}:
  Data-efficient demonstration expansion for generalist robotic agent}.
\newblock In \emph{International Symposium of Robotics Research}, 2024.

\bibitem[Murali et~al.(2026)Murali, Sundaralingam, Chao, Yuan, Yamada, Carlson,
  Ramos, Birchfield, Fox, and Eppner]{murali2025graspgen}
Murali, A., Sundaralingam, B., Chao, Y.-W., Yuan, W., Yamada, J., Carlson, M.,
  et~al.
\newblock \href{https://doi.org/10.1109/ICRA57385.2026.11696426}{{GraspGen}: A
  diffusion-based framework for {6-DOF} grasping with on-generator training}.
\newblock In \emph{IEEE International Conference on Robotics and Automation
  (ICRA)}, pp.\  16704--16711, 2026.

\bibitem[Nasiriany et~al.(2025)Nasiriany, Kirmani, Ding, Smith, Zhu, Driess,
  Sadigh, and Xiao]{nasiriany2024rtaffordance}
Nasiriany, S., Kirmani, S., Ding, T., Smith, L., Zhu, Y., Driess, D., et~al.
\newblock
  \href{https://doi.org/10.1109/ICRA55743.2025.11127525}{{RT-Affordance}:
  Affordances are versatile intermediate representations for robot
  manipulation}.
\newblock In \emph{IEEE International Conference on Robotics and Automation
  (ICRA)}, pp.\  8249--8257, 2025.

\bibitem[Nguyen et~al.(2026)Nguyen, Wang, Shailesh, Yang,
  et~al.]{nguyen2026robocolosseum}
Nguyen, T.~S., Wang, Y.~R., Shailesh, S., Yang, G., et~al.
\newblock \href{https://arxiv.org/abs/2611.02497}{{RoboColosseum}: Evaluating
  physical intelligence at scale in-the-wild}.
\newblock \href{https://arxiv.org/abs/2611.02497}{arXiv:2611.02497}, 2026.

\bibitem[Novikov et~al.(2025)]{novikov2025alphaevolve}
Novikov, A. et~al.
\newblock \href{https://arxiv.org/abs/2506.13131}{{AlphaEvolve}: A coding agent
  for scientific and algorithmic discovery}.
\newblock \href{https://arxiv.org/abs/2506.13131}{arXiv:2506.13131}, 2025.

\bibitem[{NVIDIA}(2025)]{cosmos2025}
{NVIDIA}.
\newblock \href{https://arxiv.org/abs/2501.03575}{{COSMOS} world foundation
  model platform for physical {AI}}.
\newblock \href{https://arxiv.org/abs/2501.03575}{arXiv:2501.03575}, 2025.

\bibitem[{NVIDIA}(2026)]{graspgen2026mcp}
{NVIDIA}.
\newblock {GraspGen} official repository: {MCP} tool-calling bridge.
\newblock \url{https://github.com/NVlabs/GraspGen/tree/main/mcp}, 2026.
\newblock Accessed 26 October 2026.

\bibitem[{NVIDIA} et~al.(2025){NVIDIA}, Bjorck, Casta{\~n}eda, Cherniadev, Da,
  et~al.]{bjorck2025groot}
{NVIDIA}, Bjorck, J., Casta{\~n}eda, F., Cherniadev, N., Da, X., et~al.
\newblock \href{https://arxiv.org/abs/2503.14734}{{GR00T N1}: An open
  foundation model for generalist humanoid robots}.
\newblock \href{https://arxiv.org/abs/2503.14734}{arXiv:2503.14734}, 2025.

\bibitem[{Open X-Embodiment Collaboration}(2024)]{octo2024openx}
{Open X-Embodiment Collaboration}.
\newblock \href{https://doi.org/10.1109/ICRA57147.2024.10611477}{{Open
  X-Embodiment}: Robotic learning datasets and {RT-X} models}.
\newblock In \emph{IEEE International Conference on Robotics and Automation
  (ICRA)}, pp.\  6892--6903, 2024.

\bibitem[{OpenAI} et~al.(2020){OpenAI}, Andrychowicz, Baker, Chociej,
  J{\'o}zefowicz, McGrew, Pachocki, Petron, Plappert, Powell, Ray, Schneider,
  Sidor, Tobin, Welinder, Weng, and Zaremba]{openai2020dexterous}
{OpenAI}, Andrychowicz, M., Baker, B., Chociej, M., J{\'o}zefowicz, R., McGrew,
  B., et~al.
\newblock \href{https://doi.org/10.1177/0278364919887447}{Learning dexterous
  in-hand manipulation}.
\newblock \emph{The International Journal of Robotics Research}, 39\penalty0
  (1):\penalty0 3--20, 2020.

\bibitem[Orseau \& Armstrong(2016)Orseau and Armstrong]{orseau2016safe}
Orseau, L. and Armstrong, S.
\newblock \href{https://www.auai.org/uai2016/proceedings/papers/68.pdf}{Safely
  interruptible agents}.
\newblock In \emph{Proceedings of the Thirty-Second Conference on Uncertainty
  in Artificial Intelligence}, pp.\  557--566. AUAI Press, 2016.

\bibitem[Oudeyer \& Kaplan(2007)Oudeyer and Kaplan]{oudeyer2007intrinsic}
Oudeyer, P.-Y. and Kaplan, F.
\newblock \href{https://doi.org/10.3389/neuro.12.006.2007}{What is intrinsic
  motivation? {A} typology of computational approaches}.
\newblock \emph{Frontiers in Neurorobotics}, 1:\penalty0 6, 2007.

\bibitem[{Papers with Code Archive}(2025)]{pwc}
{Papers with Code Archive}.
\newblock
  \href{https://huggingface.co/datasets/pwc-archive/evaluation-tables}{{Papers
  with Code}: Evaluation tables, {July} 2025 snapshot}.
\newblock Hugging Face dataset, 2025.
\newblock URL
  \url{https://huggingface.co/datasets/pwc-archive/evaluation-tables}.
\newblock Archive of evaluation tables retrieved on 28 July 2025.

\bibitem[Patil et~al.(2024)Patil, Zhang, Wang, and Gonzalez]{patil2023gorilla}
Patil, S.~G., Zhang, T., Wang, X., and Gonzalez, J.~E.
\newblock \href{https://doi.org/10.52202/079017-4020}{Gorilla: Large language
  model connected with massive {APIs}}.
\newblock In \emph{Advances in Neural Information Processing Systems},
  volume~37, pp.\  126544--126565, 2024.

\bibitem[{Physical Intelligence} et~al.(2026){Physical Intelligence}, Ai, Amin,
  Aniceto, et~al.]{pi072026}
{Physical Intelligence}, Ai, B., Amin, A., Aniceto, R., et~al.
\newblock \href{https://arxiv.org/abs/2604.15483}{$\pi_{0.7}$: A steerable
  generalist robotic foundation model with emergent capabilities}.
\newblock \href{https://arxiv.org/abs/2604.15483}{arXiv:2604.15483}, 2026.

\bibitem[Pickem et~al.(2017)Pickem, Glotfelter, Wang, Mote, Ames, Feron, and
  Egerstedt]{pickem2017robotarium}
Pickem, D., Glotfelter, P., Wang, L., Mote, M., Ames, A., Feron, E., et~al.
\newblock \href{https://doi.org/10.1109/ICRA.2017.7989200}{The {Robotarium}: A
  remotely accessible swarm robotics research testbed}.
\newblock In \emph{IEEE International Conference on Robotics and Automation
  (ICRA)}, pp.\  1699--1706, 2017.

\bibitem[Pineau et~al.(2006)Pineau, Gordon, and Thrun]{pineau2006pbvi}
Pineau, J., Gordon, G., and Thrun, S.
\newblock \href{https://doi.org/10.1613/jair.2078}{Anytime point-based
  approximations for large {POMDPs}}.
\newblock \emph{Journal of Artificial Intelligence Research}, 27:\penalty0
  335--380, 2006.

\bibitem[Portelas et~al.(2020)Portelas, Colas, Hofmann, and
  Oudeyer]{portelas2020alpgmm}
Portelas, R., Colas, C., Hofmann, K., and Oudeyer, P.-Y.
\newblock \href{https://proceedings.mlr.press/v100/portelas20a.html}{Teacher
  algorithms for curriculum learning of deep {RL} in continuously parameterized
  environments}.
\newblock In \emph{Proceedings of the Conference on Robot Learning}, volume 100
  of \emph{Proceedings of Machine Learning Research}, pp.\  835--853, 2020.

\bibitem[Qian et~al.(2026)Qian, Fan, Ren, Wang, and Johns]{synthicl2026}
Qian, C., Fan, R., Ren, Y., Wang, Y., and Johns, E.
\newblock \href{https://arxiv.org/abs/2606.08154}{{SynthICL}: Scalable
  in-context imitation learning with synthetic data}.
\newblock \href{https://arxiv.org/abs/2606.08154}{arXiv:2606.08154}, 2026.

\bibitem[Qin et~al.(2026{\natexlab{a}})Qin, Wu, Feng, Wang, Yu, Sun,
  et~al.]{qin2026agenticrobots}
Qin, C., Wu, D., Feng, K., Wang, J., Yu, X., Sun, P., et~al.
\newblock \href{https://arxiv.org/abs/2610.20442}{Towards agentic robots:
  Model, data, environment, and harness}.
\newblock \href{https://arxiv.org/abs/2610.20442}{arXiv:2610.20442},
  2026{\natexlab{a}}.

\bibitem[Qin et~al.(2026{\natexlab{b}})Qin, Deng, Liang, Song, Lin, Jiang, Fu,
  Sun, Lei, Gong, et~al.]{qin2026embodiedsmith}
Qin, Y., Deng, Y., Liang, M., Song, W., Lin, Z., Jiang, Z., et~al.
\newblock \href{https://arxiv.org/abs/2610.07969}{{EmbodiedSmith}: Scaling
  embodied data through recursive self-improvement flywheel in simulation}.
\newblock \href{https://arxiv.org/abs/2610.07969}{arXiv:2610.07969},
  2026{\natexlab{b}}.

\bibitem[Qu et~al.(2026)Qu, Chen, and Zhang]{roboharness2026}
Qu, B., Chen, W., and Zhang, B.
\newblock \href{https://arxiv.org/abs/2610.14018v2}{{RoboHarness}: A simple
  harness outperforms {VLA} and world action models}.
\newblock \href{https://arxiv.org/abs/2610.14018}{arXiv:2610.14018}, 2026.

\bibitem[{Qwen Team}(2026)]{qwen35omni2026}
{Qwen Team}.
\newblock \href{https://arxiv.org/abs/2604.15804}{{Qwen3.5-Omni} technical
  report}.
\newblock \href{https://arxiv.org/abs/2604.15804}{arXiv:2604.15804}, 2026.

\bibitem[Rao(2026)]{argon2026robotics}
Rao, K.
\newblock
  \href{https://developers.googleblog.com/gemini-4-argon-for-robotics/}{{Gemini
  4 Argon} for robotics}.
\newblock Google Developers Blog, 2026.
\newblock URL
  \url{https://developers.googleblog.com/gemini-4-argon-for-robotics/}.
\newblock October 13, 2026.

\bibitem[{RAX Team}(2026)]{raxcode2026}
{RAX Team}.
\newblock \href{https://github.com/robot-agent-exploration/rax}{{RAX}: Robot
  agent exploration, released implementation}, 2026.
\newblock URL \url{https://github.com/robot-agent-exploration/rax}.
\newblock Accessed 26 October 2026.

\bibitem[Riedmiller et~al.(2018)Riedmiller, Hafner, Lampe, Neunert, Degrave,
  van~de Wiele, Mnih, Heess, and Springenberg]{riedmiller2018sacx}
Riedmiller, M., Hafner, R., Lampe, T., Neunert, M., Degrave, J., van~de Wiele,
  T., et~al.
\newblock Learning by playing---solving sparse reward tasks from scratch.
\newblock In \emph{Proceedings of the 35th International Conference on Machine
  Learning}, volume~80 of \emph{Proceedings of Machine Learning Research}, pp.\
   4344--4353, 2018.

\bibitem[Robey et~al.(2025)Robey, Ravichandran, Kumar, Hassani, and
  Pappas]{robey2025robopair}
Robey, A., Ravichandran, Z., Kumar, V., Hassani, H., and Pappas, G.~J.
\newblock \href{https://doi.org/10.1109/ICRA55743.2025.11128119}{Jailbreaking
  {LLM}-controlled robots}.
\newblock In \emph{IEEE International Conference on Robotics and Automation
  (ICRA)}, pp.\  11948--11956, 2025.

\bibitem[{RoboChallenge}(2026)]{era02026}
{RoboChallenge}.
\newblock \href{https://robochallenge.ai/}{{Era0} leaderboard entry on
  {RoboChallenge}}.
\newblock Public benchmark leaderboard, 2026.
\newblock URL \url{https://robochallenge.ai/}.

\bibitem[R\"omer et~al.(2026)R\"omer, Zhang, Li, and Schoellig]{clare2026}
R\"omer, R., Zhang, Y., Li, Y., and Schoellig, A.~P.
\newblock \href{https://doi.org/10.1109/LRA.2026.3693992}{{CLARE}: Continual
  learning for vision-language-action models via autonomous adapter routing and
  expansion}.
\newblock \emph{IEEE Robotics and Automation Letters}, 11:\penalty0 8331--8338,
  2026.

\bibitem[Ross et~al.(2011)Ross, Gordon, and Bagnell]{ross2011dagger}
Ross, S., Gordon, G.~J., and Bagnell, J.~A.
\newblock A reduction of imitation learning and structured prediction to
  no-regret online learning.
\newblock In \emph{Proceedings of the Fourteenth International Conference on
  Artificial Intelligence and Statistics}, volume~15 of \emph{Proceedings of
  Machine Learning Research}, pp.\  627--635, 2011.

\bibitem[Roth et~al.(2020)Roth, Chaudhuri, Klejch, Marvin, Gallagher, Kaver,
  Ramaswamy, Stopczynski, Schmid, Xi, and Pantofaru]{roth2020ava}
Roth, J., Chaudhuri, S., Klejch, O., Marvin, R., Gallagher, A., Kaver, L.,
  et~al.
\newblock \href{https://doi.org/10.1109/ICASSP40776.2020.9053900}{{AVA} active
  speaker: An audio-visual dataset for active speaker detection}.
\newblock In \emph{IEEE International Conference on Acoustics, Speech and
  Signal Processing (ICASSP)}, pp.\  4492--4496, 2020.

\bibitem[Rudin et~al.(2022)Rudin, Hoeller, Reist, and Hutter]{rudin2022walk}
Rudin, N., Hoeller, D., Reist, P., and Hutter, M.
\newblock Learning to walk in minutes using massively parallel deep
  reinforcement learning.
\newblock In \emph{Proceedings of the 5th Conference on Robot Learning}, volume
  164 of \emph{Proceedings of Machine Learning Research}, pp.\  91--100. PMLR,
  2022.

\bibitem[Rusu et~al.(2017)Rusu, Ve{\v c}er{\'i}k, Roth{\"o}rl, Heess, Pascanu,
  and Hadsell]{rusu2017simtoreal}
Rusu, A.~A., Ve{\v c}er{\'i}k, M., Roth{\"o}rl, T., Heess, N., Pascanu, R., and
  Hadsell, R.
\newblock Sim-to-real robot learning from pixels with progressive nets.
\newblock In \emph{Proceedings of the 1st Annual Conference on Robot Learning},
  volume~78 of \emph{Proceedings of Machine Learning Research}, pp.\  262--270,
  2017.

\bibitem[{SAE International}(2021)]{sae2021j3016}
{SAE International}.
\newblock \href{https://doi.org/10.4271/J3016_202104}{{SAE} {J3016}: Taxonomy
  and definitions for terms related to driving automation systems for on-road
  motor vehicles}.
\newblock SAE Standard J3016\_202104, 2021.
\newblock URL \url{https://doi.org/10.4271/J3016_202104}.

\bibitem[Schaff et~al.(2022)Schaff, Sedal, and Walter]{schaff2022soft}
Schaff, C., Sedal, A., and Walter, M.~R.
\newblock \href{https://doi.org/10.15607/RSS.2022.XVIII.062}{Soft robots learn
  to crawl: Jointly optimizing design and control with sim-to-real transfer}.
\newblock In \emph{Robotics: Science and Systems}, 2022.

\bibitem[Schick et~al.(2023)Schick, Dwivedi-Yu, Dess{\`i}, Raileanu, Lomeli,
  Hambro, Zettlemoyer, Cancedda, and Scialom]{schick2023toolformer}
Schick, T., Dwivedi-Yu, J., Dess{\`i}, R., Raileanu, R., Lomeli, M., Hambro,
  E., et~al.
\newblock \href{https://doi.org/10.52202/075280-2997}{Toolformer: Language
  models can teach themselves to use tools}.
\newblock In \emph{Advances in Neural Information Processing Systems},
  volume~36, pp.\  68539--68551, 2023.

\bibitem[Schmidgall et~al.(2024)Schmidgall, Kim, Kuntz, Ghazi, and
  Krieger]{schmidgall2024surgery}
Schmidgall, S., Kim, J.~W., Kuntz, A., Ghazi, A.~E., and Krieger, A.
\newblock \href{https://doi.org/10.1038/s42256-024-00917-4}{General-purpose
  foundation models for increased autonomy in robot-assisted surgery}.
\newblock \emph{Nature Machine Intelligence}, 6:\penalty0 1275--1283, 2024.

\bibitem[Schmidhuber(1991)]{schmidhuber1991curiosity}
Schmidhuber, J.
\newblock \href{https://doi.org/10.1109/IJCNN.1991.170605}{Curious
  model-building control systems}.
\newblock In \emph{IEEE International Joint Conference on Neural Networks},
  volume~2, pp.\  1458--1463, 1991.

\bibitem[Schmidhuber(2006)]{schmidhuber2006goedel}
Schmidhuber, J.
\newblock \href{https://arxiv.org/abs/cs/0309048}{G\"odel machines:
  Self-referential universal problem solvers making provably optimal
  self-improvements}.
\newblock \href{https://arxiv.org/abs/cs/0309048}{arXiv:cs/0309048}, 2006.
\newblock Version 5, originally posted in 2003.

\bibitem[{SenseNova Joint Research Team} et~al.(2026){SenseNova Joint Research
  Team}, Cai, Cao, et~al.]{sensenova2026astra}
{SenseNova Joint Research Team}, Cai, Z., Cao, Z., et~al.
\newblock \href{https://arxiv.org/abs/2610.22471}{Has {GPT-6-Astra} achieved
  embodied intelligence?}
\newblock \href{https://arxiv.org/abs/2610.22471}{arXiv:2610.22471}, 2026.

\bibitem[Shah et~al.(2023)Shah, Osi\'nski, Ichter, and Levine]{shah2023lmnav}
Shah, D., Osi\'nski, B., Ichter, B., and Levine, S.
\newblock \href{https://proceedings.mlr.press/v205/shah23b.html}{{LM-Nav}:
  Robotic navigation with large pre-trained models of language, vision, and
  action}.
\newblock In \emph{Proceedings of the 6th Conference on Robot Learning}, volume
  205 of \emph{Proceedings of Machine Learning Research}, pp.\  492--504, 2023.

\bibitem[Shan et~al.(2026)Shan, Zhou, Wang, Chen, et~al.]{tactileforce2026}
Shan, S., Zhou, C., Wang, R., Chen, X., et~al.
\newblock \href{https://arxiv.org/abs/2608.07558}{Learning physical
  interaction: A survey of tactile- and force-aware robot learning}.
\newblock \href{https://arxiv.org/abs/2608.07558}{arXiv:2608.07558}, 2026.

\bibitem[Sharma et~al.(2023)Sharma, Ahmed, Ahmad, and
  Finn]{sharma2023selfimproving}
Sharma, A., Ahmed, A.~M., Ahmad, R., and Finn, C.
\newblock
  \href{https://proceedings.mlr.press/v229/sharma23b.html}{Self-improving
  robots: End-to-end autonomous visuomotor reinforcement learning}.
\newblock In \emph{Proceedings of the 7th Conference on Robot Learning}, volume
  229 of \emph{Proceedings of Machine Learning Research}, pp.\  3292--3308,
  2023.

\bibitem[Shaw et~al.(2023)Shaw, Agarwal, and Pathak]{shaw2023leap}
Shaw, K., Agarwal, A., and Pathak, D.
\newblock \href{https://doi.org/10.15607/RSS.2023.XIX.089}{{LEAP} hand:
  Low-cost, efficient, and anthropomorphic hand for robot learning}.
\newblock In \emph{Robotics: Science and Systems}, 2023.

\bibitem[Shinn et~al.(2023)Shinn, Cassano, Gopinath, Narasimhan, and
  Yao]{shinn2023reflexion}
Shinn, N., Cassano, F., Gopinath, A., Narasimhan, K., and Yao, S.
\newblock \href{https://doi.org/10.52202/075280-0377}{Reflexion: Language
  agents with verbal reinforcement learning}.
\newblock In \emph{Advances in Neural Information Processing Systems},
  volume~36, pp.\  8634--8652, 2023.

\bibitem[Shukor et~al.(2025)Shukor, Aubakirova, Capuano, Kooijmans,
  et~al.]{smolvla2025}
Shukor, M., Aubakirova, D., Capuano, F., Kooijmans, P., et~al.
\newblock \href{https://arxiv.org/abs/2506.01844}{{SmolVLA}: A
  vision-language-action model for affordable and efficient robotics}.
\newblock \href{https://arxiv.org/abs/2506.01844}{arXiv:2506.01844}, 2025.

\bibitem[Smelova et~al.(2026)Smelova, Kazachkov, Kazantsev,
  et~al.]{replanmem2026}
Smelova, V., Kazachkov, D., Kazantsev, G., et~al.
\newblock \href{https://arxiv.org/abs/2610.22556}{When plans change, remember:
  Replanning-guided visual memory for vision-language-action models}.
\newblock \href{https://arxiv.org/abs/2610.22556}{arXiv:2610.22556}, 2026.

\bibitem[Song et~al.(2026)Song, Zhou, Zhao, Chen, Ding, Yan, Huang, Tang, Wang,
  and Li]{song2026reconvla}
Song, W., Zhou, Z., Zhao, H., Chen, J., Ding, P., Yan, H., et~al.
\newblock \href{https://doi.org/10.1609/aaai.v40i22.38921}{{ReconVLA}:
  Reconstructive vision-language-action model as effective robot perceiver}.
\newblock \emph{Proceedings of the AAAI Conference on Artificial Intelligence},
  40:\penalty0 18549--18557, 2026.

\bibitem[Stachowicz et~al.(2025)Stachowicz, Ignatova, and
  Levine]{stachowicz2025lifelong}
Stachowicz, K., Ignatova, L., and Levine, S.
\newblock \href{https://proceedings.mlr.press/v270/stachowicz25a.html}{Lifelong
  autonomous improvement of navigation foundation models in the wild}.
\newblock In \emph{Proceedings of the 8th Conference on Robot Learning}, volume
  270 of \emph{Proceedings of Machine Learning Research}, pp.\  1035--1047,
  2025.

\bibitem[Sun et~al.(2026)Sun, Zhang, Li, Yang, Li, Du, Guo, Zhang, and
  Fang]{sun2026tacchi2}
Sun, Y., Zhang, S., Li, W., Yang, S., Li, D., Du, J., et~al.
\newblock \href{https://doi.org/10.1016/j.sna.2026.117856}{{Tacchi} 2.0: A low
  computational cost and comprehensive dynamic contact simulator for
  vision-based tactile sensors}.
\newblock \emph{Sensors and Actuators A: Physical}, 405:\penalty0 117856, 2026.

\bibitem[Sundaralingam et~al.(2023)Sundaralingam, Hari, Fishman, Garrett,
  Van~Wyk, Blukis, Millane, Oleynikova, Handa, Ramos, Ratliff, and
  Fox]{sundaralingam2023curobo}
Sundaralingam, B., Hari, S. K.~S., Fishman, A., Garrett, C., Van~Wyk, K.,
  Blukis, V., et~al.
\newblock \href{https://arxiv.org/abs/2310.17274}{{cuRobo}: Parallelized
  collision-free minimum-jerk robot motion generation}, 2023.
\newblock \href{https://arxiv.org/abs/2310.17274}{arXiv:2310.17274}.

\bibitem[Sundaralingam et~al.(2026)Sundaralingam, Murali, and
  Birchfield]{sundaralingam2026curobov2}
Sundaralingam, B., Murali, A., and Birchfield, S.
\newblock \href{https://arxiv.org/abs/2603.05493}{{cuRoboV2}: Dynamics-aware
  motion generation with depth-fused distance fields for high-{DoF} robots},
  2026.
\newblock \href{https://arxiv.org/abs/2603.05493}{arXiv:2603.05493}.

\bibitem[Tang et~al.(2025)Tang, Sun, Zhao, Yang, et~al.]{vlash2025}
Tang, J., Sun, Y., Zhao, Y., Yang, S., et~al.
\newblock \href{https://arxiv.org/abs/2512.01031}{{VLASH}: Real-time {VLAs} via
  future-state-aware asynchronous inference}.
\newblock \href{https://arxiv.org/abs/2512.01031}{arXiv:2512.01031}, 2025.

\bibitem[Tejwani et~al.(2020)Tejwani, Moreno, Jeong, Park, and
  Breazeal]{tejwani2020migratable}
Tejwani, R., Moreno, F., Jeong, S., Park, H.~W., and Breazeal, C.
\newblock \href{https://doi.org/10.1109/RO-MAN47096.2020.9223436}{Migratable
  {AI}: Effect of identity and information migration on users' perception of
  conversational {AI} agents}.
\newblock In \emph{29th IEEE International Conference on Robot and Human
  Interactive Communication (RO-MAN)}, pp.\  877--884. IEEE, 2020.

\bibitem[Tobin et~al.(2017)Tobin, Fong, Ray, Schneider, Zaremba, and
  Abbeel]{tobin2017domainrandomization}
Tobin, J., Fong, R., Ray, A., Schneider, J., Zaremba, W., and Abbeel, P.
\newblock \href{https://doi.org/10.1109/IROS.2017.8202133}{Domain randomization
  for transferring deep neural networks from simulation to the real world}.
\newblock In \emph{IEEE/RSJ International Conference on Intelligent Robots and
  Systems (IROS)}, pp.\  23--30, 2017.

\bibitem[{Unimation, Inc.}(1961)]{unimation1961unimate}
{Unimation, Inc.}
\newblock
  \href{https://www.thehenryford.org/collections/explore/artifact/183434}{Robot,
  first {Unimate} robot ever installed on an assembly line, 1961}.
\newblock Industrial robot, The Henry Ford Collections, object 76.115.1, 1961.
\newblock URL
  \url{https://www.thehenryford.org/collections/explore/artifact/183434}.

\bibitem[Vosylius \& Johns(2025)Vosylius and Johns]{instantpolicy2024}
Vosylius, V. and Johns, E.
\newblock
  \href{https://proceedings.iclr.cc/paper_files/paper/2025/hash/5692c7dbc4abcaa50f9ce609819212e5-Abstract-Conference.html}{Instant
  policy: In-context imitation learning via graph diffusion}.
\newblock In \emph{International Conference on Learning Representations}, pp.\
  35011--35030, 2025.

\bibitem[Waibel et~al.(2011)Waibel, Beetz, Civera, D'Andrea, Elfring,
  G{\'a}lvez-L{\'o}pez, H{\"a}ussermann, Janssen, Montiel, Perzylo,
  Schie{\ss}le, Tenorth, Zweigle, and van~de Molengraft]{waibel2011roboearth}
Waibel, M., Beetz, M., Civera, J., D'Andrea, R., Elfring, J.,
  G{\'a}lvez-L{\'o}pez, D., et~al.
\newblock \href{https://doi.org/10.1109/MRA.2011.941632}{{RoboEarth}: A world
  wide web for robots}.
\newblock \emph{IEEE Robotics \& Automation Magazine}, 18\penalty0
  (2):\penalty0 69--82, 2011.

\bibitem[Wan et~al.(2026)]{wan2026nofreechecker}
Wan, Y. et~al.
\newblock \href{https://arxiv.org/abs/2609.09250}{No free checker: A survey of
  verifiers for robot policies}.
\newblock \href{https://arxiv.org/abs/2609.09250}{arXiv:2609.09250}, 2026.

\bibitem[Wang et~al.(2026{\natexlab{a}})Wang, Zhang, Yang, Gu, Wang, Wang, Ze,
  Chang, Zhao, Shao, Huang, Liu, Zhang, Xue, Guan, Pu, Guo, Wang, and
  Zhu]{zero2skill2026}
Wang, B., Zhang, Z., Yang, Z., Gu, P., Wang, S., Wang, X., et~al.
\newblock \href{https://arxiv.org/abs/2607.14047}{{Zero2Skill}: Bootstrapping
  robot skills through autonomous data collection, training, and deployment}.
\newblock \href{https://arxiv.org/abs/2607.14047}{arXiv:2607.14047},
  2026{\natexlab{a}}.

\bibitem[Wang et~al.(2024{\natexlab{a}})Wang, Xie, Jiang,
  et~al.]{wang2023voyager}
Wang, G., Xie, Y., Jiang, Y., et~al.
\newblock \href{https://openreview.net/forum?id=ehfRiF0R3a}{Voyager: An
  open-ended embodied agent with large language models}.
\newblock \emph{Transactions on Machine Learning Research}, 2024{\natexlab{a}}.

\bibitem[Wang(2026)]{wang2026whatstops}
Wang, J.
\newblock \href{https://arxiv.org/abs/2609.31760}{What stops recursive
  self-improvement in robotics? {Lessons} from 123 rounds of agentic skill
  discovery}.
\newblock \href{https://arxiv.org/abs/2609.31760}{arXiv:2609.31760}, 2026.

\bibitem[Wang et~al.(2026{\natexlab{b}})Wang, Wang, Chen,
  et~al.]{wang2026embodiedfirstexam}
Wang, K., Wang, Q., Chen, C., et~al.
\newblock \href{https://arxiv.org/abs/2611.12177}{{Embodied First Exam}}.
\newblock \href{https://arxiv.org/abs/2611.12177}{arXiv:2611.12177},
  2026{\natexlab{b}}.

\bibitem[Wang et~al.(2024{\natexlab{b}})Wang, Chen, Zhao, and He]{wang2024hpt}
Wang, L., Chen, X., Zhao, J., and He, K.
\newblock \href{https://doi.org/10.52202/079017-3952}{Scaling
  proprioceptive-visual learning with heterogeneous pre-trained transformers}.
\newblock In \emph{Advances in Neural Information Processing Systems},
  volume~37, pp.\  124420--124450, 2024{\natexlab{b}}.

\bibitem[Wang et~al.(2024{\natexlab{c}})Wang, Ling, Yuan, et~al.]{gensim2023}
Wang, L., Ling, Y., Yuan, Z., et~al.
\newblock
  \href{https://proceedings.iclr.cc/paper_files/paper/2024/hash/143ea4a156ef64f32d4d905206cf32e1-Abstract-Conference.html}{{GenSim}:
  Generating robotic simulation tasks via large language models}.
\newblock In \emph{International Conference on Learning Representations},
  2024{\natexlab{c}}.

\bibitem[Wang et~al.(2026{\natexlab{c}})]{skillharness2026}
Wang, P. et~al.
\newblock \href{https://arxiv.org/abs/2608.11350}{Self-evolving embodied agents
  via skill-harness evolution}.
\newblock \href{https://arxiv.org/abs/2608.11350}{arXiv:2608.11350},
  2026{\natexlab{c}}.

\bibitem[Wang et~al.(2019)Wang, Lehman, Clune, and Stanley]{poet2019}
Wang, R., Lehman, J., Clune, J., and Stanley, K.~O.
\newblock \href{https://doi.org/10.1145/3321707.3321799}{{POET}: Open-ended
  coevolution of environments and their optimized solutions}.
\newblock In \emph{Proceedings of the Genetic and Evolutionary Computation
  Conference}, pp.\  142--151. Association for Computing Machinery, 2019.

\bibitem[Wang \& Sun(2025)Wang and Sun]{wang2025embodiedagi}
Wang, Y. and Sun, A.
\newblock \href{https://arxiv.org/abs/2505.14235}{Toward embodied {AGI}: A
  review of embodied {AI} and the road ahead}.
\newblock \href{https://arxiv.org/abs/2505.14235}{arXiv:2505.14235}, 2025.

\bibitem[Wang et~al.(2026{\natexlab{d}})Wang, Huang, Li, Zhang, Liang, Jin,
  Chen, Chi, Zhou, Yu, et~al.]{wang2026openwam}
Wang, Y., Huang, S., Li, M., Zhang, C., Liang, J., Jin, W., et~al.
\newblock \href{https://arxiv.org/abs/2609.07398}{{OpenWAM}: An open, modular
  exploration towards systematic world-action model pretraining}.
\newblock \href{https://arxiv.org/abs/2609.07398}{arXiv:2609.07398},
  2026{\natexlab{d}}.

\bibitem[Wang et~al.(2026{\natexlab{e}})Wang, Li, Xie, Yang, Nie, Cai, Zhang,
  Qu, Wu, Song, Ren, Huang, Pan, Feng, Chen, and Luo]{lwd2026}
Wang, Y., Li, X., Xie, P., Yang, P., Nie, B., Cai, Y., et~al.
\newblock \href{https://arxiv.org/abs/2605.00416}{Learning while deploying:
  Fleet-scale reinforcement learning for generalist robot policies}.
\newblock \href{https://arxiv.org/abs/2605.00416}{arXiv:2605.00416},
  2026{\natexlab{e}}.

\bibitem[Wang et~al.(2026{\natexlab{f}})Wang, Zhong, Fu, Christensen,
  et~al.]{wang2026afun}
Wang, Z., Zhong, Y., Fu, J., Christensen, H.~I., et~al.
\newblock \href{https://arxiv.org/abs/2606.02551}{{AFUN}: Towards an affordance
  foundation model for functionality understanding}.
\newblock \href{https://arxiv.org/abs/2606.02551}{arXiv:2606.02551},
  2026{\natexlab{f}}.

\bibitem[Wu et~al.(2026{\natexlab{a}})Wu, Jin, Yang, Qian, Zhou, Zhang, Ye, Hu,
  Mao, Ye, and Zhao]{wu2026roboscopekit}
Wu, D.-K., Jin, Y., Yang, Y., Qian, L., Zhou, Z., Zhang, H., et~al.
\newblock \href{https://arxiv.org/abs/2611.03850}{{RoboScope Kit}: Unified
  interfaces for fast and scalable embodied-{AI} evaluation}.
\newblock \href{https://arxiv.org/abs/2611.03850}{arXiv:2611.03850},
  2026{\natexlab{a}}.

\bibitem[Wu et~al.(2023)Wu, Escontrela, Hafner, Abbeel, and
  Goldberg]{wu2022daydreamer}
Wu, P., Escontrela, A., Hafner, D., Abbeel, P., and Goldberg, K.
\newblock \href{https://proceedings.mlr.press/v205/wu23c.html}{{DayDreamer}:
  World models for physical robot learning}.
\newblock In \emph{Proceedings of the 6th Conference on Robot Learning}, volume
  205 of \emph{Proceedings of Machine Learning Research}, pp.\  2226--2240,
  2023.

\bibitem[Wu et~al.(2026{\natexlab{b}})Wu, Kong, Chen, Yu, Ye, Li, Wang, and
  Dong]{wu2026sugar}
Wu, T., Kong, X., Chen, Y., Yu, Q., Ye, H., Li, J., et~al.
\newblock \href{https://arxiv.org/abs/2605.20373}{{SUGAR}: A scalable
  human-video-driven generalizable humanoid loco-manipulation learning
  framework}.
\newblock \href{https://arxiv.org/abs/2605.20373}{arXiv:2605.20373},
  2026{\natexlab{b}}.

\bibitem[Xiao et~al.(2026)Xiao, Xie, Zhang, Lin, Fu, Xue, Lu, Yang, Dai, Wang,
  Wu, Wang, Sastry, Goldberg, Fan, Zhu, and Shi]{enpire2026}
Xiao, W., Xie, J., Zhang, T., Lin, H., Fu, L., Xue, H., et~al.
\newblock \href{https://openreview.net/forum?id=0cK9Wf9Eeq}{{ENPIRE}: Agentic
  robot policy self-improvement in the real world}.
\newblock In \emph{10th Conference on Robot Learning}, 2026.

\bibitem[Xie \& Wu(2024)Xie and Wu]{xie2024miniomni}
Xie, Z. and Wu, C.
\newblock \href{https://arxiv.org/abs/2408.16725}{{Mini-Omni}: Language models
  can hear, talk while thinking in streaming}.
\newblock \href{https://arxiv.org/abs/2408.16725}{arXiv:2408.16725}, 2024.

\bibitem[Xu et~al.(2026{\natexlab{a}})Xu, Springenberg, Equi, Amin, Esmail,
  Levine, and Ke]{xu2026rltoken}
Xu, C., Springenberg, J.~T., Equi, M.~R., Amin, A., Esmail, A., Levine, S.,
  et~al.
\newblock \href{https://openreview.net/forum?id=RYXo2ktK1M}{{RL Token}:
  Bootstrapping online {RL} with vision-language-action models}.
\newblock In \emph{10th Conference on Robot Learning}, 2026{\natexlab{a}}.

\bibitem[Xu et~al.(2025)Xu, Guo, Hu, et~al.]{qwen3omni2025}
Xu, J., Guo, Z., Hu, H., et~al.
\newblock \href{https://arxiv.org/abs/2509.17765}{{Qwen3-Omni} technical
  report}.
\newblock \href{https://arxiv.org/abs/2509.17765}{arXiv:2509.17765}, 2025.

\bibitem[Xu et~al.(2026{\natexlab{b}})Xu, Xu, Chen, Dong, Zhang, Xue, Liu, and
  Zhang]{tarsphere2026}
Xu, Y., Xu, Z., Chen, Z., Dong, Y., Zhang, T., Xue, Z., et~al.
\newblock \href{https://arxiv.org/abs/2610.30043}{{TARSphere}: A robot-oriented
  full-stack framework for long-horizon embodied agents in evolving physical
  and social environments}.
\newblock \href{https://arxiv.org/abs/2610.30043}{arXiv:2610.30043},
  2026{\natexlab{b}}.

\bibitem[Yadav et~al.(2026)Yadav, Ujjawal, Singh, et~al.]{yadav2026aerial}
Yadav, R.~D., Ujjawal, S., Singh, S.~P., et~al.
\newblock \href{https://arxiv.org/abs/2605.14805}{Learning cross-coupled and
  regime dependent dynamics for aerial manipulation}.
\newblock \href{https://arxiv.org/abs/2605.14805}{arXiv:2605.14805}, 2026.

\bibitem[Yakushev et~al.(2026)Yakushev, Mazur, Bartenev, Zhdanovskiy, Byzov,
  Kaurkin, and Pastushenko]{asyncagents2026}
Yakushev, G., Mazur, D., Bartenev, V., Zhdanovskiy, V., Byzov, T., Kaurkin, V.,
  et~al.
\newblock \href{https://arxiv.org/abs/2609.35427}{{LLMs} are general
  asynchronous agents}.
\newblock \href{https://arxiv.org/abs/2609.35427}{arXiv:2609.35427}, 2026.

\bibitem[Yang et~al.(2017)Yang, Cambias, Cleary, Daimler, Drake, Dupont, Hata,
  Kazanzides, Martel, Patel, Santos, and Taylor]{yang2017medicalrobotics}
Yang, G.-Z., Cambias, J., Cleary, K., Daimler, E., Drake, J., Dupont, P.~E.,
  et~al.
\newblock \href{https://doi.org/10.1126/scirobotics.aam8638}{Medical
  robotics---regulatory, ethical, and legal considerations for increasing
  levels of autonomy}.
\newblock \emph{Science Robotics}, 2\penalty0 (4):\penalty0 eaam8638, 2017.

\bibitem[Yang et~al.(2026{\natexlab{a}})Yang, Chu, Guo, Wang,
  et~al.]{asyncshield2026}
Yang, K., Chu, Z., Guo, Y., Wang, Z., et~al.
\newblock \href{https://arxiv.org/abs/2604.24086}{{AsyncShield}: A
  plug-and-play edge adapter for asynchronous cloud-based {VLA} navigation}.
\newblock \href{https://arxiv.org/abs/2604.24086}{arXiv:2604.24086},
  2026{\natexlab{a}}.

\bibitem[Yang et~al.(2024)Yang, Du, Ghasemipour, Tompson, Kaelbling,
  Schuurmans, and Abbeel]{yang2023unisim}
Yang, S., Du, Y., Ghasemipour, K., Tompson, J., Kaelbling, L., Schuurmans, D.,
  et~al.
\newblock
  \href{https://proceedings.iclr.cc/paper_files/paper/2024/hash/c4d66eae503694424123b93ac0fbaf17-Abstract-Conference.html}{Learning
  interactive real-world simulators}.
\newblock In \emph{International Conference on Learning Representations}, 2024.

\bibitem[Yang \& Wu(2026)Yang and Wu]{yang2026acrossdex}
Yang, X. and Wu, N.
\newblock \href{https://arxiv.org/abs/2610.40210}{{AcrossDEX} 1.0: From human
  motion pretraining to bimanual dexterous manipulation across hand
  embodiments}.
\newblock \href{https://arxiv.org/abs/2610.40210}{arXiv:2610.40210}, 2026.

\bibitem[Yang et~al.(2026{\natexlab{b}})Yang, Chen, Su, Wang, Yu, Tu, Chen,
  Huo, Zhang, Huang, et~al.]{yang2026towards}
Yang, X., Chen, T., Su, H., Wang, M., Yu, C., Tu, Z., et~al.
\newblock \href{https://arxiv.org/abs/2607.26121}{Towards trustworthy embodied
  intelligence: A systems framework and graded trustworthiness levels}.
\newblock \href{https://arxiv.org/abs/2607.26121}{arXiv:2607.26121},
  2026{\natexlab{b}}.

\bibitem[Yao et~al.(2023)Yao, Zhao, Yu, Du, Shafran, Narasimhan, and
  Cao]{yao2022react}
Yao, S., Zhao, J., Yu, D., Du, N., Shafran, I., Narasimhan, K., et~al.
\newblock \href{https://openreview.net/forum?id=WE_vluYUL-X}{{ReAct}:
  Synergizing reasoning and acting in language models}.
\newblock In \emph{International Conference on Learning Representations
  (ICLR)}, 2023.

\bibitem[You et~al.(2026)You, Yu, Chen, Cai, Zhong, Wang, Ping, Liang, Shen,
  Yan, et~al.]{you2026affordancewam}
You, J., Yu, Q., Chen, Y., Cai, M., Zhong, Z., Wang, Y., et~al.
\newblock \href{https://arxiv.org/abs/2609.22332}{{AffordanceWAM}:
  Affordance-aware joint world-action modeling for robot manipulation}.
\newblock \href{https://arxiv.org/abs/2609.22332}{arXiv:2609.22332}, 2026.

\bibitem[Yu et~al.(2025)Yu, Zhu, Liu, Yang, Wang, Wu, and Liu]{cnav2025}
Yu, M.-M., Zhu, F., Liu, W., Yang, Y., Wang, Q., Wu, W., et~al.
\newblock \href{https://doi.org/10.52202/085713-4206}{{C-NAV}: Towards
  self-evolving continual object navigation in open world}.
\newblock In \emph{Advances in Neural Information Processing Systems},
  volume~38, pp.\  126181--126207, 2025.

\bibitem[Yu et~al.(2026{\natexlab{a}})Yu, Fan, Chen, Liang, Ding, Chen, Song,
  Wang, Zou, Wang, et~al.]{yu2026groundingpi}
Yu, Q., Fan, L., Chen, B., Liang, J., Ding, X., Chen, Y., et~al.
\newblock \href{https://arxiv.org/abs/2609.39601}{{GroundingPI}: A grounding
  foundation model towards physical intelligence with visual primitives}.
\newblock \href{https://arxiv.org/abs/2609.39601}{arXiv:2609.39601},
  2026{\natexlab{a}}.

\bibitem[Yu et~al.(2026{\natexlab{b}})Yu, Fan, Ping, Ding, Song, Niu, Wang,
  Chen, Chen, He, et~al.]{yu2026groundanything}
Yu, Q., Fan, L., Ping, B., Ding, X., Song, Z., Niu, J., et~al.
\newblock \href{https://arxiv.org/abs/2609.39600}{{GroundAnything}: Reconciling
  parallel decoding with precise visual grounding at flash speed}.
\newblock \href{https://arxiv.org/abs/2609.39600}{arXiv:2609.39600},
  2026{\natexlab{b}}.

\bibitem[Yu et~al.(2026{\natexlab{c}})Yu, You, Wang, Liang, Ping, Tian, Chen,
  Zhou, Song, Cai, et~al.]{yu2026affordancevla}
Yu, Q., You, J., Wang, Y., Liang, J., Ping, B., Tian, Y., et~al.
\newblock \href{https://arxiv.org/abs/2606.06155}{{AffordanceVLA}: A
  vision-language-action model empowering action generation through
  affordance-aware understanding}.
\newblock \href{https://arxiv.org/abs/2606.06155}{arXiv:2606.06155},
  2026{\natexlab{c}}.

\bibitem[Yuan et~al.(2024)Yuan, Pang, Cho, Li, Sukhbaatar, Xu, and
  Weston]{yuan2024selfreward}
Yuan, W., Pang, R.~Y., Cho, K., Li, X., Sukhbaatar, S., Xu, J., et~al.
\newblock \href{https://proceedings.mlr.press/v235/yuan24d.html}{Self-rewarding
  language models}.
\newblock In \emph{Proceedings of the 41st International Conference on Machine
  Learning}, volume 235 of \emph{Proceedings of Machine Learning Research},
  pp.\  57905--57923, 2024.

\bibitem[Zelikman et~al.(2024)Zelikman, Lorch, Mackey, and
  Kalai]{zelikman2024stop}
Zelikman, E., Lorch, E., Mackey, L., and Kalai, A.~T.
\newblock
  \href{https://proceedings.colm.cc/paper_files/paper/2024/hash/52eb24c316c78cc144dfa54f1f4bb4ec-Abstract-Conference.html}{Self-taught
  optimizer ({STOP}): Recursively self-improving code generation}.
\newblock In \emph{Conference on Language Modeling}, 2024.
\newblock Conference pre-proceedings.

\bibitem[Zeng et~al.(2026)Zeng, Ding, Yang, Li, et~al.]{dexsim2real2026}
Zeng, Z., Ding, F., Yang, H., Li, X., et~al.
\newblock \href{https://arxiv.org/abs/2605.05241}{{DexSim2Real}: Foundation
  model-guided sim-to-real transfer for generalizable dexterous manipulation}.
\newblock \href{https://arxiv.org/abs/2605.05241}{arXiv:2605.05241}, 2026.

\bibitem[Zhang et~al.(2025{\natexlab{a}})Zhang, Zhang, Ji, Lei, Dai, Chen, and
  Yang]{zhang2025safevla}
Zhang, B., Zhang, Y., Ji, J., Lei, Y., Dai, J., Chen, Y., et~al.
\newblock \href{https://doi.org/10.52202/085713-5128}{{SafeVLA}: Towards safety
  alignment of vision-language-action model via constrained learning}.
\newblock In \emph{Advances in Neural Information Processing Systems},
  volume~38, pp.\  153335--153373, 2025{\natexlab{a}}.

\bibitem[Zhang et~al.(2025{\natexlab{b}})Zhang, Huang, Solak, and
  Ajoudani]{omnivic2025}
Zhang, H., Huang, W.-H., Solak, G., and Ajoudani, A.
\newblock \href{https://arxiv.org/abs/2510.17150}{{OmniVIC}: A self-improving
  variable impedance controller with vision-language in-context learning for
  safe robotic manipulation}.
\newblock \href{https://arxiv.org/abs/2510.17150}{arXiv:2510.17150},
  2025{\natexlab{b}}.

\bibitem[Zhang et~al.(2025{\natexlab{c}})Zhang, Zhang, Wang, Zhang,
  et~al.]{ella2025}
Zhang, H., Zhang, Z., Wang, Z., Zhang, Z., et~al.
\newblock \href{https://arxiv.org/abs/2506.24019}{Ella: Embodied social agents
  with lifelong memory}.
\newblock \href{https://arxiv.org/abs/2506.24019}{arXiv:2506.24019},
  2025{\natexlab{c}}.

\bibitem[Zhang et~al.(2026{\natexlab{a}})Zhang, Zhang, Zou, Chen, Wu, Hu,
  Zhang, Hu, Yuan, and Xu]{zhang2026touchbridge}
Zhang, H., Zhang, G., Zou, Z., Chen, Y., Wu, J., Hu, Z., et~al.
\newblock \href{https://arxiv.org/abs/2610.40349}{{TouchBridge}:
  Tactile-conditioned human-to-robot transfer for dexterous manipulation}.
\newblock \href{https://arxiv.org/abs/2610.40349}{arXiv:2610.40349},
  2026{\natexlab{a}}.

\bibitem[Zhang et~al.(2026{\natexlab{b}})Zhang, Hu, Lu, Lange, and
  Clune]{zhang2025dgm}
Zhang, J., Hu, S., Lu, C., Lange, R., and Clune, J.
\newblock \href{https://openreview.net/forum?id=pUpzQZTvGY}{{Darwin G\"odel
  Machine}: Open-ended evolution of self-improving agents}.
\newblock In \emph{International Conference on Learning Representations},
  2026{\natexlab{b}}.

\bibitem[Zhang et~al.(2026{\natexlab{c}})Zhang, Xu, Yu, Guo, Hu, Bao, Zhou, and
  Peng]{supernav2026}
Zhang, J., Xu, J., Yu, Y., Guo, J., Hu, R., Bao, H., et~al.
\newblock \href{https://arxiv.org/abs/2610.12126}{{SuperNav}: An agentic
  navigation system for any task in any scene}.
\newblock \href{https://arxiv.org/abs/2610.12126}{arXiv:2610.12126},
  2026{\natexlab{c}}.

\bibitem[Zhang et~al.(2023)Zhang, Lee, Hwang, Hiranaka, Wang, Ai, Tan, Gupta,
  Hao, Levine, Gao, Norcia, Li, and Wu]{zhang2023noir}
Zhang, R., Lee, S., Hwang, M., Hiranaka, A., Wang, C., Ai, W., et~al.
\newblock \href{https://proceedings.mlr.press/v229/zhang23f.html}{{NOIR}:
  Neural signal operated intelligent robots for everyday activities}.
\newblock In \emph{Proceedings of the 7th Conference on Robot Learning}, volume
  229 of \emph{Proceedings of Machine Learning Research}, pp.\  1737--1760.
  PMLR, 2023.

\bibitem[Zhang et~al.(2026{\natexlab{d}})Zhang, Dossa, Nunziante, Di~Vincenzo,
  and Arulkumaran]{zhang2026arbri}
Zhang, S., Dossa, R. F.~J., Nunziante, L., Di~Vincenzo, M., and Arulkumaran, K.
\newblock \href{https://doi.org/10.1109/RO-MAN72286.2026.11714645}{An augmented
  reality brain-robot interface for generalist robot arm manipulation}.
\newblock In \emph{IEEE 35th International Conference on Robot and Human
  Interactive Communication (RO-MAN)}, pp.\  1353--1360. IEEE,
  2026{\natexlab{d}}.

\bibitem[Zhang et~al.(2026{\natexlab{e}})Zhang, Shen, Xue,
  et~al.]{zhang2026physicalai}
Zhang, W., Shen, C., Xue, T., et~al.
\newblock \href{https://arxiv.org/abs/2610.27045}{Physical {AI}: Concepts,
  techniques, and challenges}.
\newblock \href{https://arxiv.org/abs/2610.27045}{arXiv:2610.27045},
  2026{\natexlab{e}}.

\bibitem[Zhang et~al.(2026{\natexlab{f}})Zhang, Wang, Ouyang,
  et~al.]{zhang2026llmaspolicy}
Zhang, W., Wang, K., Ouyang, Y., et~al.
\newblock \href{https://arxiv.org/abs/2609.24170}{An unexpected robot policy:
  Early evaluations of {GPT-6} {Astra} on {RoboDojo} and beyond}.
\newblock \href{https://arxiv.org/abs/2609.24170}{arXiv:2609.24170},
  2026{\natexlab{f}}.

\bibitem[Zhang et~al.(2026{\natexlab{g}})Zhang, Huang, Chang, Su, Zhou, Xu,
  Chen, Zhou, Wang, Zhang, Wei, Li, Deng, Li, Chen, and Li]{waa2026}
Zhang, Y., Huang, H., Chang, Y., Su, J., Zhou, B., Xu, Y., et~al.
\newblock \href{https://arxiv.org/abs/2609.29964}{World action agent:
  Harnessing {VLMs} for robot manipulation via world action rehearsal}.
\newblock \href{https://arxiv.org/abs/2609.29964}{arXiv:2609.29964},
  2026{\natexlab{g}}.

\bibitem[Zhang et~al.(2026{\natexlab{h}})Zhang, Su, Huang, Chang, Zhou, Xu, Xu,
  Li, Li, and Chen]{worldlines2026}
Zhang, Y., Su, J., Huang, H., Chang, Y., Zhou, T., Xu, X., et~al.
\newblock \href{https://doi.org/10.18653/2026.emnlp-main.1023}{{WorldLines}:
  Benchmarking and modeling long-horizon stateful embodied agents}.
\newblock In \emph{Proceedings of the 2026 Conference on Empirical Methods in
  Natural Language Processing}, pp.\  23512--23536. Association for
  Computational Linguistics, 2026{\natexlab{h}}.

\bibitem[Zhang et~al.(2026{\natexlab{i}})Zhang, Zhang, Gao, Li, Liu,
  et~al.]{harnessvla2026}
Zhang, Y., Zhang, H., Gao, F., Li, X., Liu, Z., et~al.
\newblock \href{https://arxiv.org/abs/2607.08448}{Harness {VLA}: Steering
  frozen {VLAs} into reliable manipulation primitives via memory-guided
  agents}.
\newblock \href{https://arxiv.org/abs/2607.08448}{arXiv:2607.08448},
  2026{\natexlab{i}}.

\bibitem[Zhao et~al.(2024)Zhao, Huang, Xu, Lin, Liu, and Huang]{zhao2024expel}
Zhao, A., Huang, D., Xu, Q., Lin, M., Liu, Y.-J., and Huang, G.
\newblock \href{https://doi.org/10.1609/aaai.v38i17.29936}{{ExpeL}: {LLM}
  agents are experiential learners}.
\newblock \emph{Proceedings of the AAAI Conference on Artificial Intelligence},
  38\penalty0 (17):\penalty0 19632--19642, 2024.

\bibitem[Zhao et~al.(2023)Zhao, Kumar, Levine, and Finn]{zhao2023act}
Zhao, T.~Z., Kumar, V., Levine, S., and Finn, C.
\newblock \href{https://doi.org/10.15607/RSS.2023.XIX.016}{Learning
  fine-grained bimanual manipulation with low-cost hardware}.
\newblock In \emph{Robotics: Science and Systems}, 2023.

\bibitem[Zhao et~al.(2025{\natexlab{a}})Zhao, Tompson, Driess, Florence,
  Ghasemipour, Finn, and Wahid]{zhao2024alohaunleashed}
Zhao, T.~Z., Tompson, J., Driess, D., Florence, P., Ghasemipour, S. K.~S.,
  Finn, C., et~al.
\newblock \href{https://proceedings.mlr.press/v270/zhao25b.html}{{ALOHA}
  unleashed: A simple recipe for robot dexterity}.
\newblock In \emph{Proceedings of the 8th Conference on Robot Learning}, volume
  270 of \emph{Proceedings of Machine Learning Research}, pp.\  1910--1924,
  2025{\natexlab{a}}.

\bibitem[Zhao et~al.(2025{\natexlab{b}})Zhao, Zhao, Cheng, Yao,
  et~al.]{vlarail2025}
Zhao, Y., Zhao, L., Cheng, B., Yao, G., et~al.
\newblock \href{https://arxiv.org/abs/2512.24673}{{VLA-RAIL}: A real-time
  asynchronous inference linker for {VLA} models and robots}.
\newblock \href{https://arxiv.org/abs/2512.24673}{arXiv:2512.24673},
  2025{\natexlab{b}}.

\bibitem[Zhou et~al.(2026{\natexlab{a}})Zhou, Chen, Huang, Ruan, Huang, Zhang,
  Li, Li, Yu, Song, et~al.]{zhou2026roboaware}
Zhou, B., Chen, X., Huang, E., Ruan, W., Huang, H., Zhang, Y., et~al.
\newblock \href{https://arxiv.org/abs/2610.11480}{{RoboAware}: Learning to
  coordinate embodied skills from counterfactual outcomes}.
\newblock \href{https://arxiv.org/abs/2610.11480}{arXiv:2610.11480},
  2026{\natexlab{a}}.

\bibitem[Zhou et~al.(2026{\natexlab{b}})Zhou, Yang, Chen,
  et~al.]{zhou2026physicalrsi}
Zhou, H., Yang, F., Chen, Z., et~al.
\newblock \href{https://arxiv.org/abs/2610.18842}{Who improves the robot?
  {Toward} physical recursive self-improvement}.
\newblock \href{https://arxiv.org/abs/2610.18842}{arXiv:2610.18842},
  2026{\natexlab{b}}.

\bibitem[Zhou et~al.(2025{\natexlab{a}})Zhou, Atreya, Lee, Walke, Mees, and
  Levine]{zhou2024autonomous}
Zhou, Z., Atreya, P., Lee, A., Walke, H.~R., Mees, O., and Levine, S.
\newblock \href{https://proceedings.mlr.press/v270/zhou25b.html}{Autonomous
  improvement of instruction following skills via foundation models}.
\newblock In \emph{Proceedings of the 8th Conference on Robot Learning}, volume
  270 of \emph{Proceedings of Machine Learning Research}, pp.\  4805--4825,
  2025{\natexlab{a}}.

\bibitem[Zhou et~al.(2025{\natexlab{b}})Zhou, Atreya, Tan, Pertsch, and
  Levine]{autoeval2025}
Zhou, Z., Atreya, P., Tan, Y.~L., Pertsch, K., and Levine, S.
\newblock \href{https://proceedings.mlr.press/v305/zhou25a.html}{{AutoEval}:
  Autonomous evaluation of generalist robot manipulation policies in the real
  world}.
\newblock In \emph{Proceedings of the 9th Conference on Robot Learning}, volume
  305 of \emph{Proceedings of Machine Learning Research}, pp.\  1997--2017,
  2025{\natexlab{b}}.

\bibitem[Zhu et~al.(2026{\natexlab{a}})Zhu, Hong, Sun, Xu,
  et~al.]{vlacontinual2026}
Zhu, J., Hong, Y., Sun, X., Xu, Z., et~al.
\newblock \href{https://arxiv.org/abs/2605.26820}{Can vision-language-action
  models learn from real-world data continually without forgetting?}
\newblock \href{https://arxiv.org/abs/2605.26820}{arXiv:2605.26820},
  2026{\natexlab{a}}.

\bibitem[Zhu et~al.(2026{\natexlab{b}})Zhu, Zhang, Su, Liu, et~al.]{dswam2026}
Zhu, J., Zhang, J., Su, T., Liu, T., et~al.
\newblock \href{https://arxiv.org/abs/2607.04927}{{DSWAM}: A dual-system world
  action foundation model for fine-grained robot manipulation}.
\newblock \href{https://arxiv.org/abs/2607.04927}{arXiv:2607.04927},
  2026{\natexlab{b}}.

\bibitem[Zhu et~al.(2025)Zhu, Bai, Xiang, Cai, et~al.]{dexflywheel2025}
Zhu, K., Bai, F., Xiang, Y., Cai, Y., et~al.
\newblock \href{https://doi.org/10.52202/085713-0150}{{DexFlyWheel}: A scalable
  and self-improving data generation framework for dexterous manipulation}.
\newblock In \emph{Advances in Neural Information Processing Systems},
  volume~38, pp.\  4776--4805, 2025.

\bibitem[Zitkovich et~al.(2023)Zitkovich, Yu, Xu, et~al.]{brohan2023rt2}
Zitkovich, B., Yu, T., Xu, S., et~al.
\newblock \href{https://proceedings.mlr.press/v229/zitkovich23a.html}{{RT-2}:
  Vision-language-action models transfer web knowledge to robotic control}.
\newblock In \emph{Proceedings of the 7th Conference on Robot Learning}, volume
  229 of \emph{Proceedings of Machine Learning Research}, pp.\  2165--2183,
  2023.

\end{thebibliography}
\end{document}